\documentclass{article} 
\usepackage{iclr2027_conference,times}

\usepackage{amsmath,amsfonts,bm}

\def\eqref#1{equation~\ref{#1}}

\def\1{\bm{1}}

\DeclareMathAlphabet{\mathsfit}{\encodingdefault}{\sfdefault}{m}{sl}
\SetMathAlphabet{\mathsfit}{bold}{\encodingdefault}{\sfdefault}{bx}{n}

\DeclareMathOperator*{\argmax}{arg\,max}

\usepackage{hyperref}
\usepackage{url}
\usepackage{graphicx}
\usepackage{booktabs}
\usepackage{amsmath}
\usepackage{amssymb}
\usepackage{amsthm}
\usepackage{bm}
\usepackage{multirow}
\usepackage{subcaption}
\usepackage{wrapfig}
\usepackage{siunitx}
\usepackage[table]{xcolor}
\usepackage{algorithm}
\usepackage{algpseudocode}
\usepackage{arydshln}
\usepackage{diagbox}
\usepackage{bbm}
\usepackage{orcidlink}

\definecolor{applegreen}{rgb}{0.55, 0.71, 0.0}

\newtheorem{theorem}{Theorem}
\newtheorem{proposition}{Proposition}
\newtheorem{lemma}{Lemma}
\newtheorem{corollary}{Corollary}
\newtheorem{problem}{Problem}
\theoremstyle{definition}
\newtheorem{definition}{Definition}
\theoremstyle{remark}

\theoremstyle{plain}

\title{How to reach a Reliable Ethnicity and  \\ Gender Inference (REGI)?}

\newcommand{\regiauthor}[2]{\begin{tabular}[t]{@{}c@{}}\bfseries #1\\{\scriptsize\ttfamily #2}\end{tabular}}
\author{\parbox[t]{\dimexpr\textwidth-2\tabcolsep\relax}{\normalfont\centering
\regiauthor{Alexandre Fournier-Montgieux$^{1}$\,\orcidlink{0009-0002-7744-3179}}{alexandre.fourniermontgieux@cea.fr}\hfil
\regiauthor{Herv\'e Le Borgne$^{1}$\,\orcidlink{0000-0003-0520-8436}}{herve.le-borgne@cea.fr}\hfil
\regiauthor{Adrian Popescu$^{1}$\,\orcidlink{0000-0002-8099-824X}}{adrian.popescu@cea.fr}\\[1.5ex]
\regiauthor{Bertrand Luvison$^{1}$\,\orcidlink{0000-0003-2475-3712}}{bertrand.luvison@cea.fr}\hfil
\begin{tabular}[t]{@{}c@{}}{\small $^{1}$Universit\'e Paris-Saclay, CEA, LIST, F-91120, Palaiseau, France}\end{tabular}%
}}

\iclrfinalcopy 
\begin{document}

\maketitle
\fancyhead{}
\renewcommand{\headrulewidth}{0pt}

\begin{abstract}
Fairness evaluation in face analysis systems (FAS) uses automatic demographic attribute inference (DAI), which in turn relies on predefined demographic segmentation. However, the validity of fairness auditing hinges on the reliability of the DAI process.
We revisit this process by proposing a fully reproducible ethnicity+gender prediction pipeline (REGI) that includes curation of diversified training and test datasets and a transfer-learning-inspired model training strategy.
We ground our approach in a per-identity bound on the probability that an image is assigned a different segment than its identity's mean embedding.
We show that the decision class this bounds covers, log-likelihood ratios of von Mises-Fisher mixtures, is realized by an RBF-SVM head on a pretrained face recognition encoder. Its margins being driven by the coverage of the training set motivates further our diversified training set WEG$^{tr}$.
We audit this pipeline across three dimensions: accuracy, fairness, and a newly introduced notion of robustness, defined via intra-identity consistency.
We compare our approach with seven competitive baselines across multiple datasets and training setups, including pipelines trained specifically for attribute prediction and generalist VLMs.
Our pipeline outperforms all baselines for ethnicity, the more challenging attribute, across the three audited dimensions.
REGI also ensures an interesting performance-efficiency balance, beating all the dedicated attribute predictors even with smaller computational budgets.
Importantly, the newly proposed attribute training dataset generalizes better than existing counterparts, while our new test dataset, more challenging, is composed more suitably for evaluating the three audited dimensions.
To promote reproducibility and adoption, we release the dataset metadata, full codebase, pretrained models, and evaluation toolkit here \url{https://github.com/afm215/REGI-Face.git}.
\end{abstract}

\section{Introduction}
\label{sec:intro}
\begin{figure}
    \centering
    \includegraphics[width=0.9\textwidth]{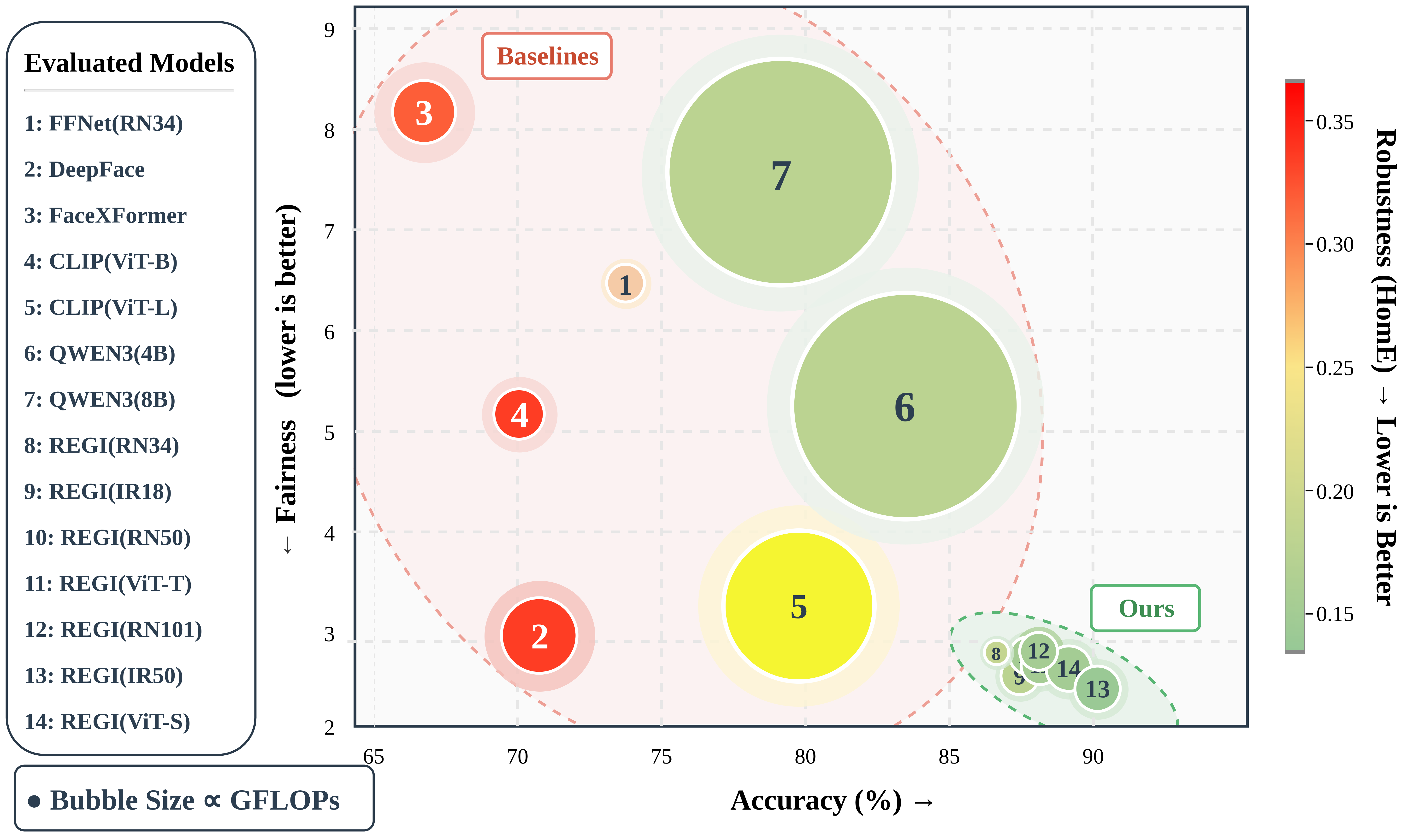}
    \caption{Ethnicity inference results (4 classes) audited using accuracy, fairness, and robustness dimensions on our proposed WEG$^t$ dataset for baselines (FFNet~\citep{Karkkainen2021FairFace}, the DeepFace Library~\citep{serengil2024benchmark}, FaceXFormer~\citep{narayan2025facexformer}), pretrained VLMs~\citep{bai2025qwen3,radford2021learning}, and several instances of the proposed approach.
    Higher values are better for accuracy. \textbf{Lower} values are better for \textbf{fairness}. \textbf{Greener} is better for robustness.
    Circle sizes are proportional to GFLOPs per image, except for QWEN3, which would be too large to fit (we report the numerical value in \autoref{tab_main}).
    An ideal DAI system would be a collapsed circle located at the bottom-right corner of the plot.}
    \vspace{-0.2cm}
    \label{fig_teaser}
\end{figure}
The accuracy of automatic face analysis systems (FAS) has significantly progressed over the past decade, driven by increasingly sophisticated models~\citep{deng2019arcface,kim2022adaface} and the availability of large-scale training datasets~\citep{zhu2023webface260m}.
FAS now powers critical applications, from smartphone authentication to national security infrastructure~\citep{Apple_FaceID_Whitepaper_2017,GAO_21_526_2021,Stodder_Warrick_Atlantic_2022}.
Given this societal impact, it must be not only accurate but also fair to ensure responsible deployment and public trust~\citep{raji2020saving}.
Numerous studies have shown that FAS performance can vary significantly across demographic groups~\citep{Buolamwini2018GenderShades,fournier2025fairer,Grother2019FRVTPart3,gwilliam2021rethinking,kotwal2025review,sarridis2023towards}.
These disparities are attributable to demographic imbalance in training data~\citep{gwilliam2021rethinking,Wu_2023_BMVC,neto2025balancing}, limited data diversity~\citep{fournier2025fairer}, visual variability~\citep{terhorst2021comprehensive}, or suboptimal training procedures~\citep{krishnapriya2020issues,deka2023mmd,kamishima2012fairness}.
While these studies have advanced our understanding of algorithmic bias, they largely overlook a foundational assumption: the reliability of the demographic attribute inference (DAI) process itself.
In practice, attribute inference typically relies on off-the-shelf tools~\citep{kotwal2025review}, such as the FairFace pipeline~\citep{Karkkainen2021FairFace}, referred to as FFNet to avoid any confusion with the FairFace dataset, the DeepFace library~\citep{serengil2024benchmark}, or VLMs~\citep{bai2025qwen3}.
Yet, as illustrated in \autoref{fig_teaser}, these tools offer suboptimal performance and compromise the reliability of downstream attribute analysis.
We thus revisit ethnicity and gender inference and show that significant performance gains can be achieved by carefully curating DAI datasets and replacing the standard end-to-end learning strategy.
We predict four coarse ethnicities (\textit{African}, \textit{Asian}, \textit{Caucasian}, \textit{Indian}) and two genders (\textit{Female}, \textit{Male}) for comparability with existing systems and datasets.
A \textit{segment} denotes one class of the resulting ethnicity $\times$ gender taxonomy.

\textit{First}, we introduce reliable ethnicity and gender inference (\textbf{REGI}), which fits an RBF-SVM head on a frozen face recognition encoder pretrained with an angular-margin loss~\citep{wang2018cosface,deng2019arcface,kim2022adaface}, instead of the end-to-end training or full fine-tuning used by existing tools.
We show that this combination falls within a family of decision functions that offers a robustness guarantee.
Furthermore, we show that on normalized embeddings, this family amounts to modeling each segment as a mixture of von Mises-Fisher (vMF) distributions, and the RBF-SVM head to a likelihood-ratio test between such mixtures centered on its support vectors.

\textit{Second}, we propose \textbf{WEG}, a large curated \textbf{E}thnicity and \textbf{G}ender dataset that resamples \textbf{W}ebFace~\citep{zhu2023webface260m} while emphasizing demographic diversity.
The theory makes diversity an operative lever, since the margin of an identity is large only if the training set covers it.
We aggregate FFNet~\citep{Karkkainen2021FairFace} predictions at the identity level to improve label reliability, boost diversity by matching WebFace identities to seed identities covering a wide range of ethnicities within each coarse category, and separate test and training identities.

\textit{Third}, we advocate for conducting ethnicity and gender auditing across three complementary dimensions: \textbf{accuracy, fairness, and robustness}.
Accuracy underpins correct interpretations; fairness ensures equitable error distribution across groups; robustness, an underexplored property, promotes intra-identity consistency.
We introduce a robustness metric based on the simple yet sound hypothesis:
\textit{An ideal demographic classifier should predict the same segment for all images of the same person.}
We formalize it through an entropy-based metric that generalizes across demographic taxonomies and is controlled by the bound above.

Across various backbones, attribute training datasets, pretraining datasets, and classification heads, REGI simultaneously improves accuracy, fairness, and robustness compared with widely used systems, namely FFNet~\citep{Karkkainen2021FairFace}, DeepFace~\citep{serengil2024benchmark}, and FaceXFormer~\citep{narayan2025facexformer}, as well as large pretrained VLMs, such as CLIP~\citep{radford2021learning} or Qwen3~\citep{bai2025qwen3}, while also being more efficient.
Its RBF-SVM head also outperforms linear and MLP heads, end-to-end training, and fine-tuning.
We release the code, the dataset metadata, and the pretrained models under a restricted-use license limited to fairness auditing and related research (see \autoref{sec:ethics}). \url{https://github.com/afm215/REGI-Face.git}

\section{Related Work}
\label{sec:related}

Fairness evaluation~\citep{raji2020about_face,sarridis2023towards} is needed to comprehensively audit AI-driven face analysis systems deployed in practical applications, including border control~\citep{hidayat2024face}, consumer authentication~\citep{teoh2021face}, public safety~\citep{miethe2025facial}, and face-based payment~\citep{rija2022payment}.
These studies highlight significant performance variation across demographic segments, due to imbalance in face recognition training datasets~\citep{gwilliam2021rethinking,Wu_2023_BMVC}, insufficient data diversity~\citep{fournier2025fairer}, or biases in the architectures or training strategies~\citep{dooley2023rethinking,nagpal2019deep,rezgui2024controllable}.
While understanding and mitigating biases is important, little effort is devoted to the reliability of the demographic attribute inference that enables their conclusions.

\noindent\textbf{Training datasets} are a core component of demographic classification.
In supervised settings, their annotation follows a predefined segmentation, as in RFW~\citep{Wang2019RFW}, BFW~\citep{robinson2020face}, FairFace~\citep{Karkkainen2021FairFace}, and BUPT~\citep{wang2021meta}. All of these datasets are introducing demographic segment balancing, as it impacts the fairness of the models after training.

\noindent\textbf{Training architecture and strategy.}
Ethnicity and gender auditing most often employs models trained specifically for the task.
FFNet~\citep{Karkkainen2021FairFace} is the most widely used demographic classification tool~\citep{d2024openbias,deandres2024good,lee2024vhelm,melzi2024frcsyn} that jointly infers ethnicity, gender, and age.
Also popular, FaceXFormer~\citep{narayan2025facexformer} trains a transformer on a merge of FairFace and UTKFace~\citep{zhang2017age}, while the DeepFace library~\citep{serengil2024benchmark} fully fine-tunes a pretrained model.
Yet, these tools suffer performance limitations (\autoref{tab_main}) that impact any downstream fairness task.
Beyond performance, they also expose a critical reproducibility gap, an issue already raised by the community, especially for FFNet: the training code and sufficient implementation details have not been released, despite numerous replication attempts, including ours.\footnote{\url{https://github.com/joojs/fairface/issues} (Accuracy only reached $75.06\%$ on RFW after a 160-trial hyperparameter search, against $88.08\%$ for the released weights). }
General-purpose VLMs~\citep{radford2021learning,bai2025qwen3} can be applied zero-shot to DAI, but are far less efficient in compute (\autoref{tab_main}).

\noindent\textbf{Hyperspherical geometry and robustness guarantees.}
Face recognition encoders trained with angular-margin losses~\citep{wang2018cosface,deng2019arcface,kim2022adaface} produce $\ell_2$-normalized embeddings for which the von Mises-Fisher (vMF) distribution is the canonical directional model~\citep{hasnat2017vmf,scott2021vmf}.
Motivated by our newly introduced robustness audit dimension, we leverage these ingredients to derive a \textit{per-identity} consistency bound over the natural variability of a person's images and for a class of decision functions defined as log-likelihood ratios of vMF mixtures.
We further characterize the RBF kernel on normalized embeddings~\citep{zhao2018exact} to show that the RBF-SVM head yields a decision function that falls in this class.

\section{Theoretical motivation}
\label{sec:setting}

We motivate REGI by a guarantee that all images of an identity receive the same segment.
Embeddings live on the unit hypersphere $\mathbb{S}^{d-1}$ ($d = 512$ in practice).
The images of an identity $id$ are mapped to i.i.d.\ embeddings $\mathbf{z}\sim Q_{id}$, where $Q_{id}$ is an \emph{arbitrary} distribution on $\mathbb{S}^{d-1}$ with mean direction $\bm{\mu}$.
A $C$-class rule assigns $\hat c(\mathbf{z}) = \argmax_c\, [\,g_c(\mathbf{z}) + \tau_c\,]$ for scores $g_c$ and offsets $\tau_c$, and the \emph{flip probability} of identity $id$ is
\begin{equation}
q_{id} \;:=\; \Pr_{\mathbf{z}\sim Q_{id}}\big( \hat c(\mathbf{z}) \neq \hat c(\bm{\mu}) \big).
\label{eq:flip}
\end{equation}
The guarantee needs no distributional assumption; the vMF distribution~\citep{mardia2009directional} only motivates the decision class, since the log-likelihood ratio between mixtures of vMF components of shared concentration is a difference of log-sum-exp scores.

\begin{definition}[The class $\mathcal{F}_{\kappa_b}$]\label{def:class}
Fix $\kappa_b > 0$. $\mathcal{F}_{\kappa_b}$ is the set of $C$-class rules $\hat c(\mathbf{z}) = \argmax_c\,[\,g_c(\mathbf{z}) + \tau_c\,]$ with offsets $\tau_c\in\mathbb{R}$ and log-sum-exp scores
\begin{equation}
g_c(\mathbf{z}) \;=\; \log \sum_{i=1}^{n_c} w_i^c\, e^{\kappa_b\,\bm{\mu}_i^{c\top}\mathbf{z}},
\label{eq:class}
\end{equation}
with $n_c\ge1$ component centers $\bm{\mu}_i^c \in \mathbb{S}^{d-1}$ and weights $w^c$ in the probability simplex; more generally, $g_c$ may be the continuous version of \eqref{eq:class}, $g_c(\mathbf{z}) = \log\int e^{\kappa_b\bm{\mu}^\top\mathbf{z}}\,d\rho_c(\bm{\mu})$, for a mixing probability distribution $\rho_c$ on $\mathbb{S}^{d-1}$.
Up to the shared normalizer, $g_c$ is the log-density of the vMF mixture $\int \mathrm{vMF}(\bm{\mu},\kappa_b)\,d\rho_c(\bm{\mu})$, and the offsets $\tau_c$ absorb priors and mass imbalance.
\end{definition}

\subsection{A distribution-free, per-identity flip bound}
\label{sec:guarantee}

\begin{theorem}[Distribution-free flip bound]\label{thm:cantelli}
Let $\hat c$ be any $C$-class rule with scores $g_c + \tau_c$ (not necessarily in $\mathcal{F}_{\kappa_b}$), and let $\mathbf{z}\sim Q_{id}$ be arbitrary on $\mathbb{S}^{d-1}$.
Write $c_0 := \hat c(\bm{\mu})$ and, for $c\neq c_0$, $F_c := g_{c_0} + \tau_{c_0} - g_c - \tau_c$, $m_c := \mathbb{E}_{Q_{id}}[F_c]$, and $s_c^2 := \mathrm{Var}_{Q_{id}}[F_c]$.
If $m_c > 0$ for all $c\neq c_0$, then
\begin{equation}
q_{id} \;\le\; \sum_{c\neq c_0} \frac{s_c^2}{s_c^2 + m_c^2}.
\label{eq:cantelli}
\end{equation}
If moreover each $F_c - m_c$ is sub-Gaussian with variance proxy $\sigma_c^2$, then $q_{id} \le \sum_{c\neq c_0} \exp\!\big(-m_c^2/(2\sigma_c^2)\big)$.
\end{theorem}

The proof is in \autoref{app:proofs}.

\begin{proposition}[Geometry of the score moments for $\mathcal{F}_{\kappa_b}$]\label{prop:snr}
For $F_c$ built from \eqref{eq:class}, $\nabla F_c(\bm{\mu}) = \kappa_b\big(\bar{\mathbf m}_{c_0}(\bm{\mu}) - \bar{\mathbf m}_{c}(\bm{\mu})\big)$, with $\bar{\mathbf m}_c(\bm{\mu})$ the softmax-weighted component mean of class $c$ at $\bm{\mu}$.
Let $\Sigma_{id}$ be the tangent covariance of $Q_{id}$ at $\bm{\mu}$.
To second order around $\bm{\mu}$, $m_c \approx F_c(\bm{\mu}) + \tfrac12\,\mathrm{tr}\big(\nabla^2 F_c(\bm{\mu})\,\Sigma_{id}\big)$ and $s_c^2 \approx \nabla F_c(\bm{\mu})^\top \Sigma_{id}\,\nabla F_c(\bm{\mu})$, so
\begin{equation}
\frac{m_c}{s_c} \;\approx\; \frac{\gamma_{\mathrm{lin}}}{\sigma_{id,\hat\nabla}},
\qquad
\gamma_{\mathrm{lin}} := \frac{F_c(\bm{\mu})}{\|\nabla F_c(\bm{\mu})\|},
\qquad
\sigma_{id,\hat\nabla}^2 := \hat\nabla^\top\Sigma_{id}\,\hat\nabla,
\qquad
\hat\nabla := \frac{\nabla F_c(\bm{\mu})}{\|\nabla F_c(\bm{\mu})\|}.
\label{eq:snr}
\end{equation}
Under $Q_{id} = \mathrm{vMF}(\bm{\mu},\kappa_{id})$, $\sigma_{id,\hat\nabla}^2\approx1/\kappa_{id}$ and $q_{id}\lesssim(C-1)\exp(-\kappa_{id}\,\gamma_{\mathrm{lin}}^2/2)$.
\end{proposition}

The SNR is the margin of the identity along the decision direction over its spread in that direction. The classical $\kappa_{id}\times(\text{margin})^2$ exponent is its isotropic special case, which ties the guarantee to angular-margin pretraining that concentrates identities (see \autoref{app:proofs}).

\noindent\textbf{The guarantee is a statement about training-set coverage.}
In any learned instantiation, the components $\bm{\mu}_i^c$ are (functions of) training points, so $m_c$ is large iff same-class components outweigh opposing ones near $\bm{\mu}$ at the scale set by $\kappa_b$.
Empirically, at large $\kappa_b$, $\gamma_{\mathrm{lin}}$ is rank-equivalent to the anchor gap $\delta_{\min}$, the cosine gap between the best-matching same-class component and the opposing ones (Spearman $0.997$).
The SNR denominator, on the other hand, makes the guarantee degrade where the identity's spread along the decision direction is large. Face-recognition angular-margin losses are designed to shrink this spread and model identities as isotropic vMFs.
The flip probabilities in turn control our robustness metric (\autoref{app:proof_home}).
We validate the bound and the SNR ranking out of sample on real face embeddings, for the trained REGI head and for explicit members of $\mathcal{F}_{\kappa_b}$, in \autoref{app:theory_validation}.

\subsection{The RBF-SVM head realizes the class}
\label{sec:implementation}

On $\mathbb{S}^{d-1}$, $\|\mathbf{z}_i - \mathbf{z}\|_2^2 = 2 - 2\,\mathbf{z}_i^\top\mathbf{z}$, so the RBF kernel $K_{\mathrm{RBF}}(\mathbf{z}_i,\mathbf{z}) = e^{-\gamma_{\mathrm{RBF}}\|\mathbf{z}_i - \mathbf{z}\|_2^2} = e^{-\kappa_b} e^{\kappa_b\mathbf{z}_i^\top\mathbf{z}}$, with $\kappa_b = 2\gamma_{\mathrm{RBF}}$, is proportional to a vMF likelihood centered on $\mathbf{z}_i$.
For a binary sub-problem with labels $y_i\in\{\pm1\}$, dual coefficients $\alpha_i>0$, and support vectors $\mathcal{S}$,
\begin{equation}
f(\mathbf{z}) = \sum_{i \in \mathcal{S}} \alpha_i y_i K_{\mathrm{RBF}}(\mathbf{z}_i, \mathbf{z}) + b
= e^{-\kappa_b}\big[\beta_+\, e^{g_+(\mathbf{z})} - \beta_-\, e^{g_-(\mathbf{z})}\big] + b,
\label{eq:svm_mixture_diff}
\end{equation}
where $g_\pm$ are scores (\eqref{eq:class}) on the support vectors of each class, with weights $w_i^\pm = \alpha_i/\beta_\pm$ and dual masses $\beta_\pm = \sum_{i\in\mathcal{S}:\, y_i=\pm1}\alpha_i$.
For $b = 0$, $\operatorname{sign} f$ is the rule $\argmax_{\pm}[g_\pm + \tau_\pm]$ with $\tau_\pm = \log\beta_\pm$: a log-likelihood ratio test between two vMF mixtures of support vectors.
A nonzero intercept still keeps the head in the class since, on $\mathbb{S}^{d-1}$, a constant is itself a vMF mixture of uniformly distributed centers. A nonzero intercept $b$ hence adds a uniform component to the mixture of the class it favors. $\operatorname{sign} f$ then simply becomes the rule $\argmax_{\pm}[\tilde g_\pm + \tilde\tau_\pm]$ between the augmented mixtures (\autoref{prop:svm_member}). 
With or without an intercept, the decision statistic remains the score gap $F_c = \tilde g_{c_0} + \tilde\tau_{c_0} - \tilde g_c - \tilde\tau_c$ of \autoref{thm:cantelli}, with $c_0 := \hat c(\bm{\mu})$ and $c$ the other class. Its zero-level set is the SVM boundary, and the flip event is exactly $\{F_c(\mathbf{z}) \le 0\}$.
With more than two classes, we perform votes over one-vs-one binary heads. Therefore, since a class that wins all its duels wins the vote, \autoref{thm:cantelli} holds verbatim with $F_c$ the duel between $c_0$ and $c$ (\autoref{cor:ovo}), and the coverage reading applies duel by duel (\autoref{sec:sup_theory_proof}).

\section{Ethnicity and gender attribute inference}
\label{sec:method}

\begin{figure}[t]
    \centering
    \includegraphics[width=\linewidth]{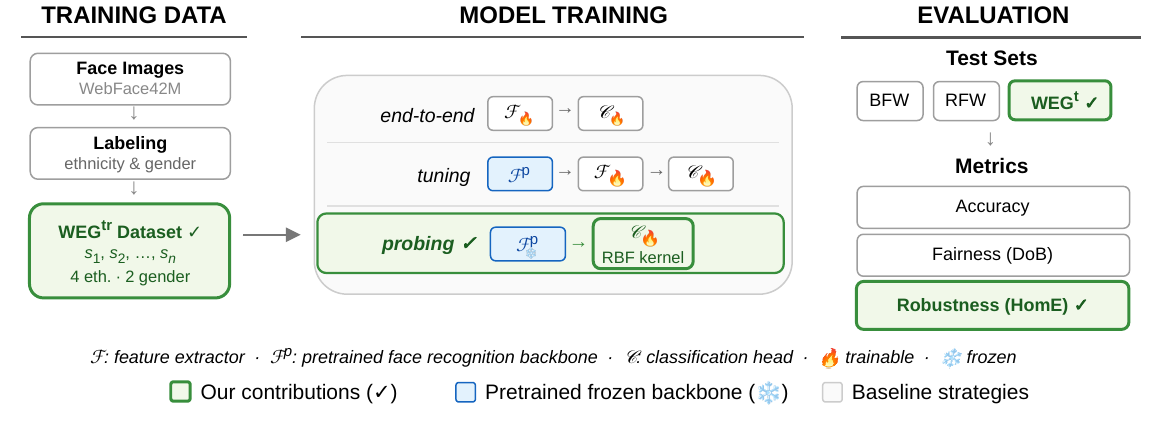}
    \caption{Pipeline for training and evaluating demographic attribute inference ($s_i$ - ethnicity + gender segments ($n=8$); $\mathcal{F}$ - feature extractor; $\mathcal{F}^p$ - pretrained $\mathcal{F}$, $\mathcal{C}$ - classification head). \textcolor{applegreen}{Our contributions} are in green. We compare our probing strategy with end-to-end training~\citep{Karkkainen2021FairFace,narayan2025facexformer} and full fine-tuning~\citep{serengil2024benchmark}.}
    \label{fig_pipeline}
\end{figure}

By \autoref{sec:guarantee}, the margin of an identity is large only if a well-weighted same-segment component sits near its mean embedding. Since the components of the RBF-SVM head are training points (\autoref{sec:implementation}), the training set must cover each segment, including its fine-grained sub-populations.
\autoref{fig_pipeline} illustrates DAI pipelines and our contributions:
\textbf{(1)} a diversified training set sampled from WebFace42M~\citep{zhu2023webface260m} after reliable majority voting for demographic labeling,
\textbf{(2)} a transfer-learning-inspired training that combines pretrained face recognition encoders and the RBF-SVM head,
\textbf{(3)} a challenging test set also sampled from WebFace42M,
\textbf{(4)} a robustness metric that quantifies intra-identity prediction consistency.

\subsection{Ethnicity and gender datasets (WEG)}
\label{subsec_dataset}
A curated dataset includes a set $S = \{s_1, \dots, s_n\}$ of demographic segments (combination of Ethnicity+Gender).
Ethnicity is defined using the predefined categories \textit{African, Asian, Caucasian, Indian}~\citep{Karkkainen2021FairFace,wang2021meta}, used here for comparability with previous DAI systems~\citep{Karkkainen2021FairFace,narayan2025facexformer,serengil2024benchmark}. 
We justify this choice against the skin-color scheme in \autoref{sec:supp_results_robustness}.
We encode gender using the \textit{female} and \textit{male} segments. Any such scheme reduces the diversity of human faces into a finite set of classes~\citep{gwilliam2021rethinking,khan2021one,popescu2022face}, raising ethical and technical challenges.
Since labeling is expensive, we combine ethnicity and gender inference in WebFace42M~\citep{zhu2023webface260m}, leveraging intra-identity consistency to consolidate labels, and we diversify the dataset across fine-grained ethnicities within each coarse category, using an auxiliary seed dataset whose images are only used to drive diversification.

\noindent\textbf{Seed dataset.}
We prompted GPT-5.1 to generate up to 100 male and 100 female names of living or 21st-century-active people for each of 270 fine-grained ethnicities, collected 60 images per name, and filtered them following~\citet{Cao2018VGGFace2} (99.3\% accuracy on 100 manually verified identities).
Coarse ethnicity and gender are inferred per image by FFNet and aggregated at the identity level by majority vote, which yields 244, 164, 241, and 211 fine categories for the African, Asian, Caucasian, and Indian ethnicities (details in \autoref{sec:supp_datasets}). 

\noindent\textbf{Identity-level labels.}
We retain the majority label of an identity only when it gathers at least 60\% of the votes. If errors were independent across the $N$ images of an identity, the label would be correct with probability $\sum_{k=\lceil 0.6N \rceil}^{N} \binom{N}{k} p^{k}(1-p)^{N-k}$ for a per-image accuracy $p$, i.e., above 99.6\% at $N=20$ for $p = 0.83$ (FFNet accuracy on BUPT). The independence hypothesis is however a strong one, so we verify in practice that we indeed obtain significant gains when aggregated. Against BUPT metadata, the retained BUPT aggregated labels are 95.5\% accurate, hence removing nearly three quarters of the per-image errors, bringing the error rate below 5\%. Aggregation thus strongly mitigates the circularity of using an automatic annotator. The remaining error can come from different causes we do not measure separately: dependence in annotation error, errors in the BUPT metadata, or different labelling convention between FairFace and BUPT (\autoref{app:subsec:majority_voting}).

\noindent\textbf{WebFace resampling.}
We randomly split the 2M labeled WebFace42M identities (after removing the 28k identities used for training the backbones) into 80\%, 10\%, and 10\% for training, validation, and test (WEG$^{tr}$, WEG$^v$, and WEG$^t$) before any labeling or sampling step, which ensures there is no identity contamination between the three subsets.
We associate each WebFace identity with its closest seed identity in the embedding space of an AdaFace model~\citep{kim2022adaface}, discard identities whose coarse ethnicity or gender differs from their proxy seed, and retain identities with at least 20 images whose gender and ethnicity consistency exceed 75\% and 60\%.
These associations are only proxies for diversification and should not be regarded as ethnicity attributions.
WEG$^v$ and WEG$^t$ are sampled uniformly among coarse ethnicities, then among their fine ethnicities.
For WEG$^{tr}$, motivated by the training coverage discussion in \autoref{sec:guarantee}, we sample a coarse group $g$ uniformly, then a fine ethnicity $e$ with probability proportional to $p^*(g|e)$, the Kullback--Leibler projection of the empirical conditional $p(g|e)$ onto the distributions whose group masses $\sum_e p^*(g|e)$ are equal, computed by iterative proportional fitting~\citep{csiszar1975divergence}.
This condition is necessary and sufficient for the sampled data to keep $p^*(g|e)$ with uniform fine-grained marginals (\autoref{app_training_sampling}), i.e., to cover every fine-grained sub-population without distorting how it overlaps the coarse groups.

\noindent \textbf{Dataset Resulting composition}. WEG$^{tr}$, WEG$^v$, and WEG$^t$ are respectively containing (20k identities, 40 images/identity), and (2400 identities, 40 images/identity) for both WEG$^v$, and WEG$^t$. While the main paper focuses on the gains for training on WEG$^{tr}$, we characterize the benefits of WEG$^t$ in \autoref{app:benchmark_comparison} 

\subsection{Model training (REGI)}
\label{subsec_model}
Widely used DAI models, comprising a feature extractor $\mathcal{F}$ and a classifier $\mathcal{C}$, still rely on training from scratch~\citep{Karkkainen2021FairFace,narayan2025facexformer} or full fine-tuning~\citep{serengil2024benchmark}, despite the proven benefits of transfer learning~\citep{sharif2014cnn} in related face analysis tasks~\citep{narayan2025facexbench,amato2019face}.
Prior DAI works that employed pretraining~\citep{hunanyan2020race,kalkatawi2024ethnicity} typically started from ImageNet models with linear heads, on the common assumption that the segments are linearly separable~\citep{Karkkainen2021FairFace,sarridis2023towards}, an assumption already questioned for age~\citep{paplham2024call}.
We instead train $\mathcal{C}$ on top of a frozen face recognition backbone $\mathcal{F}^p$ pretrained with an angular-margin loss, which concentrates identities on the hypersphere, and use an RBF-SVM head, which realizes the class covered by the guarantee (\autoref{sec:implementation}).

\subsection{Robustness as complementary evaluation dimension}
\label{subsec_metrics}
DAI evaluation typically involves accuracy metrics, often complemented by fairness indicators~\citep{sarridis2023towards,fournier2025fairer}, and improvements in one may degrade the other~\citep{zarei2025privacy}.
We introduce robustness as a complementary dimension: a reliable attribute classifier should produce consistent predictions for different images of the same identity, despite variations in illumination, pose, and resolution~\citep{merler2019diversity,Thong2023BeyondSkinTone}.
Consider $D$ identities, identity $id$ being represented by $N_{id}$ images $I^{id}_j$, and a labeling function $f$ with $C$ classes.
With $p_{id}^k = \frac{1}{N_{id}} \sum_{j} \delta_{f(I^{id}_j)=k}$ the relative frequency of label $k$ for identity $id$, the \textbf{homogeneity entropy} is
\begin{equation}\label{eq:def_HomE}
\mathrm{HomE} = \frac{1}{D} \sum_{id}\frac{1}{\log C}\sum_k - p_{id}^k \log p_{id}^k .
\end{equation}
Lower values indicate higher robustness.
HomE is \textbf{taxonomy-agnostic}, since it only requires identity labels, and it is controlled by the flip probabilities of \autoref{sec:guarantee} (\autoref{app:proof_home}).
Accuracy, fairness, and robustness form the three-axis protocol with which we audit DAI systems.

\section{Experiments}
\label{sec:expe}

\subsection{Experimental setup}

\noindent\textbf{Baselines.}
We compare REGI with task-specific DAI pipelines and generalist VLMs.
The first category includes:
(1) FFNet~\citep{Karkkainen2021FairFace}, which trains a ResNet34 (RN34)~\citep{he2016deep} end-to-end on a publicly released DAI subset combined with unavailable proprietary data;
(2) the DeepFace library~\citep{serengil2024benchmark}\footnote{Not to be confounded with the original DeepFace publication~\citep{taigman2014deepface}.}, which fully fine-tunes a VGGFace model~\citep{parkhi2015deep} pretrained for face recognition on data from multiple DAI sources; and
(3) FaceXFormer~\citep{narayan2025facexformer}, which implements multi-task end-to-end training of a Swin-B model on UTKFace~\citep{zhang2017age} and FairFace.
The second category includes CLIP~\citep{radford2021learning} with ViT-B and ViT-L backbones and QWEN3-VL-Instruct~\citep{bai2025qwen3} with 4B and 8B parameters.

\noindent\textbf{Test datasets and metrics.}
BFW~\citep{bias3} and WEG$^t$ employ a common four-class ethnicity and two-gender segmentation and include multiple samples per identity, enabling accuracy, fairness, and robustness evaluation.
RFW~\citep{Wang2019RFW} includes per-sample ethnicity but not enough images per identity, so we use it only for the accuracy and fairness of ethnicity predictions.
We report accuracy, the degree of bias (DoB), computed as the standard deviation of per-group accuracies, for fairness, and HomE (\autoref{eq:def_HomE}) for robustness. Additional robustness measures are described in \autoref{sec:supp_metrics}.

\noindent\textbf{Ethnicity and gender inference pipelines.}
In \autoref{tab_main}, we fix the pretraining dataset (28k identities and 1.4M WebFace42M samples balanced across ethnicity and gender), the classification head (RBF-SVM), and the attribute training dataset (WEG$^{tr}$), and report a compact (ResNet18, RN18~\citep{he2016deep}) and our best (iResNet50, IR50~\citep{deng2019arcface}) backbone, with the InsightFace implementation.
We detail the experimental setup in \autoref{sec:supp_datasets}.

\begin{table}[t]
\centering
\resizebox{\linewidth}{!}{
\begin{tabular}{l|c|c|ccc|ccc|cc|cc|cc|cc}
\toprule
\multirow{3}{*}{} &
\multirow{3}{*}{\rotatebox{75}{Arch.}} &
\multirow{3}{*}{\rotatebox{75}{\#GFLOP}} &
\multicolumn{8}{c}{\large Ethnicity} &
\multicolumn{6}{c}{\large Gender} \\
\cmidrule(lr){4-11}\cmidrule(lr){12-17}
& & &
\multicolumn{3}{c}{Accuracy $\uparrow$} &
\multicolumn{3}{c}{Fairness $\downarrow$} &
\multicolumn{2}{c}{Robust. $\downarrow$} &
\multicolumn{2}{c}{Accuracy $\uparrow$} &
\multicolumn{2}{c}{Fairness $\downarrow$} &
\multicolumn{2}{c}{Robust. $\downarrow$} \\
\cmidrule(lr){4-6}\cmidrule(lr){7-9}\cmidrule(lr){10-11}
\cmidrule(lr){12-13}\cmidrule(lr){14-15}\cmidrule(lr){16-17}
& & &
\rotatebox{65}{BFW} & \rotatebox{65}{RFW} & \rotatebox{65}{WEG$^t$} &
\rotatebox{65}{BFW} & \rotatebox{65}{RFW} & \rotatebox{65}{WEG$^t$} &
\rotatebox{65}{BFW} & \rotatebox{65}{WEG$^t$} &
\rotatebox{65}{BFW} & \rotatebox{65}{WEG$^t$} &
\rotatebox{65}{BFW} & \rotatebox{65}{WEG$^t$} &
\rotatebox{65}{BFW} & \rotatebox{65}{WEG$^t$} \\
\midrule

FFNet & RN34 & 1.94 &
87.9 & 88.1 & 74.4 & 3.50 & 4.10 & 6.44 & 0.19 & 0.29 &
96.3 & 91.4 & 2.01 & 0.9 & 0.13 & 0.28 \\

DeepFace & VGG16 & 31.06 &
82.3 & 82.3 & 71.4 & 1.72 & 3.15 & 2.96 & 0.29 & 0.37 &
85.4 & 74.8 & 26.9 & 47.4 & 0.31 & 0.33 \\

FaceXF. & Swin-B & 30.92 &
84.7 & 83.4 & 67.2 & 3.54 & 3.11 & 8.25 & 0.23 & 0.33 &
95.1 & 89.3 & 0.97 & 4.64 & 0.12 & 0.21 \\

CLIP & ViT-B & 8.74 &
83.3 & 83.3 & 70.7 & 5.23 & 3.37 & 5.14 & 0.21 & 0.36 &
73.3 & 79.2 & 53.2 & 39.8 & 0.44 & 0.42 \\

CLIP & ViT-L & 155.4 &
87.6 & 89.2 & 80.8 & 2.83 & \underline{1.60} & 3.20 & 0.20 & 0.25 &
68.0 & 75.1 & 63.9 & 48.3 & 0.38 & 0.39 \\

QWEN3 & 4B & 1101 &
93.6 & 92.8 & 83.9 & 2.28 & 2.40 & 5.15 & \underline{0.11} & 0.19 &
\underline{98.2} & \underline{95.4} & \underline{0.87} & 2.10 & \underline{0.07} & \underline{0.16} \\

QWEN3 & 8B & 1973 &
89.7 & 90.9 & 80.3 & 4.82 & 3.81 & 7.45 & 0.16 & \underline{0.18} &
\textbf{99.1} & \textbf{95.5} & 1.65 & 2.30 & \textbf{0.05} & \textbf{0.15} \\

\midrule

\textbf{REGI} & RN18 & 0.98 &
\underline{94.0} & \underline{93.4} & \underline{86.2} & \underline{1.34} & 1.93 & \underline{2.93} & \underline{0.11} & 0.22 &
96.9 & 91.9 & \textbf{0.86} & \underline{0.82} & 0.11 & 0.26 \\

\textbf{REGI} & IR50 & 12.64 &
\textbf{95.9} & \textbf{95.8} & \textbf{90.8} & \textbf{0.95} & \textbf{1.22} & \textbf{2.52} & \textbf{0.07} & \textbf{0.13} &
97.9 & 94.7 & 1.14 & \textbf{0.11} & \underline{0.07} & 0.19 \\

\bottomrule
\end{tabular}
}
\caption{Comparison of ethnicity and gender inference based on accuracy, fairness, and robustness dimensions. We evaluate REGI (with RBF kernel) with two backbones and a fixed pretraining dataset (1.4M images), our diversified dataset (WEG$^{tr}$) against competitive baselines. \textbf{REGI}: ours. Best results in bold, second-best underlined; REGI with other backbones are compared in \autoref{tab_backbones_full}. Despite the gap in backbone size, REGI yields remarkably stable results on both IR50 and RN18, still showing competitive performance on the latter.}
\label{tab_main}
\end{table}

\subsection{Main results}
\label{subsec_main_res}

\autoref{tab_main} shows that REGI variants improve ethnicity prediction across all datasets and evaluation dimensions, and are second-best after the much larger QWEN3 models for gender.

\noindent\textbf{Ethnicity.}
REGI outperforms the baselines trained specifically for the attribute for all audited dimensions and datasets.
Accuracy gains range from 7 to 16 points relative to FFNet, with larger gains for DeepFace and FaceXFormer, and fairness and robustness scores are at least halved in all three cases.
The differences remain significant with the compact RN18 backbone, which requires half the GFLOPs of the RN34 used by FFNet.
Among the generalist baselines, which employ much larger architectures and pretraining datasets, QWEN3-4B comes closest to REGI, but still lags behind by 2 to 7 accuracy points, doubles the fairness metric, is roughly 50\% higher on robustness, and its inference is orders of magnitude slower.
Performance differences between compact and larger REGI backbones remain modest (\autoref{sec:supp_backbones}).

\noindent\textbf{Gender.}
This inference is simpler~\citep{Karkkainen2021FairFace}, and REGI again outperforms the three task-specific baselines and the two CLIP versions.
The QWEN3 models improve accuracy by 1 point compared with the best REGI versions and are more robust, but remain less fair, at the cost of much worse efficiency (GFLOP column of \autoref{tab_main}).

\noindent\textbf{Test dataset.}
WEG$^t$ is more challenging than BFW and RFW for both attributes and the three evaluation dimensions: the remaining error rate is roughly twice as high for ethnicity and nearly five times higher for gender, as an effect of the emphasis on diversification during its curation (\autoref{app:benchmark_comparison}).
Finally, REGI with RN18 outperforms FFNet with the larger RN34, which rules out that the gains of REGI come from backbone capacity alone.

\subsection{Ablation study}
\label{subsec_ablation}
We assess the classification head, the attribute training dataset, the pretraining size, and the training strategy for ethnicity, the more challenging attribute, with an IR50 backbone pretrained on 1.4M WebFace images unless indicated otherwise; further ablations are in \autoref{sec:supp_ablations}.

\noindent\textbf{Classification head.}
In addition to the RBF-SVM, we test (1) FC, the standard fully-connected linear layer; (2) LIN, a linear SVM head; and (3) MLP, two 512-dimensional layers with ReLU, the head recommended for age prediction by~\citet{paplham2024call}.
The RBF head provides the best performance in \autoref{tab_ablation_head_dataset}, followed by the MLP, the linear SVM, and FC.
This is consistent with \autoref{sec:implementation}: among the tested heads, only the RBF-SVM realizes the vMF-mixture class $\mathcal{F}_{\kappa_b}$, and the gap between MLP and RBF rules out that non-linearity alone explains the gains.

\begin{table}[t]
\setlength{\tabcolsep}{6pt} 
\renewcommand{\arraystretch}{1.05}
\small
\resizebox{0.99\linewidth}{!}{
\begin{tabular}{l
  S[table-format=2.1] S[table-format=2.1] S[table-format=2.1] S[table-format=2.1]
  S[table-format=2.1] S[table-format=2.1] S[table-format=2.1] S[table-format=2.1]
  S[table-format=2.1] S[table-format=2.1] S[table-format=2.1] S[table-format=2.1]}
\toprule
 & \multicolumn{4}{c}{\textbf{WEG}$^{\text{t}}$}
 & \multicolumn{4}{c}{\textbf{BFW}}
 & \multicolumn{4}{c}{\textbf{RFW}} \\
\cmidrule(lr){2-5} \cmidrule(lr){6-9} \cmidrule(lr){10-13}
\textbf{Training}
 & \textbf{FC} & \textbf{LIN} & \textbf{MLP} & \textbf{RBF}
 & \textbf{FC} & \textbf{LIN} & \textbf{MLP} & \textbf{RBF}
 & \textbf{FC} & \textbf{LIN} & \textbf{MLP} & \textbf{RBF} \\
\midrule
FairFace          & 70.1 & 75.2 & 71.7 & \textit{75.3} & 79.2 & 83.7 & 82.6 & \textit{85.9} & 80.1 & 85.3 & 82.4 & \textit{86.2} \\
BUPT              & 81.7 & 81.7 & 84.0  & \textit{87.9} & 90.5 & 90.6 & 93.7  & \textit{95.6} & 90.4 & 90.6 & 93.2  & \textit{95.2} \\
\textbf{WEG$^{\text{tr}}$} & \textbf{83.1} & \textbf{84.1} & \textbf{89.2} & \textbf{\textit{90.8}} & \textbf{91.0} & \textbf{91.6} & \textbf{95.5} & \textbf{\textit{95.9}} & \textbf{90.9} & \textbf{91.3} & \textbf{94.8} & \textbf{\textit{95.8}} \\
\bottomrule
\end{tabular}}
\caption{Impact of the classification head and of the ethnicity training dataset. \textit{Best results for the classification head}. \textbf{Best results for the ethnicity training dataset.}}
\label{tab_ablation_head_dataset}
\end{table}

\begin{table}[ht]
\setlength{\tabcolsep}{6pt}
\renewcommand{\arraystretch}{1.05}
\small

\begin{subtable}[t]{0.63\linewidth}
\centering
\resizebox{\linewidth}{!}{
\begin{tabular}{l |
  S[table-format=1.1]
  S[table-format=1.1]
  S[table-format=1.1]
  S[table-format=1.1]
  S[table-format=1.1]
  S[table-format=1.1]}
\toprule
 & \multicolumn{1}{c}{\textbf{90K}}
 & \multicolumn{1}{c}{\textbf{180K}}
 & \multicolumn{1}{c}{\textbf{360K}}
 & \multicolumn{1}{c}{\textbf{700K}}
 & \multicolumn{1}{c}{\textbf{1.4M}}
 & \multicolumn{1}{c}{\textbf{4M}} \\
\midrule
\textbf{WEG$^{t}$} & 82.3 & 85.4 & 87.6 & 89.4 & 90.8 & \textbf{91.2} \\
\textbf{BFW}       & 91.5 & 93.6 & 94.6 & 95.2 & 95.9 & \textbf{96.2} \\
\textbf{RFW}       & 91.0 & 92.9 & 94.1 & 95.2 & \textbf{95.8} & 95.6 \\
\bottomrule
\end{tabular}}
\caption{Impact of face recognition pretraining dataset size on ethnicity accuracy (\%) with the RBF head trained on WEG$^{tr}$. Last column is the model trained by~\citet{kim2022adaface} on WebFace4M.}
\label{tab_ablation_nb_imgs_backbone}
\end{subtable}
\hfill
\begin{subtable}[t]{0.35\linewidth}
\centering
\resizebox{\linewidth}{!}{
\begin{tabular}{l |
  S[table-format=2.1]
  S[table-format=2.1]
  S[table-format=2.1]}
\toprule
 & \multicolumn{1}{c}{\textbf{E2E}}
 & \multicolumn{1}{c}{\textbf{FT}}
 & \multicolumn{1}{c}{\textbf{RBF}} \\
\midrule
\textbf{WEG$^{t}$} & 78.1 & 89.6 & \textbf{90.8} \\
\textbf{BFW}       & 87.0 & 95.8 & \textbf{95.9} \\
\textbf{RFW}       & 87.7 & 95.2 & \textbf{95.8} \\
\bottomrule
\end{tabular}}
\caption{Impact of training strategies for ethnicity accuracy (\%). FT and RBF pretraining uses 1.4M images. WEG$^{tr}$ is used for training.}
\label{tab_ablation_training_strategy}
\end{subtable}
\end{table}

\noindent\textbf{Ethnicity training dataset.}
With the same pretraining configuration, WEG$^{tr}$ outperforms FairFace and BUPT for all test datasets and classification heads (\autoref{tab_ablation_head_dataset}), with a larger margin on WEG$^t$, the most challenging test dataset.
WEG and BUPT have similar sizes and numbers of identities; the main difference lies in the emphasis of WEG on fine-grained ethnic diversity, i.e., on the coverage of each segment, which is the lever identified by \autoref{sec:guarantee}.
The size difference does not explain the gap with FairFace, since WEG$^{tr}$ outperforms it even when smaller (\autoref{sec:supp_ablations}), and the gains observed for every head rule out that the benefit of WEG is specific to the RBF-SVM.

\noindent\textbf{Pretraining size and training strategy.}
Accuracy increases with the pretraining size up to 1.4M images and saturates beyond (\autoref{tab_ablation_nb_imgs_backbone}), probably as an effect of the ethnicity imbalance of the full WebFace dataset; this increase is consistent with the isotropic reading of \autoref{prop:snr}, since stronger pretraining concentrates identities.
Among the training strategies of \autoref{fig_pipeline} (\autoref{tab_ablation_training_strategy}), probing outperforms fine-tuning and end-to-end training, both carefully optimized with Optuna, in addition to being faster to train.
Probing outperforms end-to-end training even with the smallest pretraining dataset (82.3 vs.\ 78.1 on WEG$^t$), which rules out that the gains of REGI arise solely from strong pretraining: face recognition is a suitable pretraining task for ethnicity and gender inference and, advantageously, replaces end-to-end training.

\section{Limitations and Ethics}
\label{sec:lims_and_ethics}

\noindent\textbf{Looseness and estimation of the guarantee.}
\autoref{thm:cantelli} is a first distribution-free bound, which we further refine under vMF assumption. It pays for it with a polynomial rate: for instance, the bound averages 
$\approx 0.5$ against $\approx 0.2$ for a stress-test rule (\autoref{app:theory_validation}). Given the gap between the bound and the results obtained in practice, we leave for future work the search of a tighter bound associated to functions of the $F_c$ family. 
The moments are estimated from at most 40 images per identity, hence the out-of-sample protocol, under which score residuals have heavier tails than in-sample; the sub-Gaussian variant is therefore only a remark.
It is important to note that the guarantee assumes i.i.d.\ images given the identity, while the images of an identity may share capture conditions. Similarly, we simplify the theoritical framework by assuming that identity distribution can be modelized by isotropic vMFs with constant $\kappa$. While motivated by the angular loss formulations, such property may not hold in practice.
Finally, the coverage reading is supported by correlations and by the training-dataset ablation, not by a precise causal intervention on the training set, which we leave for future work.

\noindent\textbf{Model size, interpretability, and attribute completeness.}
We focus on compact models, but larger architectures and pretraining datasets bring modest gains, which calls for a performance-computation tradeoff, and the learned features remain opaque.
We focus on ethnicity and gender because these attributes are stable at the identity level, so that labels can be aggregated and intra-identity consistency is meaningful; age varies within each identity, and \citet{paplham2024call} recommend strong pretraining followed by non-linear probing for it, a finding that resonates with ours.

\noindent\textbf{Ethical risks and potential misuse.}
The pipeline, designed for fairness auditing, could be repurposed for surveillance, profiling, or discrimination, and raises concerns around consent, privacy, and bias amplification; technical safeguards alone are insufficient (see the ethics statement).

\clearpage

\section{Conclusion}
\label{sec:conclusion}
We revisit the inference of ethnicity and gender and propose diverse training and test sets for these tasks.
We implement a transfer-learning-based pipeline that combines a model pretrained for face recognition and an RBF-SVM head, motivated by a distribution-free, per-identity bound on intra-identity consistency that is measurable from the images of an identity, reads as a signal-to-noise ratio, and ties robustness to pretraining concentration and training-set coverage.
We add robustness as a third audit dimension and demonstrate consistent performance for ethnicity and an interesting performance-efficiency balance for gender.
Looking ahead, we will evaluate larger pretrained models while preserving the emphasis on dataset diversity, test the coverage reading by targeted interventions on the training set, and address age with automatically labeled, diversified datasets.

\ificlrfinal
\section*{Acknowledgement}
\label{sec:acknowledgement}
\addcontentsline{toc}{section}{Acknowledgement}

This work was partly supported by the SHARP ANR project ANR-23-PEIA-0008 in the context of the France 2030 program.
It was provided with computer and storage resources by GENCI at IDRIS thanks to the grant 2024-AD011014868R1 on the supercomputer Jean Zay's the CSL, H100 and A100 partition.
\fi

\section*{Ethics statement}
\label{sec:ethics}
\addcontentsline{toc}{section}{Ethics statement}

This work predicts perceived ethnicity and gender from face images.
We consider the risks of such technology serious and address them explicitly.

\noindent\textbf{On the taxonomy.}
We predict four coarse ethnicity categories and two genders because they are the categories used by the benchmarks and systems our results must be comparable with~\citep{Karkkainen2021FairFace,Wang2019RFW,wang2021meta}. We also leverage finer ethnicity categories to drive diversification within test and training sets.
We do not claim these categories are natural, exhaustive, or an adequate description of human diversity: ethnicity is a social construct mixing cultural and origin-based dimensions~\citep{ford2005conceptualizing}, individuals can legitimately be placed in different coarse categories, and gender is not binary.
Any partition of human appearance into finitely many classes is open to criticism~\citep{khan2021one,kotwal2025review}.
Our position is methodological: whichever taxonomy an audit adopts, its adequacy should be measured rather than assumed, and the taxonomy-agnostic robustness metric of \autoref{subsec_metrics} permits such a comparison across label spaces (\autoref{sec:supp_results_robustness}).

\noindent\textbf{On intended and forbidden use.}
Demographic inference on faces is a biometric categorization technology and is treated as sensitive under, among others, the EU AI Act.
We release the DAI tool under a restricted-use license permitting \emph{only} aggregate fairness measurement, bias diagnosis, and bias mitigation research.
The license explicitly forbids individual-level profiling, identification, authentication, surveillance, targeting, and any decision-making about individuals.
We are aware that a license is not an enforcement mechanism; we consider the alternative, leaving fairness auditors dependent on less accurate and less robust tools, to be worse.

\noindent\textbf{On the data.}
WEG is resampled from WebFace42M~\citep{zhu2023webface260m} and inherits its collection conditions; we release metadata and identity lists rather than redistributing images. The metadata contain the inferred coarse ethnicity and gender of each WEG identity, which are needed to audit and train annotators. Like the code and models, they are released only under the restricted-use license above, which prohibits demographic attribute inference as a primary objective, standalone task, or service (e.g., targeted marketing or customer profiling).
Seed identities are public figures with a documented public presence.
Demographic labels are algorithmically produced with a measured error rate and must not be interpreted as statements about any individual's actual identity, ancestry, or self-identification; the identity-to-seed matching of \autoref{subsec_dataset} is a diversification device only.

\section*{Reproducibility statement}
\label{sec:repro}
\addcontentsline{toc}{section}{Reproducibility statement}

All theoretical results are stated with their assumptions in \autoref{sec:setting} and \autoref{sec:guarantee}; the proofs are given in \autoref{app:proofs}, and the derivation of the RBF-SVM as a member of $\mathcal{F}_{\kappa_b}$ in \autoref{sec:sup_theory_proof}.
The validation protocol of the bound (rule, components, bandwidth, split, and out-of-sample protocol) is described in \autoref{app:theory_validation}.
WEG construction is specified end to end in \autoref{subsec_dataset}, \autoref{app_training_sampling}, and \autoref{sec:supp_datasets}: seed collection and filtering, the $80/10/10$ identity split preceding all labeling, the supermajority thresholds ($75\%$ gender, $60\%$ ethnicity, $\geq 20$ images per identity), and the iterative proportional fitting procedure.
Training configurations, including the hyperparameter search of the end-to-end and fine-tuning baselines, are reported in \autoref{sec:supp_datasets}.
We release the dataset metadata, the full training and inference code, the pretrained models, and the evaluation toolkit, under the restricted-use license described above.

\section*{Statement on the use of large language models}
\label{sec:llm}
\addcontentsline{toc}{section}{Statement on the use of large language models}

An LLM was used as a component of the research method.
To build the seed dataset of \autoref{subsec_dataset}, we prompted GPT-5.1 with a list of $270$ fine-grained ethnicities and requested up to $100$ male and $100$ female names of living or 21st-century-active public figures per ethnicity.
The model was used only as a name-retrieval device: every generated entry was subsequently filtered, and the collected face images were filtered by an embedding-based procedure following~\citet{Cao2018VGGFace2} and manually verified on $100$ identities ($99.3\%$ accuracy).
The LLM produced no demographic label used in the paper: coarse ethnicity and gender labels come from the identity-level aggregation of \autoref{subsec_dataset}.
This step inherits the coverage bias of the LLM over public figures, which is one reason the seed set is used only as a diversification prior.
LLMs were also used for editing assistance on the manuscript, i.e., to correct the grammar, spelling, and sentence structure of text written by the authors; all technical content, proofs, experiments, and claims are the authors'.

\bibliography{iclr2027_conference}

@String(CVPR= {IEEE Conf. Comput. Vis. Pattern Recog.})

@String(ICCV= {Int. Conf. Comput. Vis.})

@String(ECCV= {Eur. Conf. Comput. Vis.})

@String(BMVC= {Brit. Mach. Vis. Conf.})

@String(AAAI = {AAAI})

@String(CVPR  = {CVPR})

@String(ICCV  = {ICCV})

@String(ECCV  = {ECCV})

@String(BMVC  =	{BMVC})

@article{bai2025qwen3,
  title={Qwen3-vl technical report},
  author={Bai, Shuai and Cai, Yuxuan and Chen, Ruizhe and Chen, Keqin and Chen, Xionghui and Cheng, Zesen and Deng, Lianghao and Ding, Wei and Gao, Chang and Ge, Chunjiang and others},
  journal={arXiv preprint arXiv:2511.21631},
  year={2025}
}

@article{ford2005conceptualizing,
  title={Conceptualizing and categorizing race and ethnicity in health services research},
  author={Ford, Marvella E and Kelly, P Adam},
  journal={Health services research},
  volume={40},
  number={5p2},
  pages={1658--1675},
  year={2005},
  publisher={Wiley Online Library}
}

@inproceedings{Buolamwini2018GenderShades,
  title        = {Gender Shades: Intersectional Accuracy Disparities in Commercial Gender Classification},
  author       = {Buolamwini, Joy and Gebru, Timnit},
  booktitle    = {Proceedings of the 1st Conference on Fairness, Accountability and Transparency (FAT*)},
  pages        = {77--91},
  year         = {2018}
}

@inproceedings{gong2020joint_debiaising,
    author = {Sixue Gong and Xiaoming Liu and A Jain},
    title = {Jointly de-biasing face recognition and demographic attribute estimation},
    booktitle = ECCV,
    pages = {330-347}, 
    year = 2020
}

@InProceedings{equlizeodddemographocparity,
  title =        {A Reductions Approach to Fair Classification},
  author =       {Agarwal, Alekh and Beygelzimer, Alina and Dudik, Miroslav and Langford, John and Wallach, Hanna},
  booktitle =    {Proceedings of the 35th International Conference on Machine Learning},
  pages =        {60--69},
  year =         {2018},
  editor =       {Dy, Jennifer and Krause, Andreas},
  volume =       {80},
  series =       {Proceedings of Machine Learning Research},
  month =        {10--15 Jul},
  publisher =    {PMLR},
  url =          {https://proceedings.mlr.press/v80/agarwal18a.html},
}

@inproceedings{equlizedodd,
 author = {Hardt, Moritz and Price, Eric and Price, Eric and Srebro, Nati},
 booktitle = {Advances in Neural Information Processing Systems},
 editor = {D. Lee and M. Sugiyama and U. Luxburg and I. Guyon and R. Garnett},
 pages = {},
 publisher = {Curran Associates, Inc.},
 title = {Equality of Opportunity in Supervised Learning},
 url = {https://proceedings.neurips.cc/paper_files/paper/2016/file/9d2682367c3935defcb1f9e247a97c0d-Paper.pdf},
 volume = {29},
 year = {2016}
}

@InProceedings{demographicparity,
  title =        {Fair Regression: Quantitative Definitions and Reduction-Based Algorithms},
  author =       {Agarwal, Alekh and Dudik, Miroslav and Wu, Zhiwei Steven},
  booktitle =    {Proceedings of the 36th International Conference on Machine Learning},
  pages =        {120--129},
  year =         {2019},
  editor =       {Chaudhuri, Kamalika and Salakhutdinov, Ruslan},
  volume =       {97},
  series =       {Proceedings of Machine Learning Research},
  month =        {09--15 Jun},
  publisher =    {PMLR},
  url =          {https://proceedings.mlr.press/v97/agarwal19d.html},
}

@techreport{Grother2019FRVTPart3,
  title        = {Face Recognition Vendor Test (FRVT) Part 3: Demographic Effects},
  author       = {Grother, Patrick and Ngan, Mei and Hanaoka, Kayee},
  institution  = {National Institute of Standards and Technology},
  number       = {NISTIR 8280},
  year         = {2019}
}

@inproceedings{Karkkainen2021FairFace,
  title        = {FairFace: Face Attribute Dataset for Balanced Race, Gender, and Age for Bias Measurement},
  author       = {K{\"a}rkk{\"a}inen, Kimmo and Joo, Jungseock},
  booktitle    = {Proceedings of the IEEE/CVF Winter Conference on Applications of Computer Vision (WACV)},
  pages        = {1547--1557},
  year         = {2021}
}

@inproceedings{raji2020about_face,
  title={About Face: A Survey of Facial Recognition Evaluation}, 
  author={Inioluwa Deborah Raji and Genevieve Fried},
  year={2020},
  booktitle={AAAI 2020 Workshop on AI Evaluation},
  url={https://arxiv.org/abs/2102.00813}, 
}

@inproceedings{paplham2024call,
  title={A call to reflect on evaluation practices for age estimation: Comparative analysis of the state-of-the-art and a unified benchmark},
  author={Paplh{\'a}m, Jakub and Franc, Vojt and others},
  booktitle={Proceedings of the IEEE/CVF conference on computer vision and pattern recognition},
  pages={1196--1205},
  year={2024}
}

@inproceedings{Thong2023BeyondSkinTone,
  author       = {Thong, William and Joniak, Przemyslaw and Xiang, Alice},
  title        = {Beyond Skin Tone: A Multidimensional Measure of Apparent Skin Color},
  booktitle    = {Proceedings of the IEEE/CVF International Conference on Computer Vision (ICCV)},
  pages        = {4903--4913},
  year         = {2023}
}

@inproceedings{kim2022adaface,
  title={Adaface: Quality adaptive margin for face recognition},
  author={Kim, Minchul and Jain, Anil K and Liu, Xiaoming},
  booktitle={Proceedings of the IEEE/CVF conference on computer vision and pattern recognition},
  pages={18750--18759},
  year={2022}
}

@inproceedings{Wang2019RFW,
  title        = {Racial Faces in the Wild: Reducing Racial Bias by Information Maximization Adaptation Network},
  author       = {Wang, Mei and Deng, Weihong and Hu, Jiani and Tao, Xunqiang and Huang, Yaohai},
  booktitle    = {Proceedings of the IEEE/CVF International Conference on Computer Vision (ICCV)},
  pages        = {692--702},
  year         = {2019}
}

@inproceedings{Cao2018VGGFace2,
  title        = {VGGFace2: A Dataset for Recognising Faces Across Pose and Age},
  author       = {Cao, Qiong and Shen, Li and Xie, Weidi and Parkhi, Omkar M. and Zisserman, Andrew},
  booktitle    = {13th IEEE International Conference on Automatic Face \& Gesture Recognition (FG 2018)},
  pages        = {67--74},
  year         = {2018}
}

@inproceedings{deng2020retinaface,
  title={Retinaface: Single-shot multi-level face localisation in the wild},
  author={Deng, Jiankang and Guo, Jia and Ververas, Evangelos and Kotsia, Irene and Zafeiriou, Stefanos},
  booktitle={Proceedings of the IEEE/CVF conference on computer vision and pattern recognition},
  pages={5203--5212},
  year={2020}
}

@inproceedings{raji2020saving,
  title={Saving face: Investigating the ethical concerns of facial recognition auditing},
  author={Raji, Inioluwa Deborah and Gebru, Timnit and Mitchell, Margaret and Buolamwini, Joy and Lee, Joonseok and Denton, Remi},
  booktitle={Proceedings of the AAAI/ACM Conference on AI, Ethics, and Society},
  pages={145--151},
  year={2020}
}

@inproceedings{deng2019arcface,
  title={Arcface: Additive angular margin loss for deep face recognition},
  author={Deng, Jiankang and Guo, Jia and Xue, Niannan and Zafeiriou, Stefanos},
  booktitle={Proceedings of the IEEE/CVF conference on computer vision and pattern recognition},
  pages={4690--4699},
  year={2019}
}

@inproceedings{he2016deep,
  title={Deep residual learning for image recognition},
  author={He, Kaiming and Zhang, Xiangyu and Ren, Shaoqing and Sun, Jian},
  booktitle={Proceedings of the IEEE conference on computer vision and pattern recognition},
  pages={770--778},
  year={2016}
}

@inproceedings{parkhi2015deep,
  title={Deep face recognition},
  author={Parkhi, Omkar and Vedaldi, Andrea and Zisserman, Andrew},
  booktitle={BMVC 2015-Proceedings of the British Machine Vision Conference 2015},
  year={2015},
  organization={British Machine Vision Association}
}

@techreport{Stodder_Warrick_Atlantic_2022,
  author       = {Stodder, Seth and Warrick, Thomas},
  title        = {{Biometrics at the Border: Balancing Security, Convenience, and
                   Civil Liberties}},
  institution  = {Atlantic Council},
  year         = {2022},
  url          = {https://www.atlanticcouncil.org/in-depth-research-reports/issue-brief/biometrics-at-the-border/}
}

@techreport{GAO_21_526_2021,
  author       = {{U.S. Government Accountability Office}},
  title        = {{Facial Recognition Technology: Current and Planned Uses by
                   Federal Agencies}},
  institution  = {United States Government Accountability Office},
  number       = {GAO-21-526},
  month        = {August},
  year         = {2021},
  url          = {https://www.gao.gov/assets/gao-21-526.pdf}
}

@inproceedings{taigman2014deepface,
  title={Deepface: Closing the gap to human-level performance in face verification},
  author={Taigman, Yaniv and Yang, Ming and Ranzato, Marc'Aurelio and Wolf, Lior},
  booktitle={Proceedings of the IEEE conference on computer vision and pattern recognition},
  pages={1701--1708},
  year={2014}
}

@inproceedings{robinson2020face,
  title={Face recognition: too bias, or not too bias?},
  author={Robinson, Joseph P and Livitz, Gennady and Henon, Yann and Qin, Can and Fu, Yun and Timoner, Samson},
  booktitle={Proceedings of the ieee/cvf conference on computer vision and pattern recognition workshops},
  pages={0--1},
  year={2020}
}

@misc{Apple_FaceID_Whitepaper_2017,
  author       = {{Apple Inc.}},
  title        = {{Face ID Security}},
  howpublished = {Technical White Paper},
  month        = {September},
  year         = {2017},
  url          = {https://support.apple.com/en-us/HT208108},
  note         = {Details the depth-sensing TrueDepth camera and neural‐network
                   matching that enable Face ID for high‐assurance smartphone
                   authentication}
}

@inproceedings{sharif2014cnn,
  title={CNN features off-the-shelf: an astounding baseline for recognition},
  author={Sharif Razavian, Ali and Azizpour, Hossein and Sullivan, Josephine and Carlsson, Stefan},
  booktitle={Proceedings of the IEEE conference on computer vision and pattern recognition workshops},
  pages={806--813},
  year={2014}
}

@article{wang2021meta,
  title={Meta balanced network for fair face recognition},
  author={Wang, Mei and Zhang, Yaobin and Deng, Weihong},
  journal={IEEE transactions on pattern analysis and machine intelligence},
  volume={44},
  number={11},
  pages={8433--8448},
  year={2021},
  publisher={IEEE}
}

@inproceedings{radford2021learning,
  title={Learning transferable visual models from natural language supervision},
  author={Radford, Alec and Kim, Jong Wook and Hallacy, Chris and Ramesh, Aditya and Goh, Gabriel and Agarwal, Sandhini and Sastry, Girish and Askell, Amanda and Mishkin, Pamela and Clark, Jack and others},
  booktitle={International conference on machine learning},
  pages={8748--8763},
  year={2021},
  organization={PmLR}
}

@inproceedings{zhang2017age,
  title={Age progression/regression by conditional adversarial autoencoder},
  author={Zhang, Zhifei and Song, Yang and Qi, Hairong},
  booktitle={Proceedings of the IEEE conference on computer vision and pattern recognition},
  pages={5810--5818},
  year={2017}
}

@ARTICLE{bias3,
  author={Robinson, Joseph P. and Qin, Can and Henon, Yann and Timoner, Samson and Fu, Yun},
  journal={IEEE Transactions on Image Processing}, 
  title={Balancing Biases and Preserving Privacy on Balanced Faces in the Wild}, 
  year={2023},
  volume={32},
  number={},
  pages={4365-4377},
  doi={10.1109/TIP.2023.3282837}}

@article{krishnapriya2020issues,
  title={Issues related to face recognition accuracy varying based on race and skin tone},
  author={Krishnapriya, KS and Albiero, V{\'\i}tor and Vangara, Kushal and King, Michael C and Bowyer, Kevin W},
  journal={IEEE Transactions on Technology and Society},
  volume={1},
  number={1},
  pages={8--20},
  year={2020},
  publisher={IEEE}
}

@article{serengil2024benchmark,
  title={A benchmark of facial recognition pipelines and co-usability performances of modules},
  author={Serengil, Sefik and {\"O}zp{\i}nar, Alper},
  journal={Bili{\c{s}}im Teknolojileri Dergisi},
  volume={17},
  number={2},
  pages={95--107},
  year={2024},
  publisher={Gazi University}
}

@article{zhu2023webface260m,
  author={Zhu, Zheng and Huang, Guan and Deng, Jiankang and Ye, Yun and Huang, Junjie and Chen, Xinze and Zhu, Jiagang and Yang, Tian and Du, Dalong and Lu, Jiwen and Zhou, Jie},
  journal={IEEE Transactions on Pattern Analysis and Machine Intelligence}, 
  title={WebFace260M: A Benchmark for Million-Scale Deep Face Recognition}, 
  year={2023},
  volume={45},
  number={2},
  pages={2627-2644},
  doi={10.1109/TPAMI.2022.3169734}}

@article{merler2019diversity,
  title={Diversity in faces},
  author={Merler, Michele and Ratha, Nalini and Feris, Rogerio S and Smith, John R},
  journal={arXiv preprint arXiv:1901.10436},
  year={2019}
}

@inproceedings{popescu2022face,
  title={Face verification with challenging imposters and diversified demographics},
  author={Popescu, Adrian and Ștefan, Liviu-Daniel and Deshayes-Chossart, J{\'e}r{\^o}me and Ionescu, Bogdan},
  booktitle={Proceedings of the IEEE/CVF Winter Conference on Applications of Computer Vision},
  pages={3357--3366},
  year={2022}
}

@article{kotwal2025review,
  title={Review of demographic fairness in face recognition},
  author={Kotwal, Ketan and Marcel, S{\'e}bastien},
  journal={IEEE Transactions on Biometrics, Behavior, and Identity Science},
  year={2025},
  publisher={IEEE}
}

@article{nagpal2019deep,
  title={Deep learning for face recognition: Pride or prejudiced?},
  author={Nagpal, Shruti and Singh, Maneet and Singh, Richa and Vatsa, Mayank},
  journal={arXiv preprint arXiv:1904.01219},
  year={2019}
}

@article{dooley2023rethinking,
  title={Rethinking bias mitigation: Fairer architectures make for fairer face recognition},
  author={Dooley, Samuel and Sukthanker, Rhea and Dickerson, John and White, Colin and Hutter, Frank and Goldblum, Micah},
  journal={Advances in Neural Information Processing Systems},
  volume={36},
  pages={74366--74393},
  year={2023}
}

@inproceedings{khan2021one,
  title={One label, one billion faces: Usage and consistency of racial categories in computer vision},
  author={Khan, Zaid and Fu, Yun},
  booktitle={Proceedings of the 2021 acm conference on fairness, accountability, and transparency},
  pages={587--597},
  year={2021}
}

@inproceedings{gwilliam2021rethinking,
  title={Rethinking common assumptions to mitigate racial bias in face recognition datasets},
  author={Gwilliam, Matthew and Hegde, Srinidhi and Tinubu, Lade and Hanson, Alex},
  booktitle={Proceedings of the IEEE/CVF International Conference on Computer Vision},
  pages={4123--4132},
  year={2021}
}

@inproceedings{d2024openbias,
  title={Openbias: Open-set bias detection in text-to-image generative models},
  author={D'Inc{\`a}, Moreno and Peruzzo, Elia and Mancini, Massimiliano and Xu, Dejia and Goel, Vidit and Xu, Xingqian and Wang, Zhangyang and Shi, Humphrey and Sebe, Nicu},
  booktitle={Proceedings of the IEEE/CVF Conference on Computer Vision and Pattern Recognition},
  pages={12225--12235},
  year={2024}
}

@article{deandres2024good,
  title={How good is ChatGPT at face biometrics? A first look into recognition, soft biometrics, and explainability},
  author={Deandres-Tame, Ivan and Tolosana, Ruben and Vera-Rodriguez, Ruben and Morales, Aythami and Fierrez, Julian and Ortega-Garcia, Javier},
  journal={IEEE Access},
  volume={12},
  pages={34390--34401},
  year={2024},
  publisher={IEEE}
}

@article{melzi2024frcsyn,
  title={FRCSyn-onGoing: Benchmarking and comprehensive evaluation of real and synthetic data to improve face recognition systems},
  author={Melzi, Pietro and Tolosana, Ruben and Vera-Rodriguez, Ruben and Kim, Minchul and Rathgeb, Christian and Liu, Xiaoming and DeAndres-Tame, Ivan and Morales, Aythami and Fierrez, Julian and Ortega-Garcia, Javier and others},
  journal={Information Fusion},
  volume={107},
  pages={102322},
  year={2024},
  publisher={Elsevier}
}

@article{lee2024vhelm,
  title={Vhelm: A holistic evaluation of vision language models},
  author={Lee, Tony and Tu, Haoqin and Wong, Chi H and Zheng, Wenhao and Zhou, Yiyang and Mai, Yifan and Roberts, Josselin S and Yasunaga, Michihiro and Yao, Huaxiu and Xie, Cihang and others},
  journal={Advances in Neural Information Processing Systems},
  volume={37},
  pages={140632--140666},
  year={2024}
}

@inproceedings{sarridis2023towards,
  title={Towards fair face verification: An in-depth analysis of demographic biases},
  author={Sarridis, Ioannis and Koutlis, Christos and Papadopoulos, Symeon and Diou, Christos},
  booktitle={Joint European Conference on Machine Learning and Knowledge Discovery in Databases},
  pages={194--208},
  year={2023},
  organization={Springer}
}

@inproceedings{Wu_2023_BMVC,
author    = {Haiyu Wu and Kevin Bowyer},
title     = {What Should Be Balanced in a "Balanced" Face Recognition Dataset?},
booktitle = {34th British Machine Vision Conference 2023, {BMVC} 2023, Aberdeen, UK, November 20-24, 2023},
publisher = {BMVA},
year      = {2023},
url       = {https://papers.bmvc2023.org/0235.pdf}
}

@techreport{hunanyan2020race,
  title        = {Race From Face},
  author       = {Arpi Hunanyan},
  institution  = {American University of Armenia},
  year         = {2022}
}

@article{kalkatawi2024ethnicity,
  title={Ethnicity Classification Based on Facial Images using Deep Learning Approach.},
  author={Kalkatawi, Abdul-aziz and Saeed, Usman},
  journal={International Journal of Advanced Computer Science \& Applications},
  volume={15},
  number={2},
  year={2024}
}

@article{hidayat2024face,
  title={Face recognition for automatic border control: a systematic literature review},
  author={Hidayat, Fadhil and Elviani, Ulva and Situmorang, George Bryan Gabriel and Ramadhan, Muhammad Zaky and Alunjati, Figo Agil and Sucipto, Reza Fauzi},
  journal={IEEE Access},
  volume={12},
  pages={37288--37309},
  year={2024},
  publisher={IEEE}
}

@article{terhorst2021comprehensive,
  title={A comprehensive study on face recognition biases beyond demographics},
  author={Terh{\"o}rst, Philipp and Kolf, Jan Niklas and Huber, Marco and Kirchbuchner, Florian and Damer, Naser and Moreno, Aythami Morales and Fierrez, Julian and Kuijper, Arjan},
  journal={IEEE Transactions on Technology and Society},
  volume={3},
  number={1},
  pages={16--30},
  year={2021},
  publisher={IEEE}
}

@inproceedings{rezgui2024controllable,
  title={Controllable Privacy in Face Recognition: A Filter-based Approach},
  author={Rezgui, Zohra and Strisciuglio, Nicola and Veldhuis, Raymond},
  booktitle={2024 IEEE International Joint Conference on Biometrics (IJCB)},
  pages={1--9},
  year={2024},
  organization={IEEE}
}

@article{rija2022payment,
  title={Payment Systems Based on Face Recognition: A Survey},
  author={Rija, Rasha Khudiar and Muttasher, Ghaida and Al-Araji, Ahmed},
  journal={Journal of Optoelectronics Laser},
  volume={41},
  number={5},
  pages={563--571},
  year={2022}
}

@article{miethe2025facial,
  title={Facial recognition technology in policing: A national survey of public support for this technology and privacy/safety concerns},
  author={Miethe, Terance D and Dudinskaya, Tanya and Forepaugh, Christopher and Sousa, William H},
  journal={Crime \& Delinquency},
  volume={71},
  number={4},
  pages={1025--1051},
  year={2025},
  publisher={SAGE Publications Sage CA: Los Angeles, CA}
}

@inproceedings{teoh2021face,
  title={Face recognition and identification using deep learning approach},
  author={Teoh, KH and Ismail, RC and Naziri, SZM and Hussin, R and Isa, MNM and Basir, MSSM},
  booktitle={Journal of Physics: Conference Series},
  volume={1755},
  year={2021},
  organization={IOP Publishing}
}

@article{narayan2025facexbench,
  title={Facexbench: Evaluating multimodal llms on face understanding},
  author={Narayan, Kartik and VS, Vibashan and Patel, Vishal M},
  journal={arXiv preprint arXiv:2501.10360},
  year={2025}
}

@inproceedings{fournier2025fairer,
  title={Fairer analysis and demographically balanced face generation for fairer face verification},
  author={Fournier-Montgieux, Alexandre and Soumm, Michael and Popescu, Adrian and Luvison, Bertrand and Le Borgne, Herv{\'e}},
  booktitle={2025 IEEE/CVF Winter Conference on Applications of Computer Vision (WACV)},
  pages={2788--2798},
  year={2025},
  organization={IEEE}
}

@inproceedings{amato2019face,
  title={Face verification and recognition for digital forensics and information security},
  author={Amato, Giuseppe and Falchi, Fabrizio and Gennaro, Claudio and Massoli, Fabio Valerio and Passalis, Nikolaos and Tefas, Anastasios and Trivilini, Alessandro and Vairo, Claudio},
  booktitle={2019 7th International Symposium on Digital Forensics and Security (ISDFS)},
  pages={1--6},
  year={2019},
  organization={IEEE}
}

@article{zarei2025privacy,
  title={On Privacy, Accuracy, and Fairness Trade-Offs in Facial Recognition},
  author={Zarei, Amir and Hassanpour, Ahmad and Raja, Kiran},
  journal={IEEE Access},
  year={2025},
  publisher={IEEE}
}

@InProceedings{lin2025ai_face,
    author    = {Lin, Li and Santosh, Santosh and Wu, Mingyang and Wang, Xin and Hu, Shu},
    title     = {AI-Face: A Million-Scale Demographically Annotated AI-Generated Face Dataset and Fairness Benchmark},
    booktitle = {Proceedings of the IEEE/CVF Conference on Computer Vision and Pattern Recognition (CVPR)},
    month     = {June},
    year      = {2025},
    pages     = {3503-3515}
}

@article{scikit-learn,
  title={{Scikit-learn: Machine Learning in Python}},
  author={
    Pedregosa, F. and
    Varoquaux, G. and
    Gramfort, A. and
    Michel, V. and
    Thirion, B. and
    Grisel, O. and
    Blondel, M. and
    Prettenhofer, P. and
    Weiss, R. and
    Dubourg, V. and
    Vanderplas, J. and
    Passos, A. and
    Cournapeau, D. and
    Brucher, M. and
    Perrot, M. and
    Duchesnay, E.
  },
  journal={Journal of Machine Learning Research},
  volume={12},
  pages={2825--2830},
  year={2011}
}

@InProceedings{narayan2025facexformer,
    title={FaceXFormer: A Unified Transformer for Facial Analysis},
    author={Narayan, Kartik and VS, Vibashan and Chellappa, Rama and Patel, Vishal M},
    booktitle=CVPR,
    year={2025}
}

@book{mardia2009directional,
  title={Directional statistics},
  author={Mardia, Kanti V and Jupp, Peter E},
  year={2009},
  publisher={John Wiley \& Sons}
}

@inproceedings{scott2021vmf,
  title={von mises-fisher loss: An exploration of embedding geometries for supervised learning},
  author={Scott, Tyler R and Gallagher, Andrew C and Mozer, Michael C},
  booktitle={Proceedings of the IEEE/CVF international conference on computer vision},
  pages={10612--10622},
  year={2021}
}

@article{zhao2018exact,
  title={Exact heat kernel on a hypersphere and its applications in kernel SVM},
  author={Zhao, Chenchao and Song, Jun S},
  journal={Frontiers in Applied Mathematics and Statistics},
  volume={4},
  pages={1},
  year={2018},
  publisher={Frontiers Media SA}
}

@inproceedings{wang2018cosface,
  title={Cosface: Large margin cosine loss for deep face recognition},
  author={Wang, Hao and Wang, Yitong and Zhou, Zheng and Ji, Xing and Gong, Dihong and Zhou, Jingchao and Li, Zhifeng and Liu, Wei},
  booktitle={Proceedings of the IEEE conference on computer vision and pattern recognition},
  pages={5265--5274},
  year={2018}
}

@article{csiszar1975divergence,
  title={I-divergence geometry of probability distributions and minimization problems},
  author={Csisz{\'a}r, Imre},
  journal={The Annals of Probability},
  volume={3},
  number={1},
  pages={146--158},
  year={1975},
  publisher={Institute of Mathematical Statistics}
}

@article{deming1940least,
  title={On a least squares adjustment of a sampled frequency table when the expected marginal totals are known},
  author={Deming, William Edwards and Stephan, Frederick F},
  journal={The Annals of Mathematical Statistics},
  volume={11},
  number={4},
  pages={427--444},
  year={1940},
  publisher={Institute of Mathematical Statistics}
}

@article{sinkhorn1967concerning,
  title={Concerning nonnegative matrices and doubly stochastic matrices},
  author={Sinkhorn, Richard and Knopp, Paul},
  journal={Pacific Journal of Mathematics},
  volume={21},
  number={2},
  pages={343--348},
  year={1967},
  publisher={Mathematical Sciences Publishers}
}

@article{ireland1968contingency,
  title={Contingency tables with given marginals},
  author={Ireland, C. T. and Kullback, Solomon},
  journal={Biometrika},
  volume={55},
  number={1},
  pages={179--188},
  year={1968},
  publisher={Oxford University Press}
}

@book{boyd2004convex,
  title={Convex optimization},
  author={Boyd, Stephen and Vandenberghe, Lieven},
  year={2004},
  publisher={Cambridge University Press}
}

@article{peyre2019computational,
  title={Computational optimal transport: With applications to data science},
  author={Peyr{\'e}, Gabriel and Cuturi, Marco},
  journal={Foundations and Trends in Machine Learning},
  volume={11},
  number={5-6},
  pages={355--607},
  year={2019},
  publisher={Now Publishers}
}

@article{neto2025balancing,
  title={Balancing Beyond Discrete Categories: Continuous Demographic Labels for Fair Face Recognition},
  author={Neto, Pedro C and Damer, Naser and Cardoso, Jaime S and Sequeira, Ana F},
  journal={arXiv preprint arXiv:2506.01532},
  year={2025}
}

@inproceedings{deka2023mmd,
  title={Mmd-b-fair: Learning fair representations with statistical testing},
  author={Deka, Namrata and Sutherland, Danica J},
  booktitle={International Conference on Artificial Intelligence and Statistics},
  pages={9564--9576},
  year={2023},
  organization={PMLR}
}

@inproceedings{kamishima2012fairness,
  title={Fairness-aware classifier with prejudice remover regularizer},
  author={Kamishima, Toshihiro and Akaho, Shotaro and Asoh, Hideki and Sakuma, Jun},
  booktitle={Joint European conference on machine learning and knowledge discovery in databases},
  pages={35--50},
  year={2012},
  organization={Springer}
}

@article{hasnat2017vmf,
  title={von {M}ises--{F}isher Mixture Model-based Deep Learning: Application to Face Verification},
  author={Hasnat, Md. Abul and Bohn{\'e}, Julien and Milgram, Jonathan and Gentric, St{\'e}phane and Chen, Liming},
  journal={arXiv preprint arXiv:1706.04264}, year={2017}
}
\bibliographystyle{iclr2027_conference}

\appendix
\section{Proofs and complements for the theoretical motivation}
\label{app:proofs}

Throughout, write $S_c(\mathbf z)=g_c(\mathbf z)+\tau_c$. For a fixed identity, let $c_0=\hat c(\bm\mu)$ and $F_c=S_{c_0}-S_c$ for $c\ne c_0$. Expectations and variances below are under $Q_{id}$ unless otherwise stated. Ties are resolved by the same deterministic rule at every point.

\subsection{Softmax derivatives and regularity}
\begin{lemma}[Softmax gradient]\label{lem:grad}
For $g$ of the form \eqref{eq:class}, set
\begin{equation}
 Z(\mathbf z)=\sum_i w_i e^{\kappa_b\bm\mu_i^\top\mathbf z},\qquad
 \pi_i(\mathbf z)=\frac{w_i e^{\kappa_b\bm\mu_i^\top\mathbf z}}{Z(\mathbf z)},\qquad
 \bar{\mathbf m}(\mathbf z)=\sum_i\pi_i(\mathbf z)\bm\mu_i.
\end{equation}
Then $\nabla g=\kappa_b\bar{\mathbf m}$, $\|\nabla g\|\le\kappa_b$, and $g$ is $\kappa_b$-Lipschitz in the ambient Euclidean metric.
\end{lemma}
\begin{proof}
Because $g=\log Z$, the chain rule gives
\begin{equation}
 \nabla g=\frac{\nabla Z}{Z}
 =\kappa_b\sum_i\frac{w_i e^{\kappa_b\bm\mu_i^\top\mathbf z}}{Z(\mathbf z)}\bm\mu_i
 =\kappa_b\sum_i\pi_i\bm\mu_i.
\end{equation}
The weights are nonnegative and sum to one. Since $\|\bm\mu_i\|=1$, the triangle inequality yields $\|\nabla g\|\le\kappa_b\sum_i\pi_i=\kappa_b$. Integrating the gradient along the segment from $\mathbf x$ to $\mathbf y$ proves $|g(\mathbf x)-g(\mathbf y)|\le\kappa_b\|\mathbf x-\mathbf y\|$.
\end{proof}
Differentiating $\pi_i$ explicitly gives $\nabla\pi_i=\kappa_b\pi_i(\bm\mu_i-\bar{\mathbf m})$. Therefore
\begin{equation}
 \nabla^2 g=\kappa_b^2\left(\sum_i\pi_i\bm\mu_i\bm\mu_i^\top-\bar{\mathbf m}\bar{\mathbf m}^\top\right)
 =\kappa_b^2\operatorname{Cov}_{\pi}(\bm\mu_i).
 \label{eq:hessian}
\end{equation}
For every unit vector $\mathbf u$, $\mathbf u^\top\nabla^2g\,\mathbf u=\kappa_b^2\operatorname{Var}_{\pi}(\mathbf u^\top\bm\mu_i)\le\kappa_b^2$, because $|\mathbf u^\top\bm\mu_i|\le1$. Thus $0\preceq\nabla^2g\preceq\kappa_b^2I$ and $\|\nabla^2F_c\|_{\rm op}\le\kappa_b^2$ (a difference of two matrices in this order interval). The third directional derivative of $g$ is $\kappa_b^3$ times a centered third moment of $\mathbf u^\top\bm\mu_i$; in particular $|D^3g[\mathbf u,\mathbf u,\mathbf u]|\le8\kappa_b^3\|\mathbf u\|^3$. For $F_c$, twice this bound suffices. These bounds do not depend on the number of components.

\noindent\textbf{General mixing distributions.}
\autoref{lem:grad} and \eqref{eq:hessian} rigorously hold for scores $g(\mathbf{z}) = \log\int e^{\kappa_b\bm{\mu}^\top\mathbf{z}}\,d\rho(\bm{\mu})$ with any mixing distribution $\rho$ on $\mathbb{S}^{d-1}$ (\autoref{def:class}): on any ball $\|\mathbf{z}\|\le R$, the $k$-th derivative of $e^{\kappa_b\bm{\mu}^\top\mathbf{z}}$ in $\mathbf{z}$ is bounded by $\kappa_b^k e^{\kappa_b R}$ uniformly in $\bm{\mu}$, so the integral may be differentiated under the integral sign to any order (dominated convergence), and it is at least $e^{-\kappa_b R} > 0$; sums then become integrals against $\rho$, and the softmax weights $\pi(\mathbf{z})(d\bm{\mu}) \propto e^{\kappa_b\bm{\mu}^\top\mathbf{z}}\,\rho(d\bm{\mu})$ remain a probability distribution over unit vectors, which is all the proofs below use. They therefore cover the mixtures with a uniform component that represent the SVM intercept (\autoref{prop:svm_member}).

\subsection{Distribution-free flip bound}
\begin{proof}[Proof of \autoref{thm:cantelli}]
If $\hat c(\mathbf z)\ne c_0$, some competing score is at least $S_{c_0}(\mathbf z)$; hence
\begin{equation}
 \{\hat c(\mathbf z)\ne c_0\}\subseteq\bigcup_{c\ne c_0}\{F_c(\mathbf z)\le0\},\qquad
 q_{id}\le\sum_{c\ne c_0}\Pr(F_c\le0).
 \label{eq:flip_union_detail}
\end{equation}
The inclusion accommodates score ties regardless of the tie-breaking convention. Put $X=F_c-m_c$, so $\mathbb EX=0$ and $\mathbb EX^2=s_c^2$. For any $a>0$, on $\{X\le-m_c\}$ one has $(X-a)^2\ge(m_c+a)^2$. Markov's inequality therefore gives
\begin{equation}
 \Pr(F_c\le0)\le\frac{\mathbb E(X-a)^2}{(m_c+a)^2}
 =\frac{s_c^2+a^2}{(m_c+a)^2}.
\end{equation}
If $s_c^2>0$, the right-hand side is minimized at $a=s_c^2/m_c$, with value $s_c^2/(s_c^2+m_c^2)$. 
Summing proves \eqref{eq:cantelli}. 

For the exponential alternative, suppose explicitly that $\mathbb E e^{\lambda(F_c-m_c)}\le e^{\lambda^2\sigma_c^2/2}$ for every $\lambda\in\mathbb R$. For $\lambda>0$, Markov's inequality applied to $e^{-\lambda(F_c-m_c)}$ yields
\begin{equation}
 \Pr(F_c\le0)\le e^{-\lambda m_c}\mathbb E e^{-\lambda(F_c-m_c)}
 \le\exp(-\lambda m_c+\lambda^2\sigma_c^2/2).
\end{equation}
Optimizing at $\lambda=m_c/\sigma_c^2$ and using \eqref{eq:flip_union_detail} gives the claimed sum. The proxy $\sigma_c^2$ is an MGF parameter, not automatically $\operatorname{Var}(F_c)$.
\end{proof}

\subsection{Minimum-over-classes variant}
\label{app:fmin}
Let $F_{\min}=\min_{c\ne c_0}F_c$, $m_{\min}=\mathbb EF_{\min}$, and $s_{\min}^2=\operatorname{Var}(F_{\min})$. Since the error event is included in $\{F_{\min}\le0\}$, applying the preceding one-dimensional argument gives, provided $m_{\min}>0$,
\begin{equation}
 q_{id}\le\frac{s_{\min}^2}{s_{\min}^2+m_{\min}^2}.
\end{equation}
No independence among competing scores is required. In particular, $m_c>0$ for every $c$ does not imply $m_{\min}>0$: taking a minimum before taking expectations can decrease the mean. The two versions should therefore be checked separately on each identity.

\subsection{Geometry of the score moments}
\label{app:proof_snr}
We spell out the local assumption implicit in a tangent-space expansion. Set
\begin{equation}
 P=I-\bm\mu\bm\mu^\top,\qquad t=\bm\mu^\top\mathbf z,\qquad
 \mathbf v=P\mathbf z,\qquad \mathbf z=t\bm\mu+\mathbf v,\qquad
 \|\mathbf v\|^2=1-t^2.
 \label{eq:tangent_decomp}
\end{equation}
These identities hold on the whole sphere. To express $t$ as $+\sqrt{1-\|\mathbf v\|^2}$, and to control a Taylor remainder by $\|\mathbf v\|^3$, one must additionally restrict to a neighborhood of $\bm\mu$. For the moment formulas below, assume $t\ge\eta>0$ almost surely. This restriction may instead be replaced by separate control of the mass of $\{t<\eta\}$; we use that formulation for the vMF example below. If $\bm\mu$ is the mean direction, $\mathbb E\mathbf z=\rho\bm\mu$ for some $\rho>0$, whence $\mathbb E\mathbf v=P\mathbb E\mathbf z=0$ exactly. Thus
\begin{equation}
 \Sigma_{id}=\mathbb E[\mathbf v\mathbf v^\top],\qquad
 P\Sigma_{id}P=\Sigma_{id},\qquad \operatorname{tr}\Sigma_{id}=\mathbb E\|\mathbf v\|^2.
\end{equation}

\paragraph{Step 1: gradient and Hessian.}
By \autoref{lem:grad}, writing $\bar{\mathbf m}_c=\sum_i\pi_i^c\bm\mu_i^c$,
\begin{equation}
 \mathbf a_c:=\nabla F_c(\bm\mu)=\kappa_b\bigl(\bar{\mathbf m}_{c_0}(\bm\mu)-\bar{\mathbf m}_c(\bm\mu)\bigr).
 \label{eq:score_gradient_detail}
\end{equation}
The offsets disappear on differentiation. The ambient Hessian is $\nabla^2F_c=\nabla^2g_{c_0}-\nabla^2g_c$; its component covariances are given by \eqref{eq:hessian}. In particular, $\|\mathbf a_c\|\le2\kappa_b$ and $\|\nabla^2F_c\|_{\rm op}\le\kappa_b^2$.

\paragraph{Step 2: spherical Taylor formula.}
On $t\ge\eta$, put $r=\|\mathbf v\|$. Taylor expansion of $\sqrt{1-r^2}$ at $r=0$ gives
\begin{equation}
 \mathbf z-\bm\mu=\mathbf v-\tfrac12r^2\bm\mu+\mathbf e(\mathbf v),\qquad
 \|\mathbf e(\mathbf v)\|\le K_\eta r^4.
\end{equation}
The constant is finite because $t\ge\eta$ keeps the square root away from its endpoint. Substitute this identity into the ambient Taylor formula
\begin{equation}
 F_c(\bm\mu+\mathbf h)=F_c(\bm\mu)+\mathbf a_c^\top\mathbf h
 +\tfrac12\mathbf h^\top\nabla^2F_c(\bm\mu)\mathbf h+R_3(\mathbf h),\qquad
 |R_3(\mathbf h)|\le K\kappa_b^3\|\mathbf h\|^3.
\end{equation}
Since $\|\mathbf h\|=O_\eta(r)$, the mixed tangent--radial quadratic terms are $O_\eta(\kappa_b^2r^3)$ and the remaining radial terms are $O_\eta((\kappa_b+\kappa_b^2)r^4)$. Consequently,
\begin{equation}
 F_c(\mathbf z)=F_c(\bm\mu)+\mathbf a_c^\top\mathbf v
 +\tfrac12\mathbf v^\top H_c\mathbf v+R_c(\mathbf v),\qquad
 |R_c(\mathbf v)|\le K_{\kappa_b,\eta}r^3,
 \label{eq:taylor_sphere}
\end{equation}
where
\begin{equation}
 H_c=P\nabla^2F_c(\bm\mu)P-(\bm\mu^\top\mathbf a_c)P
 \label{eq:spherical_hessian}
\end{equation}
is the \emph{spherical (intrinsic) Hessian} of $F_c$ at $\bm\mu$: the term $-(\bm\mu^\top\mathbf a_c)P$, produced by the radial retraction $-\tfrac12r^2\bm\mu$ hitting the gradient, is the curvature correction that turns the ambient Hessian into the second derivative of $F_c$ along geodesics of $\mathbb{S}^{d-1}$.
In the statement of \autoref{prop:snr}, $\nabla^2F_c(\bm{\mu})$ is to be read in this intrinsic sense; the difference between the two readings, $-\tfrac12(\bm{\mu}^\top\mathbf a_c)\,\mathrm{tr}\,\Sigma_{id}$, vanishes when $\nabla F_c(\bm{\mu})$ is tangent and is small when it is nearly so (\autoref{app:theory_validation} measures a median tangent fraction of its norm of $0.994$ and $0.99$ for the two explicit members of $\mathcal{F}_{\kappa_b}$, and $0.90$ for the trained head).

\paragraph{Step 3: the mean.}
Taking expectations of \eqref{eq:taylor_sphere}, the linear term is zero. Moreover, $\mathbf v^\top H_c\mathbf v=\operatorname{tr}(H_c\mathbf v\mathbf v^\top)$. Therefore
\begin{equation}
 m_c=F_c(\bm\mu)+\tfrac12\operatorname{tr}(H_c\Sigma_{id})+\varepsilon_{m,c},\qquad
 |\varepsilon_{m,c}|\le K_{\kappa_b,\eta}\mathbb E r^3.
 \label{eq:mean_detail}
\end{equation}

\paragraph{Step 4: the variance.}
Write $L=\mathbf a_c^\top\mathbf v$, $Q=\tfrac12\mathbf v^\top H_c\mathbf v$, and $R=R_c(\mathbf v)$. Since $\mathbb EL=0$,
\begin{equation}
 \operatorname{Var}(F_c)=\mathbb EL^2+2\operatorname{Cov}(L,Q)
 +2\operatorname{Cov}(L,R)+\operatorname{Var}(Q)+2\operatorname{Cov}(Q,R)+\operatorname{Var}(R).
\end{equation}
The first term is exactly $\mathbf a_c^\top\Sigma_{id}\mathbf a_c$. Here $r\le1$ and $|L|\le\|\mathbf a_c\|r$, $|Q|\le\tfrac12\|H_c\|r^2$, $|R|\le K_{\kappa_b,\eta}r^3$. For example, because $\mathbb EL=0$, $|\operatorname{Cov}(L,Q)|=|\mathbb E(LQ)|\le\tfrac12\|\mathbf a_c\|\|H_c\|\mathbb Er^3$. All remaining terms are bounded by constants times $\mathbb Er^4$, $\mathbb Er^5$, or $\mathbb Er^6$, and these are at most $\mathbb Er^3$ because $0\le r\le1$. Hence
\begin{equation}
 s_c^2=\mathbf a_c^\top\Sigma_{id}\mathbf a_c+\varepsilon_{v,c},\qquad
 |\varepsilon_{v,c}|\le K'_{\kappa_b,\eta}\mathbb E r^3.
 \label{eq:variance_detail}
\end{equation}

\paragraph{Step 5: the local signal-to-noise ratio.}
Let $\mathbf a_{T,c}=P\mathbf a_c$ and assume $\mathbf a_{T,c}\ne0$ and $\mathbf a_{T,c}^\top\Sigma_{id}\mathbf a_{T,c}>0$. If the correction in \eqref{eq:mean_detail} is small relative to $F_c(\bm\mu)$ and the error in \eqref{eq:variance_detail} is small relative to the leading variance, then
\begin{equation}
 \frac{m_c}{s_c}\approx
 \frac{F_c(\bm\mu)}{\sqrt{\mathbf a_{T,c}^\top\Sigma_{id}\mathbf a_{T,c}}}
 =\frac{\gamma_{T,c}}{\sigma_{id,\mathbf u_c}},\quad
 \gamma_{T,c}:=\frac{F_c(\bm\mu)}{\|\mathbf a_{T,c}\|},\quad
 \mathbf u_c:=\frac{\mathbf a_{T,c}}{\|\mathbf a_{T,c}\|},\quad
 \sigma_{id,\mathbf u_c}^2:=\mathbf u_c^\top\Sigma_{id}\mathbf u_c.
 \label{eq:snr_tangent_detail}
\end{equation}
The quantity $\gamma_{T,c}$ is the distance to the first-order boundary in the tangent plane.
Since $\Sigma_{id}$ is tangent-supported, $\mathbf a_{T,c}^\top\Sigma_{id}\mathbf a_{T,c} = \mathbf a_c^\top\Sigma_{id}\mathbf a_c = \|\mathbf a_c\|^2\sigma_{id,\hat\nabla}^2$, so the same ratio is exactly the SNR of \eqref{eq:snr}, $m_c/s_c \approx \gamma_{\mathrm{lin}}/\sigma_{id,\hat\nabla}$, whether or not the gradient is tangent.
The SNR thus compares the linearized margin $\gamma_{\mathrm{lin}} = F_c(\bm\mu)/\|\nabla F_c(\bm\mu)\|$, the distance from $\bm\mu$ to the linearized decision boundary $\{F_c = 0\}$, to the identity's spread along the decision direction $\hat\nabla$; $\gamma_{\mathrm{lin}}$ and $\gamma_{T,c}$ coincide when the gradient is tangent.


\paragraph{Step 6: vMF specialization and its scope.}
Suppose $Q_{id}=\mathrm{vMF}(\bm\mu,\kappa_{id})$ with fixed dimension $d\ge2$. Rotational symmetry around $\bm\mu$ makes the tangent covariance isotropic. The standard radial decomposition writes $\mathbf z=t\bm\mu+\sqrt{1-t^2}\,\bm\xi$, where $\bm\xi$ is uniform on the tangent unit sphere and independent of $t$. The probability density $f$ of $t$ and the second-moment matrix of the tangent direction $\bm{\xi}$ are:
\begin{equation}
 f(t)\propto(1-t^2)^{(d-3)/2}e^{\kappa_{id}t},\quad -1<t<1,\qquad
 \mathbb E[\bm\xi\bm\xi^\top]=\frac{P}{d-1}.
\end{equation}
Consequently, the following identity is exact:
\begin{equation}
 \Sigma_{id}=\frac{\mathbb E(1-t^2)}{d-1}P.
 \label{eq:vmf_cov_exact_detail}
\end{equation}
For fixed $d$ as $\kappa_{id}\to\infty$, the change of variables $u=\kappa_{id}(1-t)$ in $f(t)$ shows that $u$ converges in moments to a Gamma variable with shape $(d-1)/2$ and unit scale. In particular,
\begin{equation}
 \mathbb E(1-t)\sim\frac{d-1}{2\kappa_{id}},\qquad
 \mathbb E(1-t^2)\sim\frac{d-1}{\kappa_{id}},\qquad
 \Sigma_{id}\sim\frac1{\kappa_{id}}P.
 \label{eq:vmf_asymptotic_detail}
\end{equation}
The vMF law has positive mass in the opposite hemisphere, so the local support assumption above is not literally satisfied. Nevertheless, for any fixed $\eta\in(0,1)$, $\Pr(t<\eta)$ is exponentially small as $\kappa_{id}\to\infty$, whereas the typical tangent radius is of order $\sqrt{(d-1)/\kappa_{id}}$. Splitting expectations into $\{t\ge\eta\}$ and its complement, and using the boundedness of $F_c$ on the sphere, recovers the same local moment expansions with an additional exponentially small tail error. In particular, if $P\mathbf a_c\ne0$ and the center margin $F_c(\bm\mu)>0$ stays fixed,
\begin{equation}
 \frac{m_c}{s_c}\sim\sqrt{\kappa_{id}}\,\frac{F_c(\bm\mu)}{\|P\nabla F_c(\bm\mu)\|}
 =\sqrt{\kappa_{id}}\,\gamma_{T,c}.
\end{equation}
The spread is thus $\sigma_{id,\mathbf u}^2\approx1/\kappa_{id}$ along every tangent direction $\mathbf u$. When the gradient is tangent, $\hat\nabla$ is such a direction and $\gamma_{T,c}=\gamma_{\mathrm{lin}}$, which gives the vMF statement of \autoref{prop:snr}: $\sigma_{id,\hat\nabla}^2\approx1/\kappa_{id}$ and $m_c/s_c\approx\sqrt{\kappa_{id}}\,\gamma_{\mathrm{lin}}$.
Finally, in the same high-concentration regime the rescaled tangent fluctuation $\sqrt{\kappa_{id}}\,\mathbf v$ is asymptotically $\mathcal{N}(0,P)$, so the linearized score $\mathbf a_c^\top\mathbf v$ is sub-Gaussian with variance proxy $\sigma_c^2\approx s_c^2\approx\|P\mathbf a_c\|^2/\kappa_{id}$.
The exponential branch of \autoref{thm:cantelli} then reads $\Pr(F_c\le0)\lesssim\exp\big(-m_c^2/(2\sigma_c^2)\big)\approx\exp\big(-\kappa_{id}\,\gamma_{T,c}^2/2\big)$, and the union bound over the $C-1$ opposing classes yields $q_{id}\lesssim(C-1)\exp\big(-\kappa_{id}\,\gamma_{\mathrm{lin}}^2/2\big)$ for a tangent gradient, with $\gamma_{\mathrm{lin}}$ the smallest margin over the opposing classes.
The symbol $\lesssim$ records the second-order approximations of Steps~3--4 and the Gaussian tangent limit.


\subsection{From flip probabilities to robustness}
\label{app:proof_home}
The flip probability controls the homogeneity entropy (HomE, \autoref{eq:def_HomE}), our robustness metric: with $H_b$ the binary entropy,
\begin{equation}
\mathbb{E}[\mathrm{HomE}] \;\le\; \frac{1}{D}\sum_{id}\frac{H_b(q_{id}) + q_{id}\log(C-1)}{\log C},
\label{eq:home_bound}
\end{equation}
and plugging \eqref{eq:cantelli}, capped at $1-1/C$, yields a HomE certificate.
HomE measures the dispersion around the center decision $c_0 = \hat c(\bm{\mu})$, not whether $c_0$ is correct; we therefore always report it with accuracy, and the pair (CMR, HomE$^+$) of \autoref{sec:supp_metrics_robustness} makes this ($c_0$, $q_{id}$) split explicit.

\noindent\textbf{Proof of \eqref{eq:home_bound}.}
Fix an identity $id$ and let $P_{id}$ be the distribution of the label $\hat c(\mathbf{z})$, $\mathbf{z}\sim Q_{id}$, so that $P_{id}(c_0) = 1-q_{id}$.
The empirical label frequencies $\hat p_{id}$ over the $N_{id}$ i.i.d.\ images of $id$ satisfy $\mathbb{E}[\hat p_{id}] = P_{id}$, and the entropy $H$ is concave, so by Jensen's inequality $\mathbb{E}[H(\hat p_{id})] \le H(P_{id})$.
By the grouping property of entropy, with $P_{id}^{\neq}$ the distribution of the label conditioned on $\hat c(\mathbf{z})\neq c_0$, supported on $C-1$ labels,
\begin{equation}
H(P_{id}) = H_b(q_{id}) + q_{id}\, H(P_{id}^{\neq}) \le H_b(q_{id}) + q_{id}\log(C-1) =: \varphi(q_{id}).
\end{equation}
Averaging over identities and dividing by $\log C$ gives \eqref{eq:home_bound}.
Finally, $\varphi'(q) = \log\frac{1-q}{q} + \log(C-1) \ge 0$ if and only if $q \le 1-1/C$, so $\varphi$ is increasing on $[0,1-1/C]$, where it reaches its maximum $\log C$; replacing $q_{id}$ by $\min(B_{id}, 1-1/C)$, with $B_{id}$ the right-hand side of \eqref{eq:cantelli}, therefore preserves the inequality and yields a HomE certificate computed from the score moments only.
\section{Complete derivation: the RBF-SVM on angular-margin embeddings realizes \texorpdfstring{$\mathcal{F}_{\kappa_b}$}{F}}
\label{sec:sup_theory_proof}

We detail the derivation summarized in \autoref{sec:implementation}.
The individual components are established results from directional statistics~\citep{mardia2009directional} and metric learning~\citep{deng2019arcface,scott2021vmf}; we connect them to the decision class $\mathcal{F}_{\kappa_b}$ of \autoref{def:class}, for which the guarantee of \autoref{sec:guarantee} is stated.

\subsection{Background: angular-margin losses and hyperspherical geometry}
Modern face recognition models employ angular-margin losses such as CosFace~\citep{wang2018cosface}, ArcFace~\citep{deng2019arcface}, or AdaFace~\citep{kim2022adaface}, which operate on $\ell_2$-normalized embeddings.
Let $f: \mathbb{R}^{H \times W \times 3} \to \mathbb{R}^d$ denote a deep neural network that maps an input face image to a $d$-dimensional embedding. The normalization constraint ensures that feature vectors lie on the unit hypersphere:
\begin{equation}
\mathbf{z} = \frac{f(\mathbf{x})}{\|f(\mathbf{x})\|_2} \in \mathbb{S}^{d-1}.
\end{equation}
Angular losses for a training sample $(\mathbf{x}_i, y_i)$ with ground-truth identity $y_i \in \{1, \ldots, K\}$ can be written as
\begin{equation}
\mathcal{L}_{\text{angular}} = -\log \frac{\exp(s \cos(\theta_{y_i} + m))}{\exp(s \cos(\theta_{y_i} + m)) + \sum_{j \neq y_i} \exp(s \cos \theta_j)},
\label{eq:arcface}
\end{equation}
where $\theta_j = \arccos(\mathbf{w}_j^\top \mathbf{z}_i)$ is the angle between the embedding $\mathbf{z}_i$ and the $j$-th class center $\mathbf{w}_j \in \mathbb{S}^{d-1}$, $s$ is a scale parameter, and $m$ is the angular margin penalty.

\subsection{Angular losses and von Mises--Fisher distributions}
The von Mises--Fisher (vMF) distribution is the canonical probability distribution for directional data on the unit hypersphere~\citep{mardia2009directional}. For a random unit vector $\mathbf{z} \in \mathbb{S}^{d-1}$, the vMF density is
\begin{equation}
p(\mathbf{z} \mid \bm{\mu}, \kappa) = C_d(\kappa) \exp\left(\kappa \bm{\mu}^\top \mathbf{z}\right),
\label{eq:vmf}
\end{equation}
where $\bm{\mu} \in \mathbb{S}^{d-1}$ is the mean direction, $\kappa \geq 0$ is the concentration parameter, and $C_d(\kappa) = \kappa^{d/2-1}/[(2\pi)^{d/2} I_{d/2-1}(\kappa)]$ is the normalization constant, with $I_\nu$ the modified Bessel function of the first kind.
The softmax classifier with $\ell_2$-normalized features and class centers is equivalent to a generative model where each class follows a vMF distribution~\citep{mardia2009directional,scott2021vmf}: under uniform class priors,
\begin{equation}
P(y = c \mid \mathbf{z}) = \frac{p(\mathbf{z} \mid \mathbf{w}_c, s)}{\sum_{j=1}^K p(\mathbf{z} \mid \mathbf{w}_j, s)} = \frac{\exp(s \mathbf{w}_c^\top \mathbf{z})}{\sum_{j=1}^K \exp(s \mathbf{w}_j^\top \mathbf{z})},
\label{eq:softmax_vmf}
\end{equation}
where each class $c$ is modeled as a vMF distribution with mean direction $\mathbf{w}_c$ and shared concentration $\kappa = s$.
The angular margin $m$ decreases the likelihood of the correct class during training through $\cos(\theta_c) \to \cos(\theta_c + m)$, forcing the model to achieve higher concentration (smaller intra-class angles) to overcome the penalty.
This results in compact, well-separated vMF-like identity clusters on $\mathbb{S}^{d-1}$, i.e., in a high identity concentration $\kappa_{id}$ in the isotropic reading of \autoref{prop:snr}.

\subsection{RBF kernel as von Mises--Fisher similarity}
The RBF kernel between two vectors is $K_{\mathrm{RBF}}(\mathbf{z}_i, \mathbf{z}_j) = \exp(-\gamma_{\mathrm{RBF}} \|\mathbf{z}_i - \mathbf{z}_j\|_2^2)$.
For $\mathbf{z}_i, \mathbf{z}_j \in \mathbb{S}^{d-1}$, $\|\mathbf{z}_i - \mathbf{z}_j\|_2^2 = 2(1 - \mathbf{z}_i^\top \mathbf{z}_j)$, so that, with $\kappa_b := 2\gamma_{\mathrm{RBF}}$,
\begin{equation}
K_{\mathrm{RBF}}(\mathbf{z}_i, \mathbf{z}_j) = e^{-\kappa_b}\, e^{\kappa_b\, \mathbf{z}_i^\top \mathbf{z}_j} = \frac{e^{-\kappa_b}}{C_d(\kappa_b)}\, p(\mathbf{z}_j \mid \mathbf{z}_i, \kappa_b).
\label{eq:kernel_vmf_equivalence}
\end{equation}
The RBF kernel on normalized features is thus proportional to the vMF likelihood centered on $\mathbf{z}_i$~\citep{mardia2009directional}, and the constant of proportionality does not depend on $\mathbf{z}_i$ or $\mathbf{z}_j$.

\subsection{Decision boundaries as vMF mixture comparisons}
Consider a binary sub-problem with $y_i \in \{-1, +1\}$. The SVM decision function is
\begin{equation}
f(\mathbf{z}) = \sum_{i \in \mathcal{S}} \alpha_i y_i K_{\mathrm{RBF}}(\mathbf{z}_i, \mathbf{z}) + b,
\end{equation}
where $\mathcal{S}$ is the set of support vectors and $\alpha_i > 0$ are the dual coefficients.
Partitioning the support vectors by class, $\mathcal{S}_\pm := \{i \in \mathcal{S} : y_i = \pm 1\}$, and substituting \eqref{eq:kernel_vmf_equivalence},
\begin{equation}
f(\mathbf{z}) = \Lambda \Big[\sum_{i \in \mathcal{S}_+} \alpha_i\, p(\mathbf{z} \mid \mathbf{z}_i, \kappa_b) - \sum_{i \in \mathcal{S}_-} \alpha_i\, p(\mathbf{z} \mid \mathbf{z}_i, \kappa_b)\Big] + b,
\qquad \Lambda := \frac{e^{-\kappa_b}}{C_d(\kappa_b)} > 0.
\label{eq:svm_vmf_raw}
\end{equation}
With the dual masses $\beta_\pm := \sum_{j \in \mathcal{S}_\pm} \alpha_j$ and the normalized weights $w_i^\pm := \alpha_i/\beta_\pm$, which lie in the probability simplex, each sum defines a vMF mixture density
\begin{equation}
p_\pm(\mathbf{z}) := \sum_{i \in \mathcal{S}_\pm} w_i^\pm\, p(\mathbf{z} \mid \mathbf{z}_i, \kappa_b),
\qquad
f(\mathbf{z}) = \Lambda \left[\beta_+ p_+(\mathbf{z}) - \beta_- p_-(\mathbf{z})\right] + b.
\label{eq:svm_mixture_diff_supp}
\end{equation}

\subsection{Membership in \texorpdfstring{$\mathcal{F}_{\kappa_b}$}{F}}
\label{app:svm_membership}
Up to the shared normalizer $C_d(\kappa_b)$, $\log p_\pm(\mathbf{z}) = g_\pm(\mathbf{z}) + \log C_d(\kappa_b)$ with
\begin{equation}
g_\pm(\mathbf{z}) = \log \sum_{i \in \mathcal{S}_\pm} w_i^\pm\, e^{\kappa_b\, \mathbf{z}_i^\top \mathbf{z}},
\end{equation}
which is exactly the log-sum-exp score \eqref{eq:class} with components $\bm{\mu}_i^\pm = \mathbf{z}_i$ (the support vectors) and concentration $\kappa_b = 2\gamma_{\mathrm{RBF}}$.

\paragraph{Zero intercept.}
For $b = 0$, $\operatorname{sign} f(\mathbf{z}) = \operatorname{sign}\big[(g_+(\mathbf{z}) + \log\beta_+) - (g_-(\mathbf{z}) + \log\beta_-)\big]$, i.e., the rule $\argmax_{c\in\{+,-\}}[g_c(\mathbf{z}) + \tau_c]$ with offsets $\tau_\pm = \log\beta_\pm$, a log-likelihood ratio test between the two vMF mixtures, with the dual masses acting as priors:
\begin{equation}
\hat{y} = \operatorname{sign}\left[\log \frac{\beta_+\, p_+(\mathbf{z})}{\beta_-\, p_-(\mathbf{z})}\right].
\label{eq:log_likelihood_ratio_supp}
\end{equation}
\paragraph{Nonzero intercept.}
Write $A_\pm(\mathbf{z}) := \beta_\pm e^{g_\pm(\mathbf{z})} = \sum_{i\in\mathcal{S}_\pm}\alpha_i\,e^{\kappa_b\mathbf{z}_i^\top\mathbf{z}}$, so that $f = e^{-\kappa_b}(A_+ - A_-) + b$ by \eqref{eq:svm_mixture_diff_supp}.
For $b \neq 0$, the head compares the \emph{difference} $A_+ - A_-$ with the threshold $-e^{\kappa_b}b$, which is not in general a constant shift of the log-ratio $\log(A_+/A_-)$ of \eqref{eq:log_likelihood_ratio_supp}.
We prove that $f$ can nevertheless be rewritten, exactly and for every $\mathbf{z}\in\mathbb{S}^{d-1}$, still as a scaled difference of two vMF mixtures of concentration $\kappa_b$, with no additive constant.
Both mixtures being positive, the sign of $f$ remains that of their log-ratio, and the head is a rule of \autoref{def:class} (\autoref{prop:svm_member} below).
The idea is to absorb $b$ into the mixture of the class it favors: for $b > 0$, $f = e^{-\kappa_b}\big[(A_+ + e^{\kappa_b}b) - A_-\big]$, and symmetrically for $b < 0$.
This requires the positive constant $e^{\kappa_b}|b|$ to be itself a vMF mixture, i.e., a mixture whose components add up to the same value at every point of the sphere.
The uniform distribution of the centers provides it, as we now show.

\paragraph{A constant is a vMF mixture.}
Let $\mathcal{U}$ be the uniform probability measure on $\mathbb{S}^{d-1}$, i.e., the surface measure divided by the area $|\mathbb{S}^{d-1}| = 2\pi^{d/2}/\Gamma(d/2)$.
Fix $\mathbf{z}\in\mathbb{S}^{d-1}$. Exchanging the roles of $\bm{\mu}$ and $\mathbf{z}$ in \eqref{eq:vmf} gives $e^{\kappa\,\bm{\mu}^\top\mathbf{z}} = p(\bm{\mu}\mid\mathbf{z},\kappa)/C_d(\kappa)$, and this vMF density of $\bm{\mu}$ integrates to one over the sphere, so
\[
\omega_d(\kappa) := \int_{\mathbb{S}^{d-1}} e^{\kappa\,\bm{\mu}^\top\mathbf{z}}\,d\mathcal{U}(\bm{\mu})
= \frac{1}{|\mathbb{S}^{d-1}|\,C_d(\kappa)}
= \Gamma(d/2)\,(2/\kappa)^{d/2-1}\,I_{d/2-1}(\kappa),
\]
where the last equality substitutes $C_d(\kappa)$ and $|\mathbb{S}^{d-1}|$.
Hence $\omega_d(\kappa)$ does not depend on $\mathbf{z}$: a vMF mixture whose centers are uniformly distributed has density $C_d(\kappa)\,\omega_d(\kappa) = 1/|\mathbb{S}^{d-1}|$, i.e., it is the uniform distribution.
A positive constant $c$ is therefore the vMF mixture of concentration $\kappa_b$ with mixing measure $(c/\omega_d(\kappa_b))\,\mathcal{U}$. \autoref{prop:svm_member} applies this to $c = e^{\kappa_b}|b|$.

\begin{proposition}[RBF-SVM heads with an intercept]\label{prop:svm_member}
Let $f$ be a binary RBF-SVM head \eqref{eq:svm_mixture_diff_supp} with dual masses $\beta_\pm$ and an arbitrary intercept $b\in\mathbb{R}$.
Set $\alpha_0 := |b|\,e^{\kappa_b}/\omega_d(\kappa_b)$, $\alpha_0^\pm := \alpha_0\,\mathbbm{1}[\pm b > 0]$, and
\begin{gather*}
\rho_\pm := \frac{1}{\beta_\pm + \alpha_0^\pm}\Big(\sum_{i\in\mathcal{S}_\pm}\alpha_i\,\delta_{\mathbf{z}_i} + \alpha_0^\pm\,\mathcal{U}\Big),\\
\tilde g_\pm(\mathbf{z}) := \log\!\int e^{\kappa_b\bm{\mu}^\top\mathbf{z}}\,d\rho_\pm(\bm{\mu}),
\qquad
\tilde\tau_\pm := \log(\beta_\pm + \alpha_0^\pm).
\end{gather*}
Then, for every $\mathbf{z}\in\mathbb{S}^{d-1}$, $f(\mathbf{z}) = e^{-\kappa_b}\big(e^{\tilde g_+(\mathbf{z})+\tilde\tau_+} - e^{\tilde g_-(\mathbf{z})+\tilde\tau_-}\big)$ and $\operatorname{sign} f(\mathbf{z}) = \operatorname{sign}\big[\tilde g_+(\mathbf{z})+\tilde\tau_+ - \tilde g_-(\mathbf{z})-\tilde\tau_-\big]$.
The head is thus the rule $\argmax_{\pm}[\tilde g_\pm + \tilde\tau_\pm]$ of \autoref{def:class}, whose mixing distributions $\rho_\pm$ are its support vectors plus, for the class favored by $b$, a uniform component.
\end{proposition}
\begin{proof}
For $\mathbf{z}\in\mathbb{S}^{d-1}$, $(\beta_\pm+\alpha_0^\pm)\,e^{\tilde g_\pm(\mathbf{z})} = \sum_{i\in\mathcal{S}_\pm}\alpha_i e^{\kappa_b\mathbf{z}_i^\top\mathbf{z}} + \alpha_0^\pm\,\omega_d(\kappa_b)$.
Multiplying by $e^{-\kappa_b}$ and using $K_{\mathrm{RBF}}(\mathbf{z}_i,\mathbf{z}) = e^{-\kappa_b}e^{\kappa_b\mathbf{z}_i^\top\mathbf{z}}$ and $e^{-\kappa_b}\alpha_0^\pm\,\omega_d(\kappa_b) = \max(\pm b, 0)$,
\[
e^{-\kappa_b}\,e^{\tilde g_\pm(\mathbf{z})+\tilde\tau_\pm} = \sum_{i\in\mathcal{S}_\pm}\alpha_i K_{\mathrm{RBF}}(\mathbf{z}_i,\mathbf{z}) + \max(\pm b, 0).
\]
The difference of the two sides is $\sum_{i\in\mathcal{S}}\alpha_i y_i K_{\mathrm{RBF}}(\mathbf{z}_i,\mathbf{z}) + b = f(\mathbf{z})$, since $\max(b,0)-\max(-b,0) = b$. Both exponentials are positive and $\log$ is increasing, which gives the sign identity.
\end{proof}
For any $b$, the head is therefore the log-likelihood ratio test between the augmented mixtures,
\[
\hat{y} = \operatorname{sign}\left[\log \frac{(\beta_+ + \alpha_0^+)\,\tilde p_+(\mathbf{z})}{(\beta_- + \alpha_0^-)\,\tilde p_-(\mathbf{z})}\right],
\]
with $\tilde p_\pm$ the densities of the vMF mixtures $\int\mathrm{vMF}(\bm{\mu},\kappa_b)\,d\rho_\pm(\bm{\mu})$; for $b = 0$, $\alpha_0^\pm = 0$ and this test is \eqref{eq:log_likelihood_ratio_supp}.\par


The bandwidth parameter thus sets the component concentration $\kappa_b$, which can be adapted to the clustering scale induced during pretraining, and the support vectors, which are training points, are the components whose placement determines the margin $F_c(\bm{\mu})$ of each identity (coverage reading of \autoref{sec:guarantee}).
Unlike linear classifiers, which assume Euclidean separability, the RBF-SVM accommodates the curved geometry of $\mathbb{S}^{d-1}$; hyperspherical kernels have been studied for SVMs~\citep{zhao2018exact}, and the connection above places the RBF-SVM head within the class covered by the geometric reading of the guarantee.

\subsection{Multiclass aggregation: one-vs-one voting}
\label{app:ovo}
For more than two classes (the gender head is binary and is covered by \autoref{prop:svm_member} directly), the scikit-learn implementation (which we use) trains one binary head for each pair of classes, on the training samples of these two classes only, each with its own support vectors, dual coefficients and intercept.
We write $f_{jk}$ for the head of the pair $\{j,k\}$, oriented so that $f_{jk}(\mathbf{z}) > 0$ is a vote for $j$ (hence $f_{kj} = -f_{jk}$), and say that $j$ \emph{wins its duel} against $k$ at $\mathbf{z}$ when $f_{jk}(\mathbf{z}) > 0$.
The prediction $\hat c(\mathbf{z})$ is the class with the most votes.
This rule is not of the argmax form of \autoref{def:class}: a class has different support vectors and weights in each of its duels, hence no single score $g_c$.

The proof of \autoref{thm:cantelli} uses the argmax form at a single step: if every score gap $F_c(\mathbf{z})$ is positive, the class $c_0 := \hat c(\bm{\mu})$ of the identity center is still predicted at $\mathbf{z}$, so a flip requires some $F_c(\mathbf{z}) \le 0$.
The rest of the proof, Cantelli's inequality for each $F_c$ and a union bound, only uses the mean and the variance of each $F_c$, whatever $F_c$ is.
One-vs-one voting satisfies the same step, with duels in place of score gaps: \emph{a class that wins all its duels wins the vote}.
Indeed, if $c_0$ wins its $C-1$ duels at $\mathbf{z}$, it receives $C-1$ votes, whereas every other class has lost at least its duel against $c_0$ and receives at most $C-2$; $c_0$ is then the unique winner, whatever the tie-breaking rule.
Hence a flip requires $c_0$ to lose at least one of its duels:
\[
\{\hat c(\mathbf{z})\neq c_0\} \;\subseteq\; \bigcup_{c\neq c_0}\{f_{c_0c}(\mathbf{z}) \le 0\}.
\]

For $c\neq c_0$, let $F_c$ be any statistic with the sign of $f_{c_0c}$, so that the event $\{f_{c_0c}(\mathbf{z})\le0\}$ above is $\{F_c(\mathbf{z})\le0\}$.
Two choices are natural: the decision value $f_{c_0c}$ itself, and the score gap $\tilde g_{c_0}+\tilde\tau_{c_0}-\tilde g_c-\tilde\tau_c$ that \autoref{prop:svm_member} associates with $f_{c_0c}$ (with $c_0$ as the positive class), i.e., the log-likelihood ratio of the duel.
The latter is the score gap of a binary member of $\mathcal{F}_{\kappa_b}$ whose components are the support vectors of the duel $(c_0,c)$, so \autoref{prop:snr} and the coverage reading apply to it, duel by duel.

\begin{corollary}[Flip bound under one-vs-one voting]\label{cor:ovo}
Let $\hat c$ be a one-vs-one vote over binary RBF-SVM heads, $c_0 := \hat c(\bm{\mu})$, and, for $c\neq c_0$, let $F_c$ be a duel statistic as above, with $m_c := \mathbb{E}_{Q_{id}}[F_c]$ and $s_c^2 := \mathrm{Var}_{Q_{id}}[F_c]$.
If $m_c > 0$ for all $c\neq c_0$, then $q_{id} \le \sum_{c\neq c_0} s_c^2/(s_c^2+m_c^2)$.
The sub-Gaussian bound of \autoref{thm:cantelli}, its min-class variant (\autoref{app:fmin}) and the HomE certificate (\autoref{app:proof_home}) also hold with these $m_c$ and $s_c$.
\end{corollary}
\begin{proof}
The inclusion above replaces the first step of the proof of \autoref{thm:cantelli}, and the remaining steps are unchanged.
The min-class variant only uses the same inclusion, written with $F_{\min} := \min_{c\neq c_0} F_c$, and the HomE certificate only uses the resulting bound on $q_{id}$.
\end{proof}\par

\newcommand{\Rlow}{\ensuremath{\mathrm{vMF}_{2}}}
\newcommand{\Rhigh}{\ensuremath{\mathrm{vMF}_{736}}}

\section{Empirical validation of the flip bound: protocol and diagnostics}
\label{app:theory_validation}

This appendix tests the two theoretical statements of \autoref{sec:guarantee} on real face embeddings, for the trained REGI head and for explicit members of $\mathcal{F}_{\kappa_b}$: the distribution-free flip bound (\autoref{thm:cantelli}) and its geometric reading (\autoref{prop:snr}).
Three questions structure the validation: (i) is the bound \emph{valid}, i.e., does the measured flip rate stay below the certificate, including when the moments are estimated on images disjoint from those on which the flip rate is measured? (ii) is the SNR $m_c/s_c$ a good \emph{ranking} of identities by robustness? (iii) does the SNR behave as its geometric reading predicts?

\paragraph{Rules under test.}
We test three rules ($d=512$).
\textbf{REGI}, i.e., the one-vs-one RBF-SVM head of \autoref{sec:implementation}, intercepts included, trained on the IR-50 model, with $\kappa_b = 2\gamma_{\mathrm{RBF}} = 2$.
By \autoref{cor:ovo}, $F_c$ is the decision value of the duel between $c_0$ and $c$, oriented towards $c_0$.
\textbf{\Rlow{} and \Rhigh{}, explicit members of $\mathcal{F}_{\kappa_b}$}, on the AdaFace IR-50 embeddings of the encoder trained on WebFace4M by~\citet{kim2022adaface}: each of the four ethnicity class scores is the log-sum-exp score \eqref{eq:class} over $n_c = 10{,}000$ components (40k in total) drawn from WEG$^{tr}$, with uniform weights and zero offsets, at the bandwidth of the trained head, $\kappa_b = 2$ (\Rlow), and at $\kappa_b = 736.6$, the estimated identity concentration $\hat\kappa_{id}$ of this encoder (\Rhigh).
The explicit rules make every quantity of the theory directly inspectable (components, softmax weights $\pi_i^c(\bm{\mu})$, gradients $\nabla F_c(\bm{\mu})$).
They are weaker than the trained head: their center accuracy (accuracy of $c_0 = \hat c(\bm{\mu})$) is $0.67$ and $0.86$ and their mean per-identity flip rate $0.29$ and $0.21$, against $0.955$ and $0.072$ for REGI.
This makes them stress tests: they populate the whole range of flip rates, so the bound and the ranking are tested where they matter, not only in the easy regime.
As a control that shares the embeddings of \Rlow{} and \Rhigh{}, we also retrained the REGI head with the same recipe on their encoder (the configuration of the last column of \autoref{tab_ablation_nb_imgs_backbone}); its results match those of REGI to within $0.01$ on every row of the summary table below.\par

\paragraph{Evaluation data and per-identity quantities.}
The rules are evaluated on 2,400 WEG$^v$ identities with 20 images each; these identities are disjoint from the components of \Rlow{} and \Rhigh{} and from the training identities of REGI and of its backbone.
For each identity we compute: the center $\bm{\mu}$ (normalized mean of the 20 embeddings) and its label $c_0 = \hat c(\bm{\mu})$; the empirical flip rate $\hat q_{id}$ (fraction of the images with $\hat c(\mathbf{z})\neq c_0$); and, for each opposing class $c \neq c_0$, the empirical mean $m_c$ and unbiased standard deviation $s_c$ of the scalar score $F_c$ over the images.
From the moments we form the two certificates: the union bound \eqref{eq:cantelli}, summing $s_c^2/(s_c^2+m_c^2)$ over the three opposing classes, and the min-class variant of \autoref{app:fmin}, which applies Cantelli to the single score $F_{\min} = \min_{c\neq c_0}F_c$.
When a single scalar summary is needed, the SNR of an identity is the worst-case one, $\min_{c\neq c_0} m_c/s_c$.

\paragraph{Out-of-sample protocol.}
The moments and the flip rate are, in the first instance, computed from the same 20 images, so a valid bound could partly reflect this reuse: the certificate would be optimistic on fresh images of the same identity.
To measure this effect, we repeat 20 random half-splits of the images of each identity: on half A (10 images) we estimate $c_0$, $m_c$, and $s_c$, hence the certificate; on the disjoint half B we measure the flip rate.
This simulates the intended use case, in which an identity's certificate is computed once and must hold for its future images.
The same splits also give the \emph{reliability ceiling}: the Spearman correlation between the flip rates measured on the two halves is $0.67$ for REGI, $0.70$ for \Rlow, and $0.73$ for \Rhigh, and no predictor computed from half A can be expected to rank the half-B flip rates better than the half-A flip rate itself does.
The table below summarizes the results for the three rules.

\begin{center}
\small
\resizebox{\linewidth}{!}{
\begin{tabular}{lccc}
\toprule
 & REGI (trained head) & \Rlow{} (explicit, $\kappa_b = 2$) & \Rhigh{} (explicit, $\kappa_b = 736.6$) \\
\midrule
Center accuracy / mean flip rate & 0.955 / 0.072 & 0.670 / 0.290 & 0.860 / 0.207 \\
Identities with $m_c > 0$ for all $c \neq c_0$ & 0.995 & 0.994 & 0.901 \\
Validity in sample, union / min-class & 1.000 / 1.000 & 1.000 / 1.000 & 1.000 / 1.000 \\
Validity out of sample, union / min-class & 0.991 / 0.951 & 0.997 / 0.960 & 0.998 / 0.965 \\
Mean bound (min-class) vs.\ mean flip rate, out of sample & 0.24 vs.\ 0.08 & 0.67 vs.\ 0.31 & 0.51 vs.\ 0.22 \\
Spearman(SNR, flip rate), in / out of sample (ceiling) & $-0.85$ / $-0.65$ (0.67) & $-0.93$ / $-0.72$ (0.70) & $-0.94$ / $-0.75$ (0.73) \\
Spearman($m_c/s_c$, $\gamma_{\mathrm{lin}}/\sigma_{id,\hat\nabla}$) & 0.86 & 0.99 & 0.67 \\
Median effective share of $c_0$'s components at $\bm{\mu}$ & 0.75 & 0.98 & $10^{-4}$ \\
\bottomrule
\end{tabular}}
\end{center}
\noindent Summary of the validation of \autoref{thm:cantelli} and \autoref{prop:snr} (same 2,400 WEG$^v$ identities $\times$ 20 images for the three rules). The last row is $N_{\mathrm{eff}}/n$, with $N_{\mathrm{eff}} = 1/\sum_i\pi_i^2$ for the weights $\pi_i$ at $\bm{\mu}$ of the $n$ components of $c_0$ (for REGI, its support vectors in each duel). For \Rhigh, the weights concentrate on about one component, the regime in which $\gamma_{\mathrm{lin}}$ is rank-equivalent to the anchor gap $\delta_{\min}$ (Spearman $0.997$, \autoref{sec:guarantee}); at $\kappa_b = 2$, most same-class support vectors weigh in.\par

\begin{figure}[h]
    \centering
    \includegraphics[width=\linewidth]{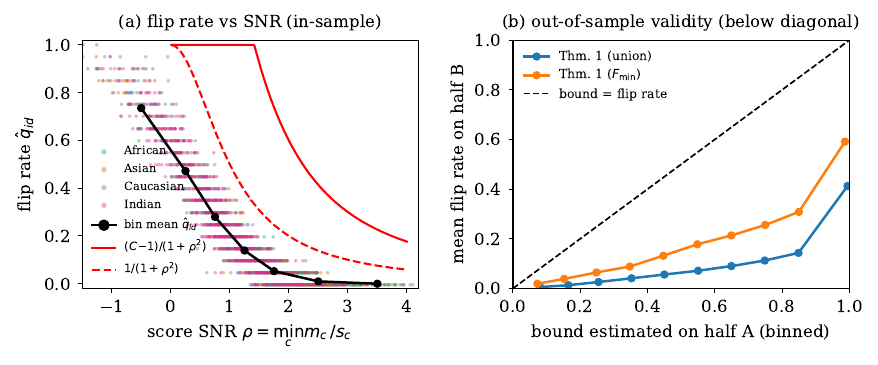}
    \caption{Validation of \autoref{thm:cantelli} (AdaFace IR-50, explicit member of $\mathcal{F}_{\kappa_b}$, rule \Rhigh{} with $\kappa_b = 736.6$, 2,400 held-out WEG$^v$ identities $\times$ 20 images).
    \textbf{(a)} Per-identity flip rate against the score SNR, with binned means and the Cantelli curves.
    \textbf{(b)} Out-of-sample validity: moments and $c_0$ estimated on half of the images, flip rate measured on the other half; the bound is valid below the diagonal.
    ($F_{\min}$: Cantelli applied to $\min_c F_c$, \autoref{app:fmin}.)}
    \label{fig_theory_validation}
\end{figure}

\begin{figure}[h]
    \centering
    \includegraphics[width=\linewidth]{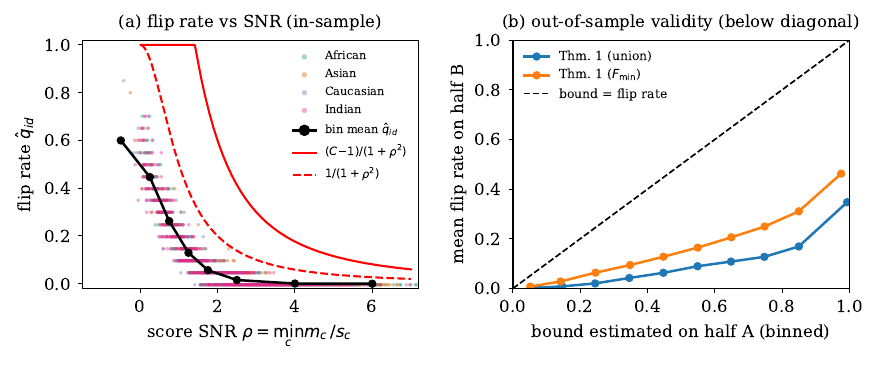}
    \caption{Validation of \autoref{thm:cantelli} on the trained REGI head (rule REGI: REGI-IR50 of \autoref{tab_main}, one-vs-one RBF-SVM with its intercepts, $\kappa_b = 2$; same identities and protocol as \autoref{fig_theory_validation}).
    \textbf{(a)} Per-identity flip rate against the score SNR, with binned means and the Cantelli curves.
    \textbf{(b)} Out-of-sample validity; the bound is valid below the diagonal.}
    \label{fig_theory_validation_svm}
\end{figure}

\paragraph{Validity of the bound.}
\autoref{fig_theory_validation_svm} (REGI) and \autoref{fig_theory_validation} (\Rhigh) summarize the validation.
In-sample (moments and flip rate on the same images), the bound holds for 100\% of identities, for both variants and the three rules.
This serves as a sanity check of the implementation: Cantelli's inequality holds for any distribution, including the empirical distribution of an identity's images, so the in-sample bound holds by construction (the unbiased standard deviation only loosens it).
Out of sample, the union bound \eqref{eq:cantelli} holds for 99.1\% of identities for the trained head (99.7\% for \Rlow{} and 99.8\% for \Rhigh) and the tighter min-class variant for 95.1\% (96.0\% and 96.5\%); the failures reflect the estimation noise on 10 images in both halves, for the moments on half A as for the flip rate on half B.
Validity is therefore essentially preserved under the protocol, for the deployed head as for the explicit rules.
For the trained head, the inclusion of \autoref{cor:ovo} holds for all 3,458 flipped images, and only 27 images lose a duel without flipping: the first step of the proof, which replaces the flip event by the loss of at least one duel, is almost exact, so the one-vs-one vote adds almost no conservativeness to the certificate.

\paragraph{Tightness.}
The certificate is conservative, as a distribution-free bound must be.
Out of sample, the min-class bound averages $0.24$ against a mean flip rate of $0.08$ for the trained head, and the union version $0.37$. The min-class bound is non-vacuous ($<1/2$) for $83\%$ of identities, and $86\%$ of identities satisfy the condition $m_c \ge s_c$ for all opposing classes (the regime in which \autoref{thm:cantelli} is informative). For \Rhigh, the bound averages $\approx0.51$ against a mean flip rate of $\approx0.22$, and the union version averages $\approx0.72$; the min-class bound is non-vacuous ($<1/2$) for $\approx56\%$ of identities, and $64\%$ of identities satisfy the condition $m_c \ge s_c$ for all opposing classes.
We therefore think that future work could tighten this bound if, beyond theoretical motivation, a tight guarantee is needed.

\paragraph{The SNR as a ranking.}
The SNR orders identities by robustness.
For the trained head, the Spearman correlation between the SNR and the flip rate is $-0.85$ in-sample and $-0.65$ out of sample, close to the reliability ceiling of $0.67$.
Since $61\%$ of its identities never flip, many flip rates are tied at zero: among the identities that flip at least once, the in-sample correlation is $-0.92$, and, out of sample, the SNR computed on half A ($-0.52$) ranks their half-B flip rates better than the half-A flip rate does ($0.45$).
For \Rhigh, whose flip rates cover the whole range, the Spearman correlation between the SNR and the flip rate is $-0.94$ in-sample, and $-0.75$ out of sample (above the reliability ceiling of $0.73$, i.e., the SNR computed on half A ranks the half-B flip rates slightly better than the half-A flip rate itself).
The ranking is also well calibrated in levels: across SNR bins from $<0$ to $\ge3$, the mean flip rate falls monotonically from $0.74$ to $0.00$ for \Rhigh (\autoref{fig_theory_validation}a), and from $0.60$ to $0.00$ for the trained head (\autoref{fig_theory_validation_svm}a).

\paragraph{The SNR subsumes the bare margin.}
\autoref{prop:snr} says the relevant quantity is the margin \emph{divided by the directional spread}, not the margin alone.
The data agree (\Rhigh): controlling for the SNR, the linearized margin carries no residual information about the flip rate (partial Spearman $\mathrm{partial}(\hat q_{id}, \gamma_{\mathrm{lin}} \mid \mathrm{SNR}) = -0.06$), whereas controlling for the margin leaves the SNR almost fully informative ($\mathrm{partial}(\hat q_{id}, \mathrm{SNR} \mid \gamma_{\mathrm{lin}}) = -0.89$).
The denominator $s_c$ (the identity's spread along the decision direction) is thus not a refinement but a necessary part of the predictor.

\paragraph{Fairness reading.}
The SNR ordering across segments coincides with the flip-rate ordering for \Rhigh (median SNR / mean flip rate: African $1.78/0.15$, Asian $1.59/0.16$, Caucasian $1.27/0.22$, Indian $0.81/0.30$).
For the trained head, Indian identities also have the lowest median SNR and the highest mean flip rate ($1.77/0.126$), Asian identities the highest SNR and the lowest flip rate ($3.42/0.035$), and African and Caucasian identities are in between ($3.06/0.065$ and $2.60/0.062$).
Differences in robustness between segments are therefore explained by the same mechanism as differences between identities (coverage of the segment by the components and spread along the decision directions) which ties the fairness of robustness to segment-wise coverage.

\begin{figure}[h]
    \centering
    \includegraphics[width=\linewidth]{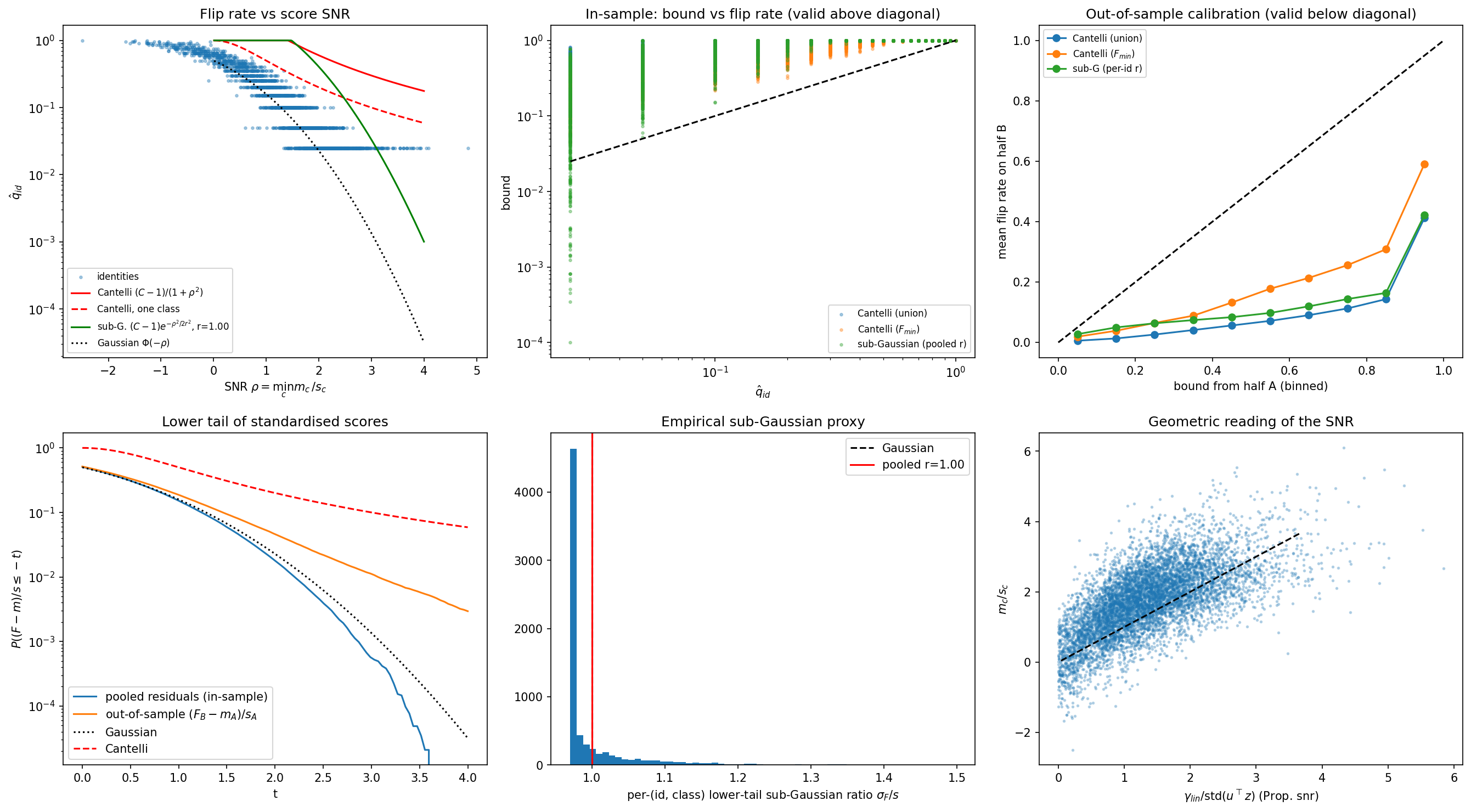}
    \caption{Full diagnostics of the validation of \autoref{thm:cantelli} for rule \Rhigh.
    \textbf{Top left:} per-identity flip rate against the SNR, with the Cantelli, sub-Gaussian, and Gaussian curves.
    \textbf{Top center:} in-sample validity (bound above the diagonal).
    \textbf{Top right:} out-of-sample calibration (valid below the diagonal).
    \textbf{Bottom left:} lower tail of the standardized scores $(F_c - m_c)/s_c$, in-sample and out of sample.
    \textbf{Bottom center:} per-(identity, class) lower-tail sub-Gaussian ratio.
    \textbf{Bottom right:} measured SNR $m_c/s_c$ against its geometric reading $\gamma_{\mathrm{lin}}/\sigma_{id,\hat\nabla}$ (\autoref{prop:snr}).}
    \label{fig:cantelli_full}
\end{figure}

\paragraph{Sub-Gaussian variant.}
\autoref{thm:cantelli} also offers an exponential bound if the centered score $F_c - m_c$ is sub-Gaussian.
For \Rhigh, in sample, the standardized residuals $(F_c - m_c)/s_c$ are Gaussian-like: pooled lower-tail sub-Gaussian ratio $r\approx1.0$, skewness $0.07$, excess kurtosis $-0.37$ (\autoref{fig:cantelli_full}, bottom left).
Out of sample, however, the standardized tails are heavier, not because the scores change, but because standardizing by moments estimated from only 10 images inflates the tails.
Since the exponential bound is exactly the one that is sensitive to the tails, we state the polynomial Cantelli bound as the main result and keep the Sub-Gaussian variant as a remark.

\paragraph{Geometric reading.}
Two predictions of \autoref{prop:snr} are checked directly; for the trained head, we check them duel by duel on the log-likelihood ratio of \autoref{prop:svm_member}, which has the same sign as the decision value and ranks the identities identically (Spearman $1.00$ between the two SNRs).
First, the gradient $\nabla F_c(\bm{\mu})$ should be essentially tangent to the sphere at $\bm{\mu}$; measured, the median tangent fraction of its norm is $0.994$ for \Rhigh, $0.99$ for \Rlow, and $0.90$ for REGI.
Second, the measured SNR $m_c/s_c$ should track its geometric approximation $\gamma_{\mathrm{lin}}/\sigma_{id,\hat\nabla}$; the two agree up to a Spearman correlation of $0.67$ for \Rhigh (\autoref{fig:cantelli_full}, bottom right), $0.99$ for \Rlow, and $0.86$ for REGI.
The dispersion around the trend is expected: it reflects the second-order (curvature) correction to $m_c$ discussed in \autoref{app:proofs}, whose terms grow with $\kappa_b$ (Step~1 of \autoref{app:proof_snr}), which is why the agreement is tighter at the bandwidth of the trained head.

\phantomsection
\section{Balanced Sampling via Iterative Proportional Fitting}
\label{app_training_sampling}

\begin{figure}
    \centering
    \includegraphics[width=1\linewidth]{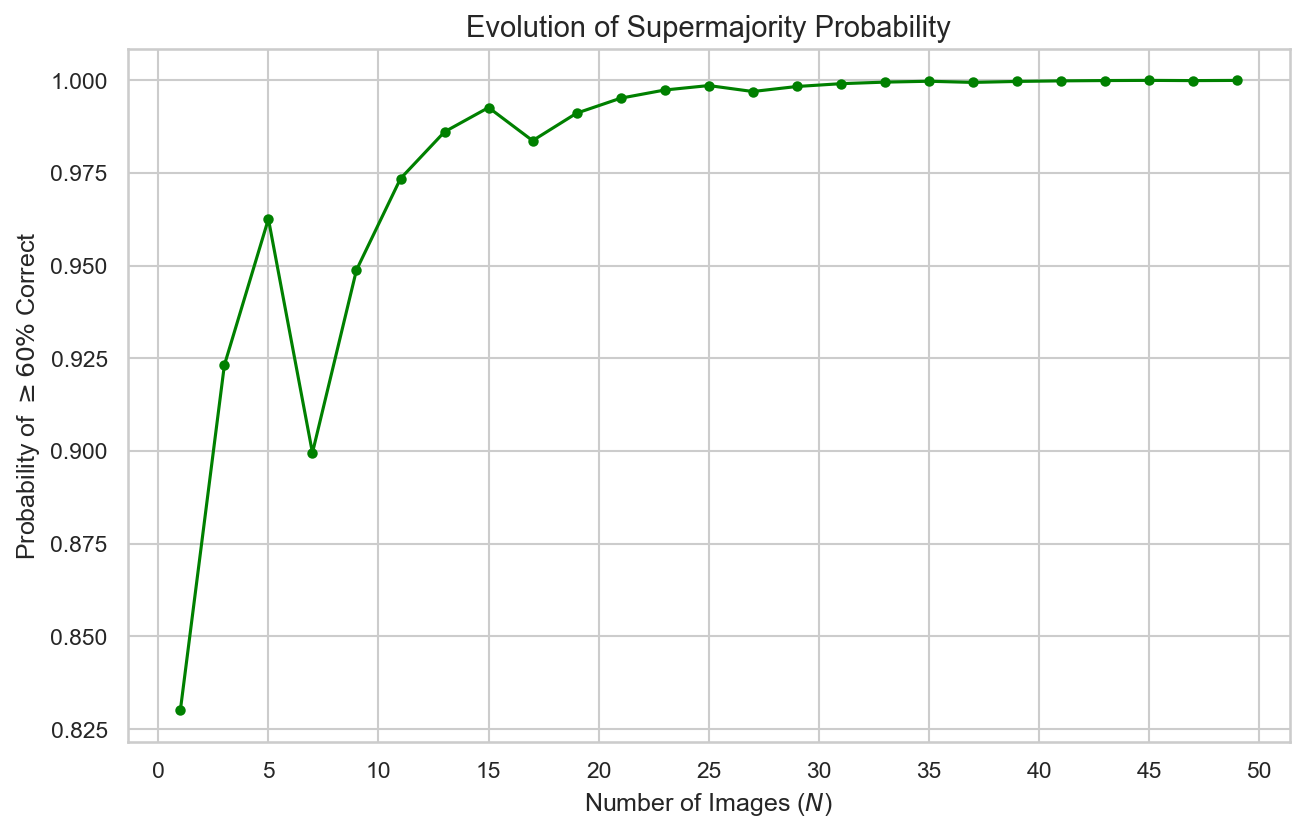}
    \caption{Theoretical evolution of the supermajority label being accurate depending on N, when k = 0.6 N (i.e., our threshold for WEG ethnicity estimation), and with p = 0.83, under the idealized assumption of independent errors (\autoref{app:subsec:majority_voting})}
    \label{fig:supermajority_curve}
\end{figure}
In this section, we formally describe the label inference and the sampling for creating $WEG^{tr}$, as mentioned in \autoref{subsec_dataset}, and validate it experimentally. The motivation behind the sampling is to create a dataset that faithfully reproduces the original structure of fine ethnicities, which are not compartmentalized into the 4 coarse ethnicities, but can often overlap them. We identify a good approach, a sampling based on the conditional probability $p(g|e)$ of a coarse ethnicity g, given a fine ethnicity e.

\subsection{Theoretical and Experimental Guarantees for Label Inference Through Identity-Wise Majority Voting}
\label{app:subsec:majority_voting}

Leveraging the predictions made by an ethnicity or gender classifier on
several images of the same identity allows the aggregated label to
substantially exceed the per-image accuracy of the underlying model.
Formally, let $p$ denote the probability that the classifier assigns the
correct label to a single image.
If prediction errors across different images of the same identity
were independent, the
number of correct predictions over $N$ images would follow a
$\mathrm{Binomial}(N, p)$ distribution.
We retain the majority label only when it represents at least $60\%$ (the threshold we kept for ethnicity estimation) of
the $N$ predictions, i.e., when the number of correct votes
$k \geq \lceil 0.6\,N \rceil$.
Under this idealized assumption, the probability that the correct class reaches the supermajority is:

\begin{equation}
    P\!\left(k \geq \lceil 0.6\,N \rceil\right)
    \;=\;
    \sum_{k=\lceil 0.6\,N \rceil}^{N}
    \binom{N}{k}\, p^{k}\,(1-p)^{N-k}.
    \label{eq:supermajority_app}
\end{equation}

As $N$ increases, this probability converges rapidly to 1 for any $p > 0.6$.
We provide the theoretical evolution of this probability for $p = 0.83$
(FFNet accuracy on the full BUPT dataset) in Figure~\ref{fig:supermajority_curve}.
Even at $N=5$ images, the supermajority probability already reaches $96.3\%$,
and at $N=20$ it exceeds $99.6\%$.
These figures are idealized upper bounds, for two reasons.
First, errors are not independent within an identity: variations of pose or
illumination do not remove systematic errors (e.g., for an identity whose
appearance is atypical of its group), which persist across all its images.
Second, \eqref{eq:supermajority_app} is the probability that the correct class
reaches the supermajority, not the accuracy of the labels that are retained;
the latter is what matters for WEG, and we measure it directly.
On BUPT, whose ground-truth labels are independent of FFNet, the identity-level
labels retained with our thresholds are $95.5\%$ accurate.
This is well above the per-image accuracy
($83\%$). Aggregation thus removed nearly $75\%$ of the per-image errors
(error rate from $17\%$ to $4.5\%$).
It is, however, below the independence-based figure, as expected from
correlated errors.
Aggregation therefore mitigates the error but does not eliminate it. As mentioned in \autoref{subsec_dataset}, the remaining error can be due to several reasons. Beyond circularity, it can stem from a taxonomy misalignment between FairFace and BUPT, or even from mistakes in BUPT's ground truth itself. This is why we also evaluate on BFW and RFW, whose labels do not come from FFNet, to control potential circularity. We argue that the results we obtained (SOTA performance among dedicated annotators for both gender and ethnicity inference) are convincing enough to rule out concerns about circularity.

As an extra sanity check, one annotator inspected the automatic ethnicity and
gender labels of 800 $\mathrm{WEG}^{t}$ identities. Fewer than $0.3\%$ of the
checked samples were detected (and removed).

\subsection{Balanced Sampling Procedure}

Consider a dataset with $N$ groups indexed by $g \in \{1,\ldots,N\}$ and $M$ subgroups indexed by $e \in \{1,\ldots,M\}$. Let $p(g|e)$ denote the conditional probability of group $g$ given subgroup $e$, satisfying $\sum_{g=1}^{N} p(g|e) = 1$ for all $e$.

We propose the following two-stage sampling procedure, whose distribution we denote by $q$ to distinguish it from the conditional $p(g|e)$ it is given:
\begin{enumerate}
    \item Sample a group $g$ uniformly with probability $q(g) = \frac{1}{N}$
    \item Within group $g$, sample subgroup $e$ with probability $q(e|g) = \frac{p(g|e)}{S_g}$
\end{enumerate}
where $S_g = \sum_{e=1}^{M} p(g|e) > 0$ denotes the total mass of group $g$ across all subgroups. The sampled pairs follow $q(g,e) = \frac{p(g|e)}{N S_g}$.
The sampling has two goals: balancing the subgroups, $q(e) = \frac{1}{M}$, and keeping how each subgroup spreads over the groups, i.e., reproducing the conditional it is given, $q(g|e) = p(g|e)$.

\begin{theorem}[Balanced Sampling Condition]
\label{thm:balanced}
The marginal sampling probability of subgroup $e$ is
\begin{equation}
    q(e) = \frac{1}{N} \sum_{g=1}^{N} \frac{p(g|e)}{S_g}
\end{equation}
and the following equivalence holds:

\noindent\textbf{$\bm{q(e) = \frac{1}{M}}$ and $\bm{q(g|e) = p(g|e)}$ for all $\bm{g, e}$ if and only if $\bm{S_g = \frac{M}{N}}$ for all $\bm{g \in \{1,\ldots,N\}}$. Thus, when sampling with regard to $\bm{p(g|e)}$, ensuring that $\bm{S_g = \frac{M}{N}}$ and sampling the coarse ethnicities uniformly enforce diversity with regard to the fine ethnicities, while preserving $\bm{p(g|e)}$ in the sampled data.}
\end{theorem}
This theoretical element motivates the use of this sampling.

\begin{proof}
By the law of total probability,
\begin{equation}
    q(e) = \sum_{g=1}^{N} q(e|g)\, q(g) = \sum_{g=1}^{N} \frac{p(g|e)}{S_g} \cdot \frac{1}{N} = \frac{1}{N} \sum_{g=1}^{N} \frac{p(g|e)}{S_g}.
\end{equation}

For the sufficiency, if $S_g = \frac{M}{N}$ for all $g$, then $q(g,e) = \frac{p(g|e)}{M}$, hence
\begin{equation}
    q(e) = \frac{1}{M} \sum_{g=1}^{N} p(g|e) = \frac{1}{M}
    \quad\text{and}\quad
    q(g|e) = \frac{q(g,e)}{q(e)} = p(g|e).
\end{equation}

For the necessity, suppose $q(e) = \frac{1}{M}$ and $q(g|e) = p(g|e)$ for all $g, e$. Bayes' rule within $q$ gives
\begin{align}
    S_g &= \sum_{e=1}^{M} p(g|e) = \sum_{e=1}^{M} q(g|e) \\
    &= \sum_{e=1}^{M} q(e|g)\, \underbrace{q(g)}_{1/N} / \underbrace{q(e)}_{1/M} \\
    &= \underbrace{\sum_{e=1}^{M} q(e|g)}_{=1} \cdot \frac{M}{N} = \frac{M}{N}.
\end{align}
\end{proof}


\subsection{Enforcing Balance via Iterative Proportional Fitting}

Given an empirical conditional probability matrix $\{\tilde{P}_e\}_{e=1}^M = \{\tilde{p}(g|e)\}_{e=1}^M$, we seek an adjusted matrix $\{P^*_e\}_{e=1}^M = \{p^*(g|e)\}_{e=1}^M$ that satisfies the balance constraints while minimally perturbing the original distribution. This is formalized as a constrained Kullback-Leibler divergence minimization problem~\citep{csiszar1975divergence,ireland1968contingency}.

\begin{problem}[Constrained KL-Divergence Minimization]
\label{prob:ipf}
Find $P^*$ that solves
\begin{equation}
\begin{aligned}
    \min_{P_e} \sum_e^M\quad & D_{\mathrm{KL}}(P_e \| \tilde{P}_e) =  \sum_{e=1}^{M}\sum_{g=1}^{N} p(g|e) \log \frac{p(g|e)}{\tilde{p}(g|e)} \\
    \text{s.t.} \quad & \sum_{e=1}^{M} p(g|e) = \frac{M}{N} \quad \forall g \in \{1,\ldots,N\} \\
    & \sum_{g=1}^{N} p(g|e) = 1 \quad \forall e \in \{1,\ldots,M\} \\
    & p(g|e) \geq 0 \quad \forall g,e
\end{aligned}
\end{equation}
\end{problem}

The Iterative Proportional Fitting (IPF) algorithm~\citep{deming1940least,sinkhorn1967concerning} provides an efficient method to solve Problem~\ref{prob:ipf}. IPF alternates between normalizing rows and columns until convergence. We apply this algorithm to our problem, following the pseudo code of Algorithm~\ref{alg:ipf}.

\begin{algorithm}[t]
\caption{Iterative Proportional Fitting (IPF)}
\label{alg:ipf}
\begin{algorithmic}[1]
\State \textbf{Input:} Empirical matrix $\tilde{P}$, tolerance $\epsilon$
\State \textbf{Initialize:} $P^{(0)} \gets \tilde{P}$, $t \gets 0$
\Repeat
    \State \textit{// Row normalization}
    \For{$g = 1$ to $N$}
        \State $r_g^{(t)} \gets \sum_{e=1}^{M} p^{(t)}(g|e)$
        \State $\hat{p}^{(t)}(g|e) \gets p^{(t)}(g|e) \cdot \frac{M/N}{r_g^{(t)}}$ \quad $\forall e$
    \EndFor
    \State \textit{// Column normalization}
    \For{$e = 1$ to $M$}
        \State $c_e^{(t)} \gets \sum_{g=1}^{N} \hat{p}^{(t)}(g|e)$
        \State $p^{(t+1)}(g|e) \gets \hat{p}^{(t)}(g|e) \cdot \frac{1}{c_e^{(t)}}$ \quad $\forall g$
    \EndFor
    \State $t \gets t + 1$
\Until{$\max_g |r_g^{(t)} - M/N| < \epsilon$ and $\max_e |c_e^{(t)} - 1| < \epsilon$}
\State \textbf{Return:} $P^* \gets P^{(t)}$
\end{algorithmic}
\end{algorithm}

\subsection{Theoretical Guarantees}

\label{thm:ipf_optimality}
Algorithm~\ref{alg:ipf} converges to the unique solution $P^*$ of Problem~\ref{prob:ipf}. The solution has the multiplicative scaling form
\begin{equation}
    p^*(g|e) = u_g^* v_e^* \tilde{p}(g|e)
\end{equation}
where $u_g^*, v_e^* > 0$ are scaling factors satisfying the marginal constraints
\begin{equation}
    \sum_{e=1}^{M} u_g^* v_e^* \tilde{p}(g|e) = \frac{M}{N}, \quad \sum_{g=1}^{N} u_g^* v_e^* \tilde{p}(g|e) = 1.
\end{equation}

The convergence and optimality of IPF for KL-divergence minimization subject to marginal constraints is well-established in the literature~\citep{csiszar1975divergence,sinkhorn1967concerning}. The algorithm performs block coordinate ascent on the dual problem, where each row (column) normalization step corresponds to optimizing over one set of dual variables while fixing the other~\citep{peyre2019computational}. The objective function is strictly convex, ensuring a unique global optimum. By strong duality~\citep{boyd2004convex}, the primal solution obtained from the optimal dual variables $p^*(g|e) = u_g^* v_e^* \tilde{p}(g|e)$ is the unique minimizer of Problem~\ref{prob:ipf}. For a comprehensive treatment of I-projections and the information-geometric perspective, we refer to~\citep{csiszar1975divergence}.

The IPF solution $P^*$ preserves the zero structure of $\tilde{P}$ (if $\tilde{p}(g|e) = 0$ then $p^*(g|e) = 0$) and minimally perturbs the original distribution in the sense of KL-divergence. This makes it particularly suitable for applications where the empirical associations $\tilde{p}(g|e)$ reflect meaningful semantic relationships that should be preserved while enforcing balance constraints.
\subsection{Experimental Verification}
We compare across 3 sampling strategies, the results obtained when training REGI on the resulting dataset. The 3 sampling strategies are as follow:
\begin{itemize}
    \item \textbf{WEG Uniform} consists in sampling an ethnicity present in a coarse ethnicity g with probability $\frac{1}{M_g}$ with $M_g = \#\{e, e\in g\}$, the number of fine ethnicities present in g.
    \item \textbf{WEG Cond} consists in sampling with regard to $\tilde{p}(g|e)$.
    \item \textbf{WEG IPF} consists in sampling with regard to $p^*(g|e)$
\end{itemize}

\begin{figure*}
    \centering
    \includegraphics[width=1\linewidth]{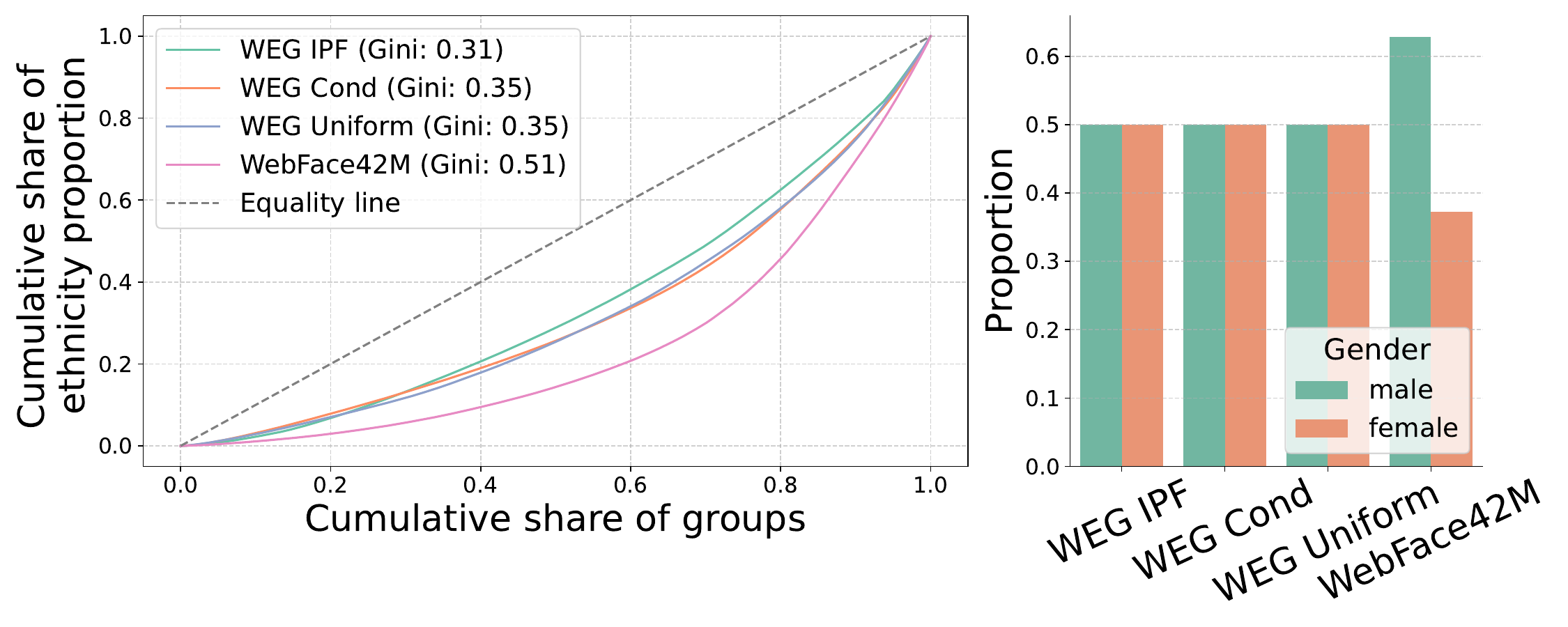}
    \caption{Fine ethnicities and gender proportion study for different balancing approaches.}
    \label{fig:balancing_analysis}
\end{figure*}

We show in \autoref{tab:balancing_analysis} that the WEG IPF sampling yields equivalent Accuracy (slightly better), but most importantly, yields fairer and more robust predictions than the other approaches. We think these results are a consequence of a more effective balancing (as shown by the Lorenz curve and the reported GINI coefficient in \autoref{fig:balancing_analysis}) than other sampling strategies. \autoref{fig:balancing_analysis} Results are coherent with \autoref{thm:balanced}.

\begin{table*}[t]
\centering
\resizebox{\linewidth}{!}{
\begin{tabular}{l|c|c|ccc|ccc|cc|cc|cc|cc}
\toprule
\multirow{3}{*}{} &
\multirow{3}{*}{\rotatebox{75}{Arch.}} &
\multirow{3}{*}{\rotatebox{75}{\#GFLOP}} &
\multicolumn{8}{c}{\large Ethnicity} &
\multicolumn{6}{c}{\large Gender} \\
\cmidrule(lr){4-11}\cmidrule(lr){12-17}
& & &
\multicolumn{3}{c}{Accuracy $\uparrow$} &
\multicolumn{3}{c}{Fairness $\downarrow$} &
\multicolumn{2}{c}{Robust. $\downarrow$} &
\multicolumn{2}{c}{Accuracy $\uparrow$} &
\multicolumn{2}{c}{Fairness $\downarrow$} &
\multicolumn{2}{c}{Robust. $\downarrow$} \\
\cmidrule(lr){4-6}\cmidrule(lr){7-9}\cmidrule(lr){10-11}
\cmidrule(lr){12-13}\cmidrule(lr){14-15}\cmidrule(lr){16-17}
& & &
\rotatebox{65}{BFW} & \rotatebox{65}{RFW} & \rotatebox{65}{WEG$^t$} &
\rotatebox{65}{BFW} & \rotatebox{65}{RFW} & \rotatebox{65}{WEG$^t$} &
\rotatebox{65}{BFW} & \rotatebox{65}{WEG$^t$} &
\rotatebox{65}{BFW} & \rotatebox{65}{WEG$^t$} &
\rotatebox{65}{BFW} & \rotatebox{65}{WEG$^t$} &
\rotatebox{65}{BFW} & \rotatebox{65}{WEG$^t$} \\
\midrule

\texttt{WEG IPF} & IR50 & 12.64 &
\textbf{95.9} & \textbf{95.8} & \underline{90.8} &
\textbf{0.95} & \underline{1.22} & \textbf{2.52} &
0.07 & \textbf{0.13} &
\textbf{97.9} & 94.7 & \underline{1.14} & \textbf{0.11} & \textbf{0.07} & \underline{0.19} \\

\texttt{WEG Cond} & IR50 & 12.64 &
\underline{95.8} & \textbf{95.8} & 90.7 &
1.21 & \textbf{1.18} & 2.66 &
0.07 & \underline{0.14} &
\underline{97.8} & 94.7 & 1.28 & 0.41 & \underline{0.08} & \textbf{0.18} \\

\texttt{WEG Uniform} & IR50 & 12.64 &
95.6 & \underline{95.6} & \textbf{91.0} &
\underline{1.12} & 1.23 & \underline{2.61} &
0.07 & \underline{0.14} &
\textbf{97.9} & 94.7 & \textbf{1.08} & \underline{0.29} & \textbf{0.07} & \underline{0.19} \\

\bottomrule
\end{tabular}
}
\caption{Ethnicity and gender inference accuracy, fairness, and robustness (HomE) for three training set variants of REGI (IR50, SVM-RBF). \textbf{Bold}: best; \underline{underline}: second best.}
\label{tab:balancing_analysis}
\end{table*}

\section{Comparison of \texorpdfstring{$\text{WEG}^t$}{WEGt} with Existing Benchmarks}
\label{app:benchmark_comparison}

\begin{figure*}
    \centering
    \includegraphics[width=1\linewidth]{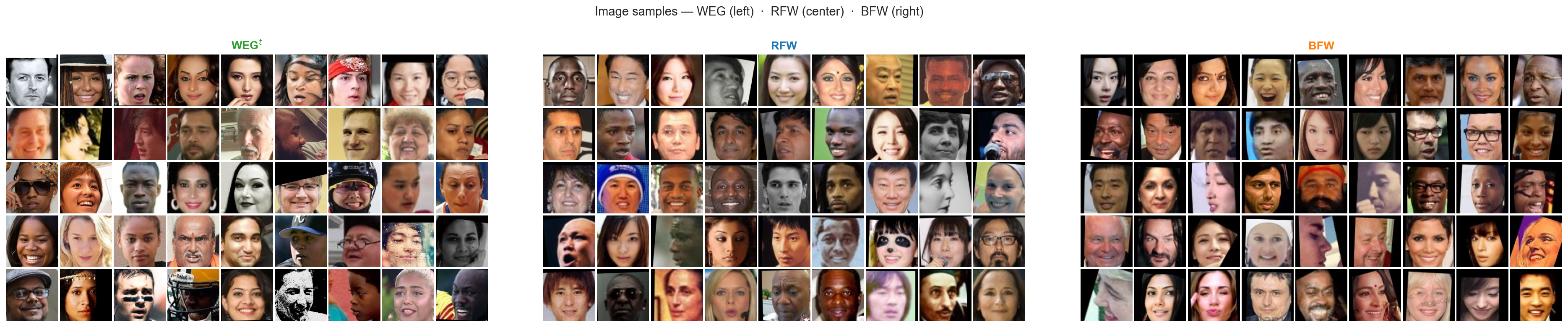}
    \caption{Samples drawn randomly from the different benchmark sets.}
    \label{fig:images_samples_benchmark_sets}
\end{figure*}

In this section, we highlight the specific characteristics of WEG$^t$ compared with existing benchmark sets. These proper characteristics can be decomposed in three points: 
\noindent\textbf{Fine-grained demographic diversity.}
\begin{figure*}
    \centering
    \includegraphics[width=1\linewidth]{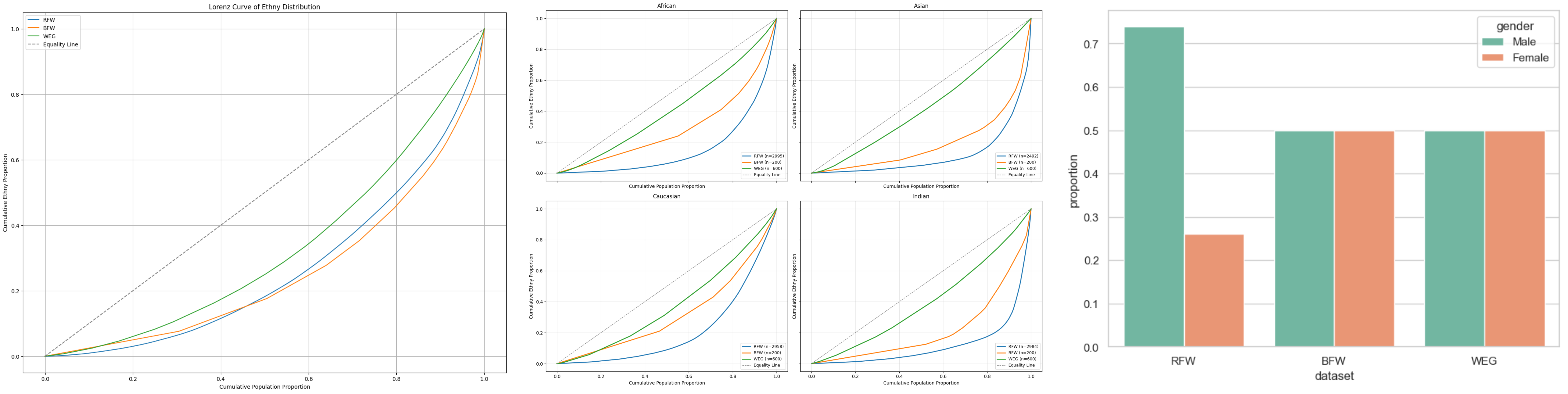}
    \caption{\textbf{Left} Lorenz curve for the overall distribution of fine ethnicities in different benchmark sets. The closer to the equality line, the more balanced.} \textbf{Center:} Lorenz curves for each coarse ethnicity. \textbf{Right}: Proportion occupied by each gender in each benchmark set.
    \label{fig:gini_wegt}
\end{figure*}
$\text{WEG}^t$ improves fine-grained demographic diversity over both BFW and RFW, as measured by the Gini coefficient (lower is better) computed across the fine-grained ethnicity sub-groups within each coarse label.
$\text{WEG}^t$ achieves a Gini coefficient of $0.35$, compared with $0.48$ for RFW and $0.49$ for BFW.
This lower value reflects a more balanced representation of fine-grained sub-groups within each coarse ethnic category, exposing identities that BFW and RFW systematically underrepresent.
Concretely, the diversification procedure described in Section~3.1 (which samples uniformly over fine-grained ethnicities rather than only over the four coarse labels) directly reduces this imbalance and produces a test set that is more sensitive to intra-group performance variations.
\begin{figure*}
    \centering
    \includegraphics[width=1\linewidth]{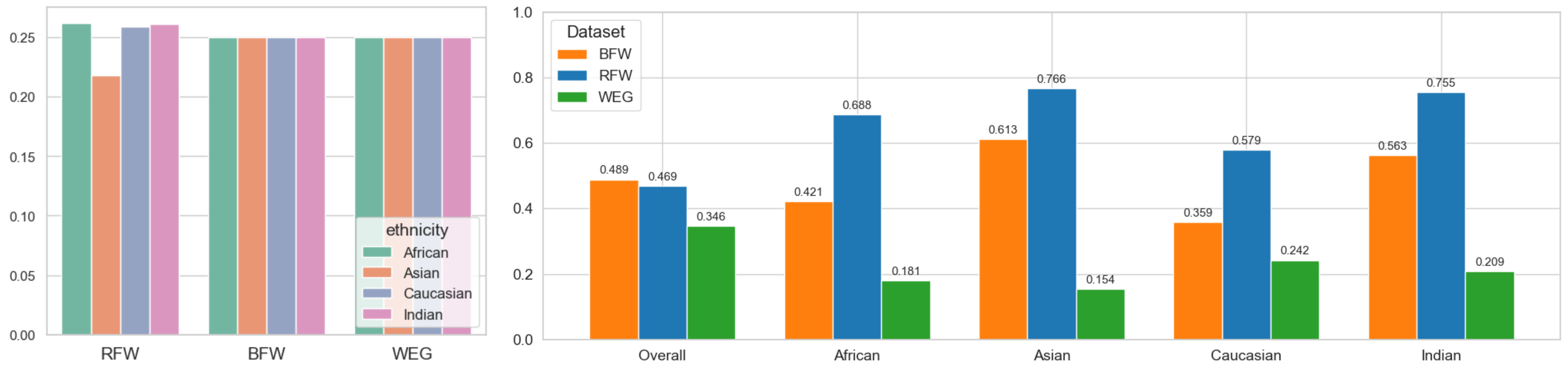}
    \caption{\textbf{Left:} Coarse ethnicities proportions for each benchmark set. \textbf{Right:} Gini coefficient for the fine ethnicities for each dataset. Overall stands for the Gini coefficient obtained on the whole dataset. We report the Gini coefficient of fine ethnicities for each coarse ethnicity.}
    \label{fig:balanced_wegt}
\end{figure*}

\noindent\textbf{Reduced accuracy saturation.}
BFW and RFW exhibit pronounced accuracy saturation for state-of-the-art models, which causes \textit{fairness metrics to collapse}: when all groups are predicted with near-ceiling accuracy, the degree of bias (DoB) tends toward zero regardless of the model's actual discriminative properties, rendering the benchmark uninformative.
As shown in Table~1, several baselines already reach accuracy plateaus on BFW and RFW, while $\text{WEG}^t$ preserves a larger margin for discrimination across all evaluated models.
This additional headroom makes $\text{WEG}^t$ \textit{more discriminative} for both current and future models, and ensures that fairness metrics remain meaningful as DAI performance continues to improve.

\noindent\textbf{Stronger robustness evaluation.}
$\text{WEG}^t$ contains approximately $\times 3$ more identities and $\times 2.5$ more images than BFW, providing the statistical depth required for reliable intra-identity consistency estimation via the HomE metric (Eq.~4).
RFW, by contrast, does not provide identity-level annotations and therefore cannot support the same identity-level robustness analysis; accuracy and fairness are the only dimensions assessable on RFW, as noted in Section~4.1.
The larger number of identities in $\text{WEG}^t$ also reduces the variance of the HomE estimator, yielding more stable robustness measurements across demographic groups and making cross-model comparisons more reliable.
\phantomsection
\section{Implementation detailed description}
\label{sec:supp_datasets}

\subsection{Existing Datasets References}
FairFace~\citep{Karkkainen2021FairFace} is described in detail in~\autoref{sec:related}.

BUPT~\citep{wang2021meta} is a dataset of real images that can be found \href{http://www.whdeng.cn/RFW/index.html}{at this URL}. We actually consider \textit{BUPT-BalanceFace} that contains 1.3M images from 28k celebrities. 
Four labels are considered, namely \textit{caucasian}, \textit{indian}, \textit{asian} and \textit{african}. The dataset is balanced w.r.t the number of identity per class (7k per label) and approximately balanced in terms of number of images: 324k for \textit{african}, 325k for \textit{asian}, 326k for \textit{caucasian} and 375k for \textit{indian}.

WebFace~\citep{zhu2023webface260m} is a dataset of real images, containing 4M identities represented by 260M face images, which a part (4M identities and 42M face images) has been curated to result into Webface42M.

\subsection{\texorpdfstring{Seed Images Collection}{Seed Images Collection}}

The list of ethnicities covers the different regions of the world to optimize the diversity of the created datasets.
The initial list was curated by prompting GPT-5.1 to provide up to 50 most populous ethnic groups including at least 1 million persons for major world regions (Africa, Asia, Europe, North America, South America, Oceania). In addition, we ran specific queries to get up to 20 ethnicities for large multi-ethnic countries, such as India or Indonesia, to improve their coverage. 
For instance, the list includes items such as \textit{Javanese, Malay, Sundanese, Batak} for \textit{Indonesia}. 
Since there is no one-to-one mapping between ethnicities and regions/countries, we deduplicated the items and obtained a list of 270 ethnicities.

We then populated the ethnicities by prompting GPT-5.1 to get 100 notable person names for each gender using 
\texttt{ 
``List up to 100 notable living ETHNICITY GENDER. Diversify the professions and occupations. 
Format the output in JSON, providing the name and the profession. Avoid duplicate names.''}
The list formatting was correct, but some duplicate names or name concatenations appeared in the results, and we filtered them out.
After filtering, the list included nearly 30,000 unique names, with a ~45\% ratio of females. 

Next, we collected 60 images for each name using a SERP API service over the Bing search engine and used RetinaFace~\citep{deng2020retinaface} to detect faces in the images and kept those whose width was at least 96 pixels.
We kept the identities that included at least 30 detected faces. 
Due to name ambiguity and retrieval imperfections, the search results contained noisy images and required filtering.
We implemented an automatic filtering method inspired by~\citep{Cao2018VGGFace2}.  
We extracted face embeddings using the AdaFace R100 model trained with WebFace12M~\footnote{https://github.com/mk-minchul/adaface}.
Then we compute an identity prototype by averaging the embeddings of the first five images including a single detected face.
We compared each face embedding with the prototype identity representation and retained only faces that are closer to the target prototype than to any other.
Finally, we applied a face verification protocol to further ensure that all faces belonged to the same identity. 
Preselected images of an identity were kept if their distance to at least one other image of the target identity was below a verification threshold. 
This threshold was optimized on the FAVCI2D dataset~\citep{popescu2022face}, a demographically diversified face verification dataset. 

To verify the quality of the filtering, we manually annotated the images of 100 randomly-selected identities. 
The average accuracy of the face-identity attributions was 99.3\%.
This score confirms the robustness of the proposed seed identity filtering. 
\subsection{Training and Inference details}

\textbf{For training the end-to-end (E2E) and finetuned (FT) classifier} (c.f. \autoref{tab_ablation_training_strategy}, we set the training duration to 30 epochs for E2E and 10 epochs for FT, with a batch size of 256. We use a warmup-cosine learning rate scheduler. The learning rate reaches its peak at 1e-3 for E2E training and 1e-4 for FT. The whole backbone is updated in both cases. Fine-tuning is performed after the same 30-epoch face-recognition pretraining as REGI. For this ablation, use the same iResNet50 backbone for fair comparison. We use a CrossEntropy loss and the augmentation described below in both cases.

\noindent For training the \textbf{face recognition classifiers} (REGI pretraining task), we employed the standard setup from AdaFace. We used the AdaFace loss with parameter h set to 0.333 and m set to 0.4. We applied the standard framework augmentations for face recognition training: random flipping, crop augmentation, low-resolution augmentation, and photometric augmentation. We trained the model for 30 epochs using the SGD optimizer with momentum and weight decay fixed at 5e-4. The scheduler was a step LR scheduler that divides the learning rate by 10 at epochs 12, 20, and 24. To ensure stability of the AdaFace loss when training the ResNets (torchvision implementation) 50 and 101, we add a fully connected layer to the models to project the original 2024 latent space to 512.

\noindent \textbf{The SVM implementation} is from scikit-learn ~\citep{scikit-learn}. To accelerate the computation of cross distances, we implemented a wrapper that performs this phase on a GPU. This allows us to drastically reduce both training and inference time (training time drops from 40 minutes to 2 minutes on a training set of 100k samples). For the RBF kernel, we use the scaling gamma defined as \(\frac{1}{D \cdot \text{Var}(X)}\), where \(D\) is the dimension of the feature vectors (512) and \(X\) are the input vectors
For the ablation on the datasets (\autoref{tab_ablation_head_dataset}), we found that, in the case of imbalanced training set with regard to the predicted label, a weighted hinge loss yields better performance than the unweighted one. Thus, we use, when training on FairFace, and when training on BUPT for gender inference, the weighting defined as: \(\text{Weight}(\text{Class}_i) = \frac{0.5}{\text{Frequency}(\text{Class}_i)}\). Class weighting is not needed on WEG$^{tr}$, which is balanced with regard to gender and ethnicity (\autoref{app_training_sampling}).
The RBF head is the C-SVC, with the hinge loss and regularization parameter $C=1$ (SMO solver capped at $10^4$ iterations); for more than two classes, it predicts by one-vs-one voting over one binary head per pair of classes, each with its own intercept (\autoref{app:ovo}).

\noindent\textbf{Checkpoint selection.} The backbones are trained with the fixed schedule above, and the SVM heads have no tuned hyperparameter. For each backbone, we evaluate the REGI head at every pretraining epoch and keep the epoch with the best accuracy on the validation split WEG$^v$. The test sets (BFW, RFW, and WEG$^t$) are evaluated only at the selected epoch and are never used to select a checkpoint or a hyperparameter of REGI.

All trainings are performed on a compute device having 250 GB of RAM, 32 CPU cores and an NVIDIA H100 GPU.

As for the inference of the VLMs we used the following approaches:
For the CLIP models, we leverage the common text/image encoding space: we encode each class name and compute the cosine distance between the input image embedding and each class embedding, assigning the class with the smallest distance.

For QWEN models, we use the following prompt for ethnicity prediction:  \texttt{ ``Please analyze the image and determine the apparent ancestry of the person shown. Answer with one of the following: "Asian", "Caucasian", "African", "Indian. Return only the ancestry label in lowercase, nothing else.``}

As for gender: \texttt{``Please analyze the image and determine the apparent gender of the person shown. Answer with one of the following: 'male', 'female'. Return only the gender label in lowercase, nothing else.``}
\subsection{Architecture Parameters}

\begin{table}[h]
\centering
\begin{tabular}{l|c|c}
\hline
\textbf{Architecture(s)} & \textbf{\#Parameters (M)} & \textbf{GFLOPS} \\
\hline
RN18 & 11.2 & 0.98 \\
ViT-T & 19.1 & 2.76\\
RN34 & 21.3 & 1.94 \\
IR18 & 24.0 & 5.24\\
RN50 & 24.6 & 2.18 \\
IR50 & 43.5 &  12.64\\
RN101 & 42.5 & 4.04\\
ViT-S & 76.0 & 11.00\\
Swin-B & 109 & 30.92 \\
VGG-Face & 134 & 31.06\\
CLIP ViT-L & 427 & 155.4 \\
CLIP ViT-B &151 & 8.74 \\
QWEN3 4B & 4437 & 1101 \\
QWEN3 8B & 8767 & 1973 \\
\hline
\end{tabular}
\caption{Parameter count and FLOPS (computed with ptflops, except for QWEN, which required the use of deepspeed.profiling) to architecture mapping for DAI pipelines.}
\label{tab:param_mapping}
\end{table}

We report in \autoref{tab:param_mapping} the parameters and GFLOPS associated with each architecture mentioned in the main paper. While allowing for significantly better performances, the backbones used by REGI-Face require lower parameter count and computational power.

\phantomsection
\section{Details on metrics}
\label{sec:supp_metrics}

\subsection{Performance Metrics}
The annotation raw and group-wise performance of \ref{tab_main} is estimated with \textit{Accuracy}, with the exception of the group-wise gender performance, which relies on the TPR, since it is a binary classification task, defined, with its counterpart FPR as:
\begin{itemize}
    \item \textit{True Match Rate (TMR)} or \textit{True positive Rate (TPR)} or \textit{Sensitivity} is the number of actual positive cases correctly identified over the actual number of positive samples in the dataset 
    \item \textit{False Match Rate (FMR)}, or \textit{False Positive Rate (FPR)}, is the number of negative cases incorrectly identified as positive by the FAS over the actual number of negative samples.
\end{itemize}
To ensure readability, the reported performance metrics are multiplied by 100 (i.e., accuracy is reported between 0 and 100).
\subsection{Fairness Metrics}\label{sec:supp_metrics_fairness}
To estimate the fairness in the main paper, we considered the Degree of Bias (DoB) \citep{gong2020joint_debiaising} for ethnicity inference, which is the standard deviation of the per-group accuracies. A lower standard deviation means that the performance varies less from one group to another, thus implying a fairer annotator.

Other aggregation metrics, such as \textit{Demographic Parity Difference (DPD)} and \textit{Demographic Parity Ratio (DPR)} \citep{equlizeodddemographocparity, demographicparity} are derived from the same principle, aiming at achieving equal representation of the demographic groups.

\textit{Equalized Odds Difference (EOD)} and \textit{Equalized Odds Ratio (EOR)} \citep{equlizeodddemographocparity,equlizedodd}  require that the FAS's performance is independent of the demographic group, that is, the TPR or FPR are the same across all groups. 
The EOD is defined by the absolute difference between the smallest and largest values for the considered performance metric (TPR or FPR) across groups, while EOR is defined according to their ratio. Similarly to demographic parity, these metrics are in $[0, 1]$; a FAS is perfectly fair when its EOD is zero or its EOR is one. We used EOD for evaluating the fairness with regard to gender inference, which in a binary classification setup is equivalent to measuring the difference between the two TPR for Male and Female. In all tables, similarly to the performance metrics, the reported fairness is DoB $\times 100$ for ethnicity and EOD $\times 100$ for gender (e.g., a DoB of $0.95$ is a standard deviation of $0.0095$ between per-group accuracies).

\begin{figure*}
    \centering
    \includegraphics[width=\linewidth]{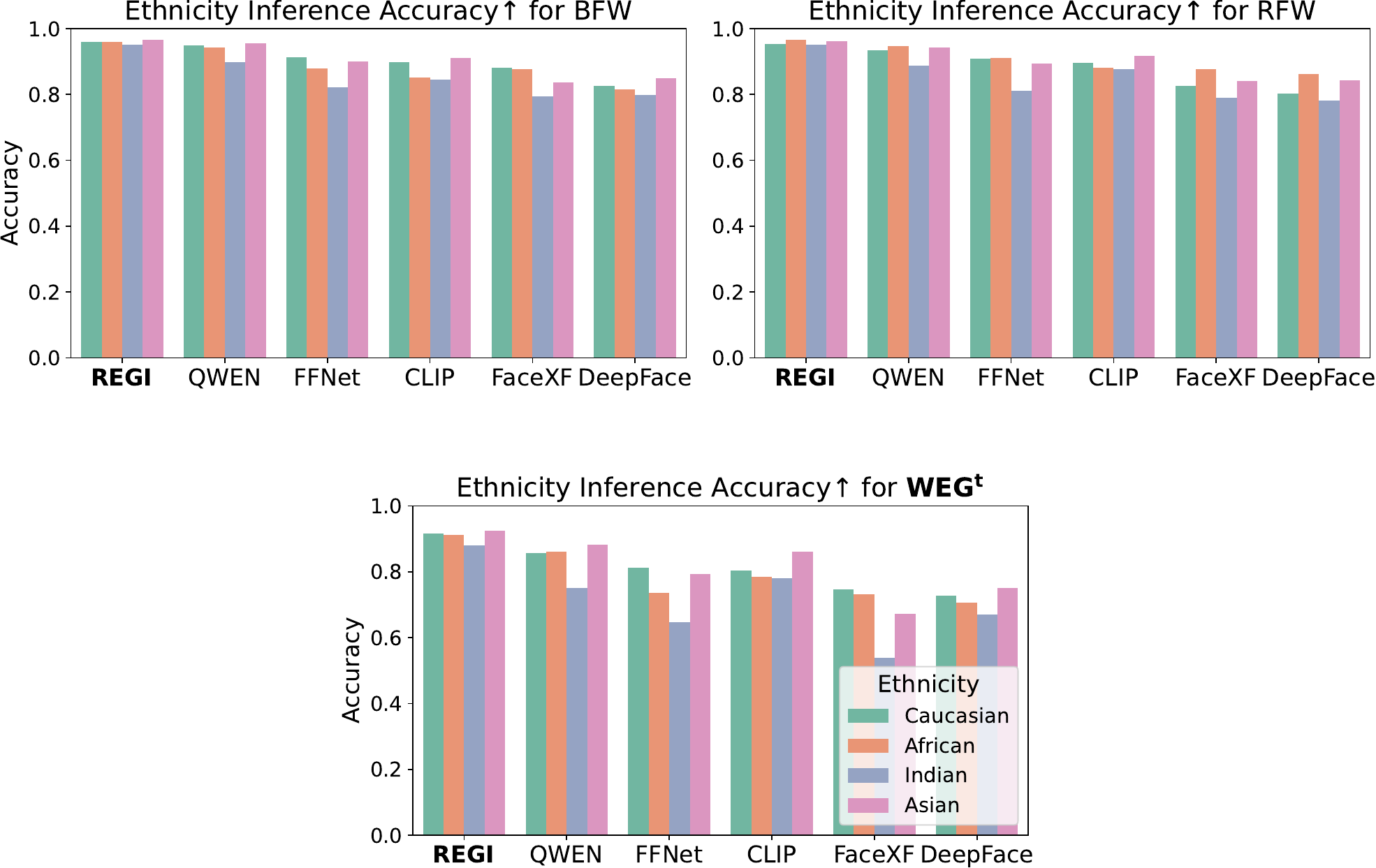}
    \caption{Accuracy per ethnicity group on ethnicity inference task.}
    \label{fig:ethnywiseethnipredacc}
\end{figure*}

\begin{figure*}
    \centering
    \includegraphics[width=\linewidth]{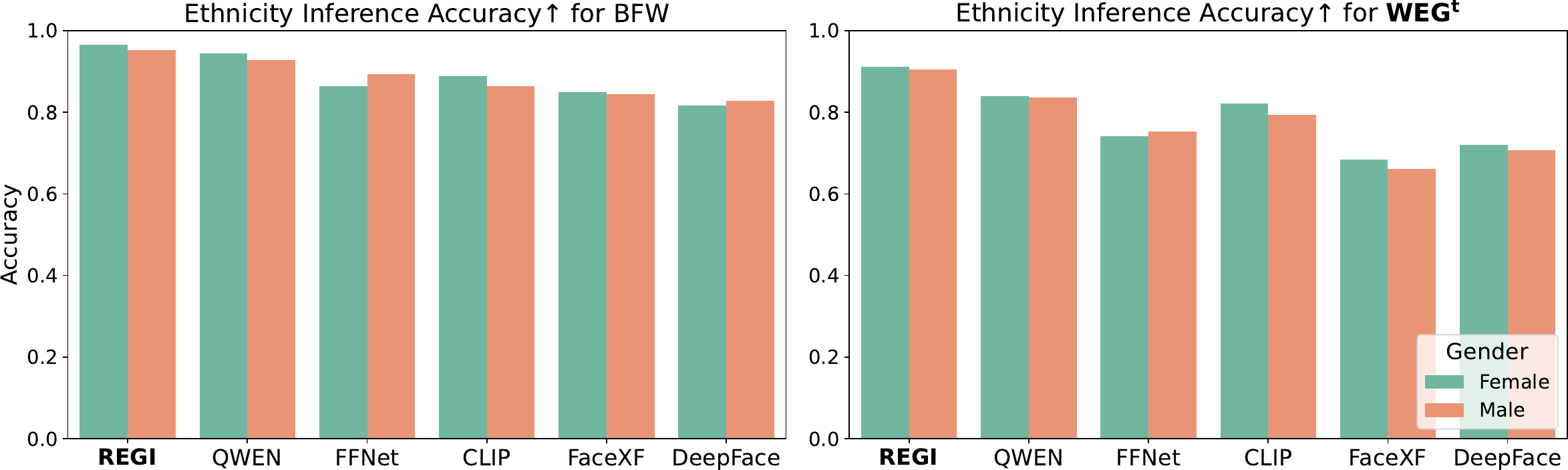}
    \caption{Accuracy per gender on ethnicity inference task.}
    \label{fig:genderwiseethnypredacc}
\end{figure*}

We report below additional plots to illustrate predictor fairness. Confirming the results reported in \autoref{tab_main}, \autoref{fig:ethnywiseethnipredacc} reports the accuracy ethnicity-wise for the ethnicity prediction task, showing that REGI achieves stable prediction performance across all 4 segments. We also analyze the fairness of ethnicity prediction with regard to gender in \autoref{fig:genderwiseethnypredacc}, highlighting the robustness of REGI.

\begin{figure*}
    \centering
    \includegraphics[width=\linewidth]{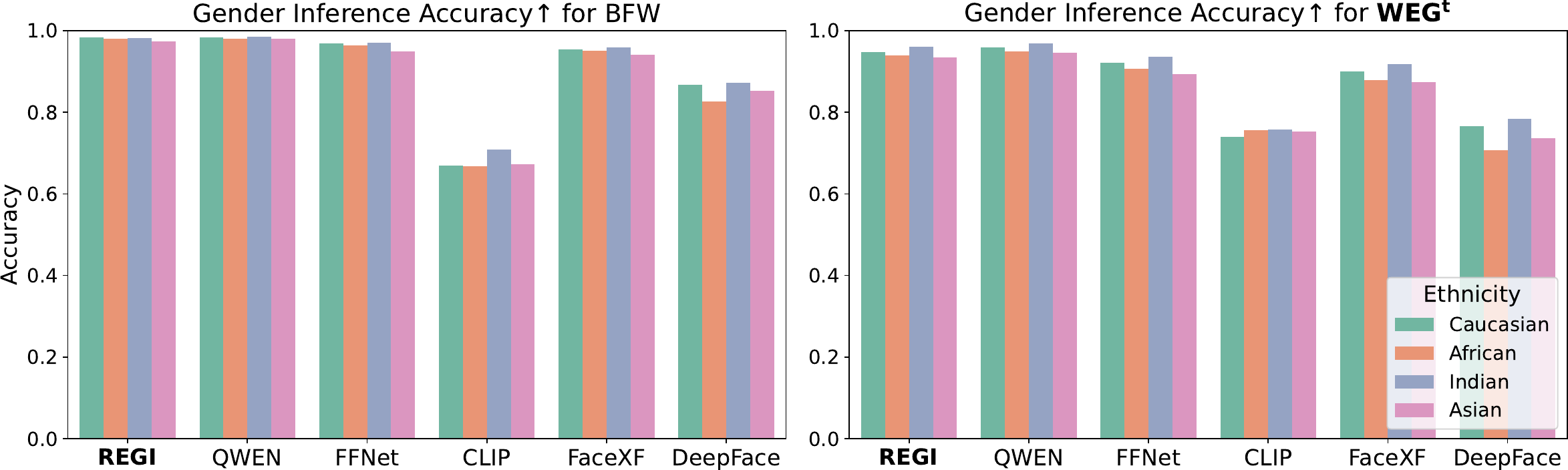}
    \caption{Accuracy per ethnicity on gender inference task.}
    \label{fig:ethnywisegenderacc}
\end{figure*}

\subsection{Label Robustness Metric}\label{sec:supp_metrics_robustness}
Let us consider an image dataset $\mathcal{I}=\{I^{id}_j; id\in [\![1,D]\!, j\in [\![1,N_{id}]\!] \}$, with $D$ identities, an identitity $id$ being represented by $N_{id}$ images. 
Such datasets are typically face recognition-like, containing images grouped by identity (BFW, WebFace, BUPT, CASIA, etc.). We consider a labeling function $f_\mathcal{A}^\mathcal{C}$ that attributes a label to each image, each label being an element of a finite set $\mathcal{C}$, and depends of a dataset $\mathcal{A}$ ($f_\mathcal{A}^\mathcal{C}$ is defined below). 
We propose to consider three metrics to reflect the robustness of the labeling system $(\mathcal{A},\mathcal{C})$. The general idea is that a good labeling system should (at least) attribute as much as possible images of a given identity to the same label.

\textbf{Macro majority accuracy}. We count, for each identity $id$, the images that carry its majority label, and divide the total count by the number of images of the dataset: 
\begin{equation}
    MaMA = \frac{\displaystyle\sum_{id=1}^D  \displaystyle\max_{k=1...N_{id}} \left( \sum_{j=1}^{N^{id}} \delta_{f_\mathcal{A}^\mathcal{C}(I^{id}_j)=f_\mathcal{A}^\mathcal{C}(I^{id}_k)} \right)}{\sum_{id} N_{id}}
\end{equation}
    
\textbf{Micro majority accuracy} For each identity, we consider the proportion of images labeled with the majority label and compute its average over all identities: 
\begin{equation}
    MiMA = \frac{1}{D}\sum_{id=1}^D \frac{1}{N_{id}} \displaystyle\max_{k=1...N_{id}} \left( \sum_{j=1}^{N^{id}} \delta_{f_\mathcal{A}^\mathcal{C}(I^{id}_j)=f_\mathcal{A}^\mathcal{C}(I^{id}_k)}\right)
\end{equation}

``Macro'' and ``micro'' refer here to the scale at which the majority labels are aggregated, and should not be confused with micro/macro average. MaMA pools the images of the whole dataset (dataset scale, every image has the same weight), whereas MiMA first computes the majority-label rate of each identity and then averages these rates (identity scale, every identity has the same weight). In the terminology of macro- and micro-averaged classification metrics, MaMA is therefore a micro-average over images and MiMA a macro-average over identities. The two coincide when all identities have the same number of images, and they differ by at most $0.25$ points in \autoref{tab:supp_all_robustness}.

Last, let remind that in the main paper we consider, for each identity $id$, the relative frequency of each possible label $k\in\mathcal{C}$ noted as $p_{id}^k = \frac{1}{N_{id}} \sum_{j=1}^{N^{id}} \delta_{f_\mathcal{A}^\mathcal{C}(I^{id}_j)=f_\mathcal{A}^\mathcal{C}(I^{id}_k)}$. We then compute the \textbf{homogeneity entropy} as the average entropy of $p$ over all identities:
\begin{equation*}
HomE = \frac{1}{D} \sum_{id}\frac{1}{\log(C)}\sum_k - p_{id}^k \log(p_{id}^k)    \tag{\ref{eq:def_HomE} revisited} 
\end{equation*}

These metrics reflect the average variation of the attributions for each entity. Ideally, all images of a given entity are attributed to the same label. In this case, the \textit{homogeneity entropy} \textit{macro majority accuracy} and \textit{micro majority accuracy}  are respectively 0,1 and 1. In the worst case, the images of a given entity are uniformly distributed over all $C$ labels, leading to the three metrics above being respectively 1, $\frac{1}{C}$ and $ \frac{1}{C}$. 
We thus normalize MiMA and MaMA by multiplying by $\frac{C}{C-1}$ and removing $\frac{1}{C-1}$ such that the worst value is 0 and the best value is 1

\textbf{Labelling function} the function $f_\mathcal{A}^\mathcal{C}$ project an image onto a unique label in $\mathcal{C}$. It is defined according an image dataset $\mathcal{A}$. We consider two versions of $f_\mathcal{A}^\mathcal{C}$:
\begin{itemize}
    \item a non-parametric function: each image of $\mathcal{A}$ is described with an image encoder that project it into an euclidean space. It then attributes a label to an image according to its nearest neighbors (1-NN or k-NN)
    \item a parametric function, such as a neural network, that is learnt on $\mathcal{A}$, with labels in $\mathcal{C}$, and a cross-entropy loss.
\end{itemize}

\subsection{Robustness Results}\label{sec:supp_results_robustness}
\begin{figure}
    \centering
    \includegraphics[width=1\linewidth]{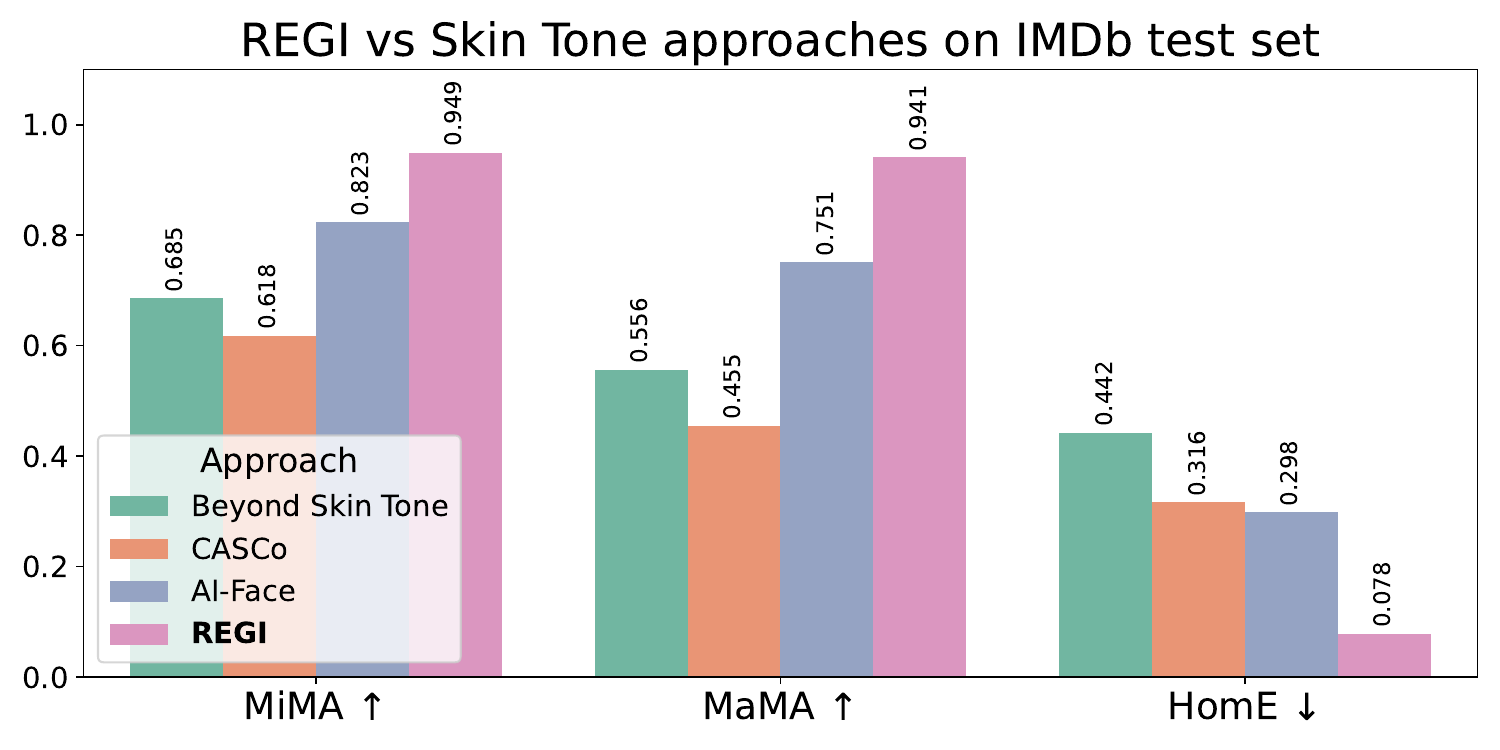}
    \caption{Robustness comparison between REGI and Skin Colors base approaches : Beyond Skin Tone (ICCV 2023), CASCo (Social Science Quarterly 2023) and the hybrid annotation of AI-Face (2025)}
    \label{fig:REGIvsSkineToneImdb}
\end{figure}

Results of robustness for all the methods introduced in \autoref{tab_main} are reported in \autoref{tab:supp_all_robustness}, in terms of all three metrics. In this table, MiMA and MaMA show very similar results. This is not surprising. Their formulation implies different behavior under heterigeneous number of images per identity. To see their specific behavior, we reported robustness values on the IMDb dataset in \autoref{fig:REGIvsSkineToneImdb}. 

\begin{figure*}
    \centering
    \includegraphics[width=1\linewidth]{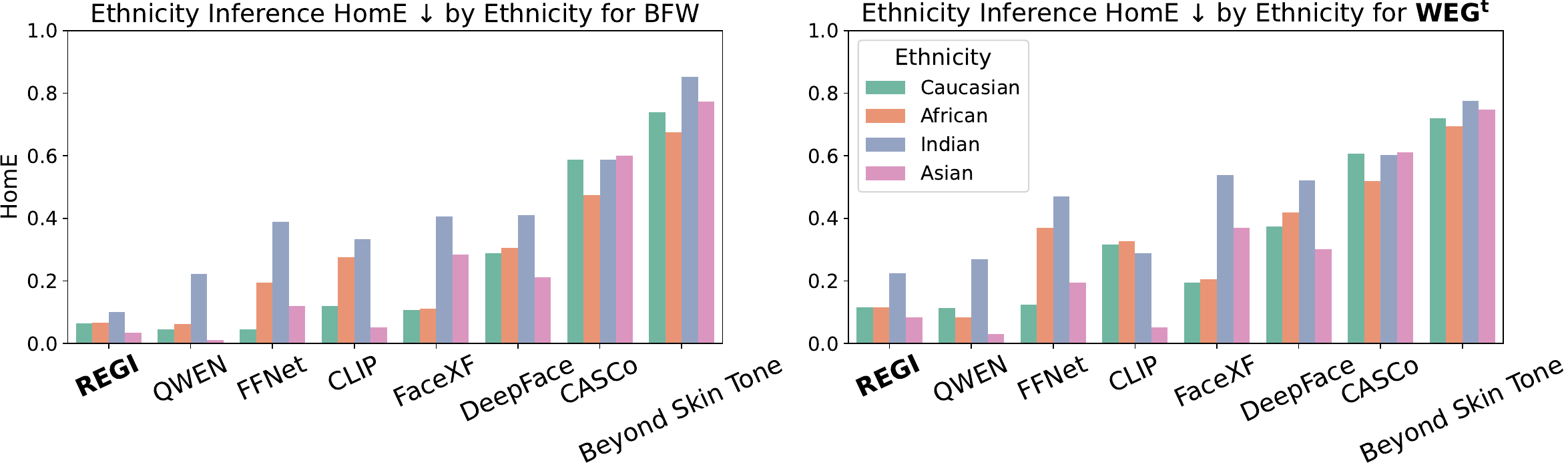}
    \caption{Per ethnicity segment robustness. We compare REGI with the baselines of \autoref{tab_main} alongside two skin color based approaches.}
    \label{fig:ethinfhomeeth}
\end{figure*}

\begin{figure*}
    \centering
    \includegraphics[width=1\linewidth]{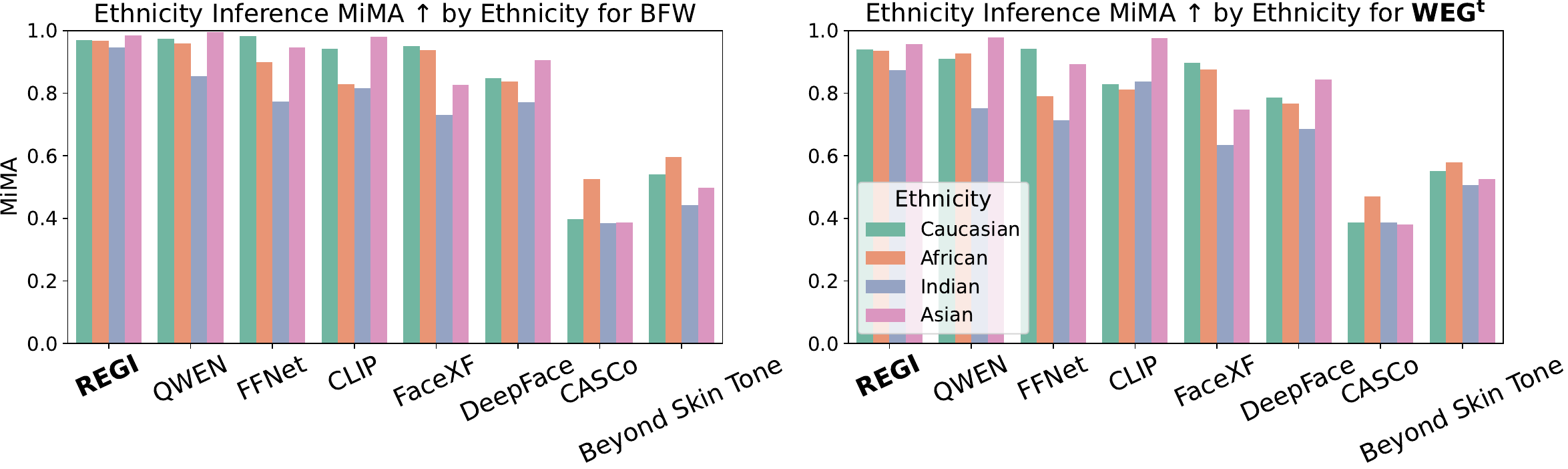}
    \caption{Per ethnicity segment robustness. We compare REGI with the baselines of \autoref{tab_main} alongside two skin color based approaches.}
    \label{fig:ethinfmimaeth}
\end{figure*}

\begin{figure*}
    \centering
    \includegraphics[width=1\linewidth]{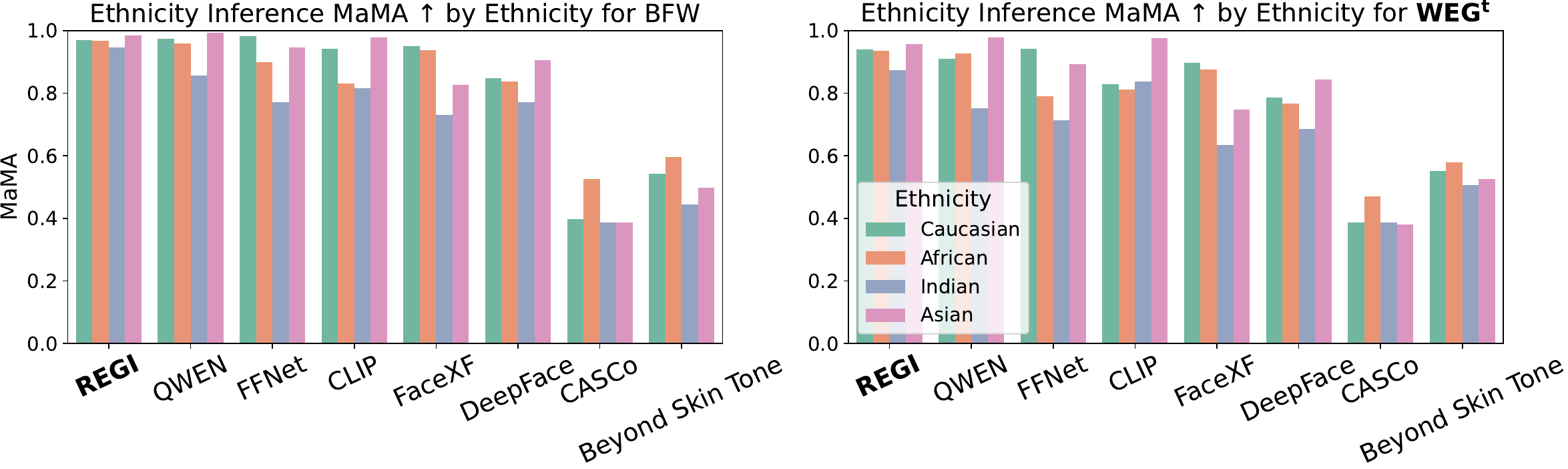}
    \caption{Per ethnicity segment robustness. We compare REGI with the baselines of \autoref{tab_main} alongside two skin color based approaches.}
    \label{fig:ethinfmamaeth}
\end{figure*}

In this Figure, we compare REGI against approaches based on skin color (CASCo, Beyond Skin Tone \citep{Thong2023BeyondSkinTone}, and AI-Face hybrid annotation on IMDb \citep{lin2025ai_face}). Such a comparison between different taxonomies is not possible with traditional performance metrics, such as Accuracy, and is one of the strongest motivations for using our robustness metrics. While a perfect robustness score is not sufficient to assess that an annotator is perfect, \textbf{poor robustness metrics imply an annotation scheme of poor quality}. The application of these robustness analyses on skin tone-based approaches (\autoref{fig:ethinfmamaeth}, \autoref{fig:ethinfmimaeth}, \autoref{fig:ethinfhomeeth}, and \autoref{fig:REGIvsSkineToneImdb}) allows us to conclude that demographic schemes based on skin color are unfortunately of poor quality compared to classic 4-ethnicity classification. This is especially highlighted by the comparison between REGI and the hybrid annotation performed by \citep{lin2025ai_face} in \autoref{fig:REGIvsSkineToneImdb}. 

\begin{table*}[t]
\centering
\resizebox{\linewidth}{!}{
\begin{tabular}{l|c|c|cc|cc|cc|cc|cc|cc}
\toprule
\multirow{3}{*}{} &
\multirow{3}{*}{\rotatebox{75}{Arch.}} &
\multirow{3}{*}{\rotatebox{75}{\#GFLOP}} &
\multicolumn{6}{c}{\large Ethnicity} &
\multicolumn{6}{c}{\large Gender} \\
\cmidrule(lr){4-9}\cmidrule(lr){10-15}
& & &
\multicolumn{2}{c}{MaMA $\uparrow$} &
\multicolumn{2}{c}{MiMA $\uparrow$} &
\multicolumn{2}{c}{HomE $\downarrow$} &
\multicolumn{2}{c}{MaMA $\uparrow$} &
\multicolumn{2}{c}{MiMA $\uparrow$} &
\multicolumn{2}{c}{HomE $\downarrow$} \\
\cmidrule(lr){4-5}\cmidrule(lr){6-7}\cmidrule(lr){8-9}
\cmidrule(lr){10-11}\cmidrule(lr){12-13}\cmidrule(lr){14-15}
& & &
\rotatebox{65}{BFW} & \rotatebox{65}{WEG$^t$} &
\rotatebox{65}{BFW} & \rotatebox{65}{WEG$^t$} &
\rotatebox{65}{BFW} & \rotatebox{65}{WEG$^t$} &
\rotatebox{65}{BFW} & \rotatebox{65}{WEG$^t$} &
\rotatebox{65}{BFW} & \rotatebox{65}{WEG$^t$} &
\rotatebox{65}{BFW} & \rotatebox{65}{WEG$^t$} \\
\midrule

FFNet{\tiny~\citep{Karkkainen2021FairFace}} & RN34 & 1.94 &
 89.97 & 83.51 & 90.00& 83.51 & 0.19 & 0.29 & 96.60 & 91.97 & 96.60 & 91.97 & 0.13 & 0.28 \\

DeepFace{\tiny~\citep{serengil2024benchmark}} & VGG16 & 31.06 &
83.15 & 79.12 & 83.16 & 79.12 & 0.30 & 0.37 & 90.00 & 89.41 & 90.01 & 89.41 & 0.31 & 0.33 \\

FaceXF.{\tiny~\citep{narayan2025facexformer}} & Swin-B & 30.92 & 86.18
 & 78.93 & 86.19 & 78.93 & 0.23 & 0.33 & 95.64 & 90.50& 95.63 & 90.50 & 0.12 & 0.21\\

CLIP{\tiny~\citep{radford2021learning}} & ViT-B & 8.74 & 88.29
 & 78.88 & 88.34& 78.88 & 0.21 & 0.36 & 82.93 & 84.90& 82.99& 84.90 & 0.44 & 0.42 \\

CLIP{\tiny~\citep{radford2021learning}} & ViT-L & 155.4 & 89.17
 & 87.88 & 89.16 & 88.13 & 0.20 & 0.21 & 86.29 & 86.32 & 86.34 & 86.32 & 0.39 & 0.39 \\

QWEN3{\tiny~\citep{bai2025qwen3}} & 4B & 1101 &94.60
 & 89.44 & 94.59& 89.44 & 0.11 & 0.19 & \underline{98.22} & \textbf{95.98} & \underline{98.22} & \textbf{95.98} & \underline{0.07}& \textbf{0.15} \\

QWEN3{\tiny~\citep{bai2025qwen3}} & 8B & 1973 &91.54
 & 89.93 & 91.58 & 89.93 & 0.16 & 0.18 & \textbf{99.08} & \textbf{95.98} & \textbf{99.04} & \textbf{95.98} & \textbf{0.05} & \textbf{0.15} \\

\midrule

REGI & RN18 & 0.98 &
94.48 & 88.34 & 94.48 & 88.34 & 0.11 & 0.22 &
97.25 & 92.42 & 97.25 & 92.42 & 0.11 & 0.26 \\

REGI & RN34 & 1.94 &
92.85 & 85.09 & 92.85 & 85.09 & 0.15 & 0.27 &
96.11 & 90.61 & 96.12 & 90.61 & 0.15 & 0.31 \\

REGI & IR18 & 5.24 &
95.31 & 89.93 & 95.31 & 89.93 & 0.10 & 0.19 &
97.61 & 93.85 & 97.62 & 93.85 & 0.10 & 0.22 \\

REGI & RN50 & 2.18 &
96.02 & 90.60 & 96.01 & 90.60 & \underline{0.08} & 0.17 &
98.11 & 94.17 & 98.12 & 94.17 & 0.08 & 0.21 \\

REGI & ViT-T & 2.76 &
96.00 & 90.75 & 96.01 & 90.75 & 0.09 & 0.17 &
97.95 & 94.36 & 97.97 & 94.36 & 0.08 & 0.20 \\

REGI & RN101 & 4.04 &
96.07 & 91.02 & 96.06 & 91.02 & \underline{0.08} & 0.17 &
98.21 & 94.39 & \underline{98.22} & 94.39 & 0.08 & 0.20 \\

REGI & IR50 & 12.64 &
\textbf{96.68} & \textbf{92.68} & \textbf{96.66} & \textbf{92.68} & \textbf{0.07} & \textbf{0.13} &
98.18 & \underline{94.84} & 98.18 & \underline{94.84} & \underline{0.07} & \underline{0.19} \\

REGI & ViT-S & 11.00 &
\underline{96.63} & \underline{91.69} & \underline{96.63} & \underline{91.69} & \textbf{0.07} & \underline{0.15} &
98.17 & 94.80 & 98.18 & 94.80 & 0.08 & \underline{0.19} \\

\bottomrule
\end{tabular}
}
\caption{Comparison of ethnicity and gender inference based on MaMA, MiMA, and HomE dimensions. We evaluate REGI with different backbones and a fixed pretraining dataset (1.4M images), our diversified dataset (WEG$^{tr}$), and a classification head (SVM-RBF) against competitive baselines. Note that QWEN3's architecture column reflects parameter count (4B/8B) rather than a standard architecture acronym.}
\label{tab:supp_all_robustness}
\end{table*}



\phantomsection
\section{\texorpdfstring{Additional Ablations}{Additional Ablations}}
\label{sec:supp_ablations}
\subsection{Backbone architecture}
\label{sec:supp_backbones}
\autoref{tab_backbones_full} reports REGI with all tested backbones, from iResNet18 (IR18)~\citep{deng2019arcface} to ResNet101 (RN101)~\citep{he2016deep}, as well as ViT-T and ViT-S.
Performance differences between compact and larger backbones remain modest; we recommend RN50 or ViT-T for constrained environments and IR50 for optimal performance.

\begin{table}[ht]
\centering
\resizebox{\linewidth}{!}{
\begin{tabular}{l|c|c|ccc|ccc|cc|cc|cc|cc}
\toprule
\multirow{3}{*}{} &
\multirow{3}{*}{\rotatebox{75}{Arch.}} &
\multirow{3}{*}{\rotatebox{75}{\#GFLOP}} &
\multicolumn{8}{c}{\large Ethnicity} &
\multicolumn{6}{c}{\large Gender} \\
\cmidrule(lr){4-11}\cmidrule(lr){12-17}
& & &
\multicolumn{3}{c}{Accuracy $\uparrow$} &
\multicolumn{3}{c}{Fairness $\downarrow$} &
\multicolumn{2}{c}{Robust. $\downarrow$} &
\multicolumn{2}{c}{Accuracy $\uparrow$} &
\multicolumn{2}{c}{Fairness $\downarrow$} &
\multicolumn{2}{c}{Robust. $\downarrow$} \\
\cmidrule(lr){4-6}\cmidrule(lr){7-9}\cmidrule(lr){10-11}
\cmidrule(lr){12-13}\cmidrule(lr){14-15}\cmidrule(lr){16-17}
& & &
\rotatebox{65}{BFW} & \rotatebox{65}{RFW} & \rotatebox{65}{WEG$^t$} &
\rotatebox{65}{BFW} & \rotatebox{65}{RFW} & \rotatebox{65}{WEG$^t$} &
\rotatebox{65}{BFW} & \rotatebox{65}{WEG$^t$} &
\rotatebox{65}{BFW} & \rotatebox{65}{WEG$^t$} &
\rotatebox{65}{BFW} & \rotatebox{65}{WEG$^t$} &
\rotatebox{65}{BFW} & \rotatebox{65}{WEG$^t$} \\
\midrule

\textbf{REGI} & RN18 & 0.98 &
94.0 & 93.4 & 86.2 & 1.34 & 1.93 & 2.93 & 0.11 & 0.22 &
96.9 & 91.9 & 0.86 & 0.82 & 0.11 & 0.26 \\

\textbf{REGI} & RN34 & 1.94 &
92.3 & 91.3 & 82.8 & 1.48 & 2.53 & 3.29 & 0.15 & 0.27 &
95.9 & 89.8 & 1.15 & 3.02 & 0.15 & 0.31 \\

\textbf{REGI} & IR18 & 5.24 &
94.6 & 94.5 & 88.2 & 1.13 & 1.52 & \textbf{2.51} & 0.10 & 0.19 &
97.3 & 93.4 & 0.95 & \underline{0.44} & 0.10 & 0.22 \\

\textbf{REGI} & RN50 & 2.18 &
95.5 & 95.0 & 88.6 & 1.01 & 1.43 & 2.82 & \underline{0.08} & 0.17 &
\underline{97.8} & 93.7 & \underline{0.32} & 1.33 & \underline{0.08} & 0.21 \\

\textbf{REGI} & ViT-T & 2.76 &
95.5 & 94.7 & 88.9 & \underline{0.89} & 1.39 & 2.72 & 0.09 & 0.17 &
97.6 & 93.9 & 1.00 & 0.88 & \underline{0.08} & \underline{0.20} \\

\textbf{REGI} & RN101 & 4.04 &
95.4 & 95.0 & 88.9 & 1.08 & 1.37 & 2.84 & \underline{0.08} & 0.17 &
\textbf{97.9} & 94.1 & 0.74 & 1.02 & \underline{0.08} & \underline{0.20} \\

\textbf{REGI} & IR50 & 12.64 &
\underline{95.9} & \textbf{95.8} & \textbf{90.8} & 0.95 & \underline{1.22} & \underline{2.52} & \textbf{0.07} & \textbf{0.13} &
\textbf{97.9} & \textbf{94.7} & 1.14 & \textbf{0.11} & \textbf{0.07} & \textbf{0.19} \\

\textbf{REGI} & ViT-S & 11.00 &
\textbf{96.2} & \underline{95.3} & \underline{89.9} & \textbf{0.82} & \textbf{1.20} & 2.68 & \textbf{0.07} & \underline{0.15} &
\textbf{97.9} & \underline{94.5} & \textbf{0.31} & 1.74 & \underline{0.08} & \textbf{0.19} \\

\bottomrule
\end{tabular}
}
\caption{Ablation on the backbone architecture of REGI (fixed 1.4M-image pretraining, WEG$^{tr}$, RBF-SVM head); baselines are reported in \autoref{tab_main}. Best results among REGI backbones in bold, second-best underlined.}
\label{tab_backbones_full}
\end{table}

\subsection{Impact of the Demographic Training set structure}
\begin{table}[ht]
\centering
\small 

\begin{tabular}[bt]{lccccccc
}
\toprule
& 
{\textbf{1}} & {\textbf{2}} & {\textbf{5}} & {\textbf{10}} & {\textbf{15}} & {\textbf{20}} & {\textbf{40}} \\
\midrule
500 & 79.0 & 80.9 & 82.2 & 82.9 & 83.1 & 83.2 & 83.5 \\
1000 & 82.0 & 83.1 & 83.8 & 84.2 & 84.5 & 84.6 & 85.3 \\
2000 & 83.5 & 84.2 & 84.8 & 85.6 & 87.1 & 87.6 & 88.8 \\
5000 & 84.8 & 85.1 & 88.5 & 89.9 & 90.2 & 90.4 & {---} \\
10000 & 85.6 & 88.4 & 90.5 & 91.0 & {---} & {---} & {---} \\
20000 & 88.7 & 90.5 & 91.1 & {---} & {---} & {---} & {---} \\
\bottomrule
\end{tabular}
\caption{Impact of the structure of the ethnicity classification dataset. We vary the number of identities (rows) and the number of samples per identity (columns). 40 is the maximum number of samples per identity. We limit the total dataset size to 100k. We report the $WEG^t$ accuracy obtained with the IR50 backbone pretrained on 1M WebFace images. }
\label{tab_IR_50_cross_table} 
\end{table}

We perform an ablation on the training set structure fed to the SVM with RBF kernel in \autoref{tab_IR_50_cross_table}. The results clearly show that while the amount of data indeed affects REGI accuracy, ethnicity accuracy remains above several baselines, even under a scarce-data regime. Moreover, \autoref{tab_IR_50_cross_table} shows that, when seeking more data, increasing the number of identities in the training set yields greater improvement than increasing the number of images per identity. This conclusion is similar to the one in \autoref{sec:marginal_effects}
\subsection{Backbone Training impact on REGI}
We further explore the impact of the face recognition backbone pretraining on REGI. 

\begin{figure*}
    \centering
    \includegraphics[width=\linewidth]{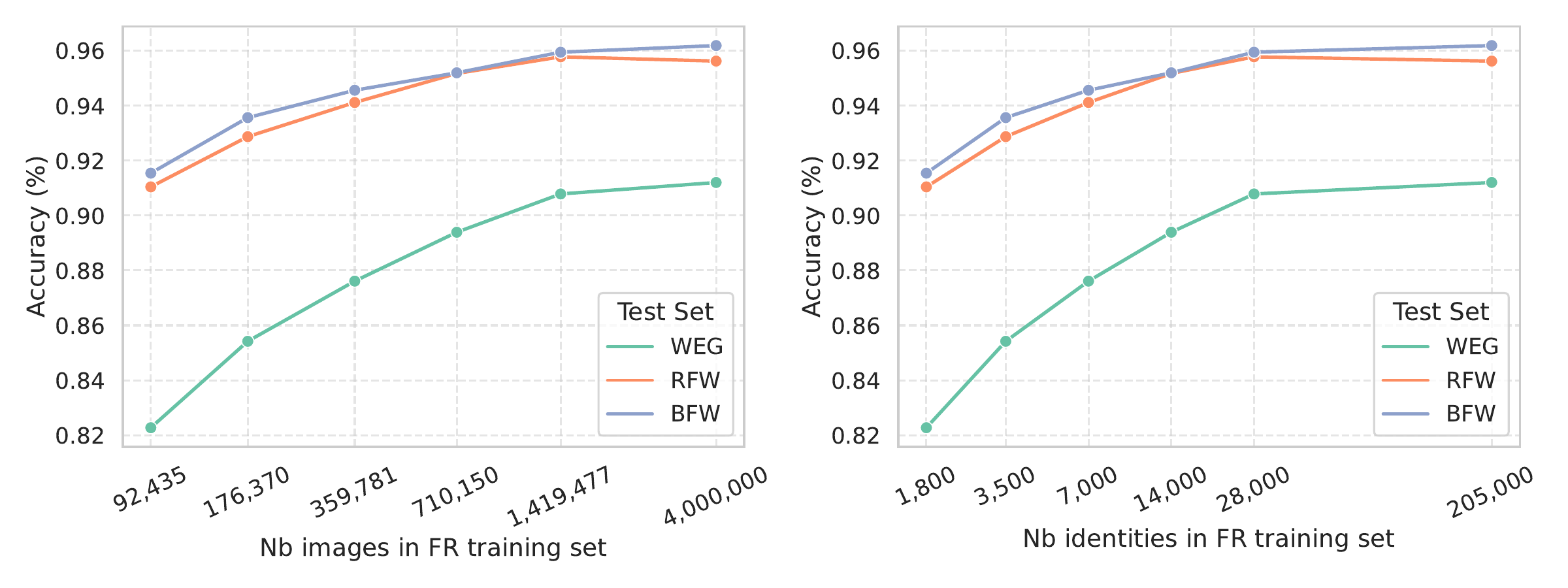}
    \caption{Impact of the size of the backbone's training set on REGI ethnicity accuracy. Results are plotted using an IR50 training on balanced subsets of WebFace. The predictor is following the configuration of REGI WEG$^{tr}$ (except for the 4M checkpoint that is coming from AdaFace \citep{kim2022adaface} repository) }
    \label{fig:backbone_training_size}
\end{figure*}

\begin{figure*}[h]
    \centering
    \includegraphics[width=\linewidth]{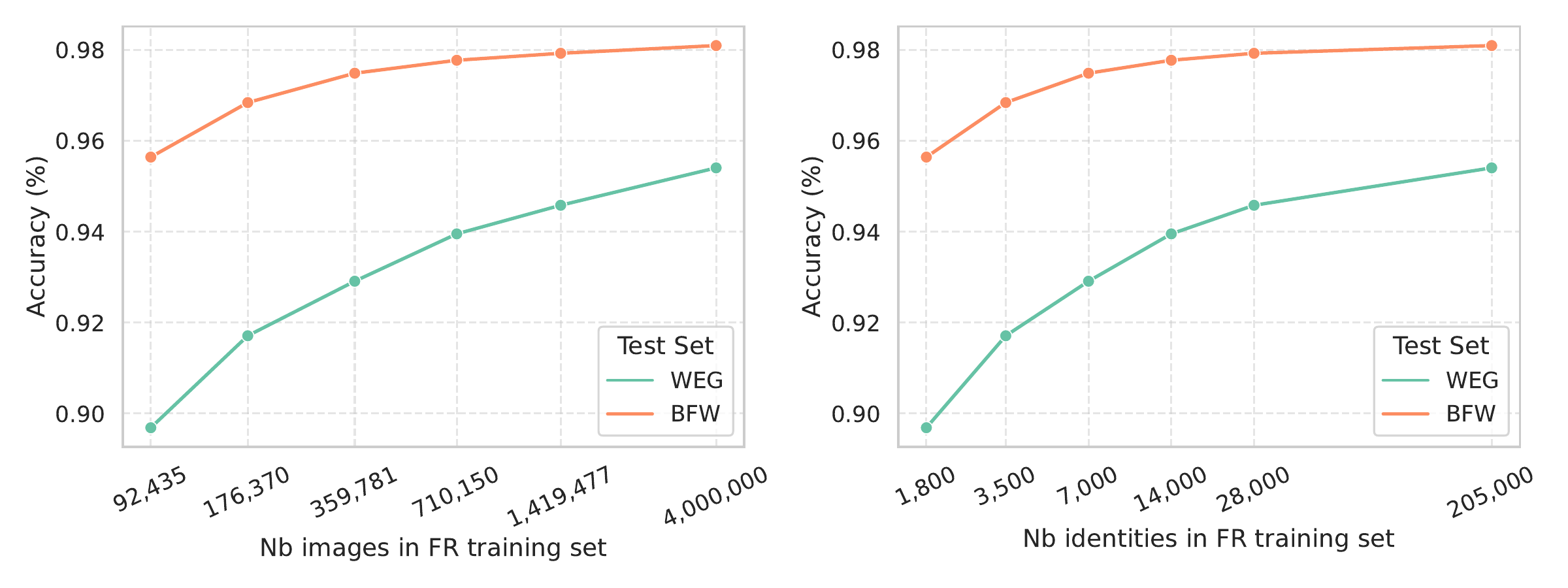}
    \caption{Impact of the size of the backbone's training set on REGI gender accuracy. Results are plotted using an IR50 training on balanced subsets of WebFace. The predictor is following the configuration of REGI WEG$^{tr}$ (except for the 4M checkpoint that is coming from AdaFace \citep{kim2022adaface} repository) }
    \label{fig:backbone_training_size_gender}
\end{figure*}

More specifically, we plot the impact of the number of identities and images of the FR training set on the accuracy in \autoref{fig:backbone_training_size} and \autoref{fig:backbone_training_size_gender}. The figures show that, on both gender and ethnicity prediction tasks, a larger pretraining set yields better results, providing a \textbf{strong incentive for using the REGI approach}. While demographic annotations are limited and hard to obtain, face recognition data is abundant. These conclusions must, however, be tempered: The plot clearly shows a plateau effect. With the x scale in log2, doubling the dataset pretraining size indeed improves the final accuracy, but the benefits decrease as the training set size increases.

We extend the analysis of the backbone pretraining by exploring in \autoref{tab:best_accuracy_unbalanced_balanced} the impact of the balancing of the pretraining set. Surprisingly, a balanced training set seems to improve REGI performance across all architectures.

Finally, to confirm the claim in \autoref{subsec_model} on the compatibility of RBF-SVM with angular losses, we inspect the results on several FR angular loss, such as AdaFace, ArcFace, CurricularFace, and MagFace in \autoref{tab_losses_eval}. Confirming our claim, the performance of AdaFace, CurricularFace, and ArcFace is similar. The results on MagFace, which is farther from our theoretical hypothesis, tell a different story. On WEG$^t$, the accuracy drops by almost 3 points, demonstrating that using a loss that closely matches our framework is important.
\begin{table}[ht]
\centering

\resizebox{0.99\linewidth}{!}{
\begin{tabular}{lcccccc
}
\toprule
\textbf{Arch.} & \multicolumn{2}{c}{\textbf{BFW}} & \multicolumn{2}{c}{\textbf{RFW}} & \multicolumn{2}{c}{\textbf{WEG$^{\text{t}}$}} \\ 
\cmidrule(lr){2-3} \cmidrule(lr){4-5} \cmidrule(lr){6-7}
& {Imb} & {Bal} & {Imb} & {Bal} & {Imb} & {Bal} \\
\midrule
IR18 & 94.6 & \textbf{94.8} & 94.5 & \textbf{94.6} & 88.2 & \textbf{88.3} \\
IR50 & 95.8 & \textbf{95.9} & 95.3 & \textbf{95.8} & 89.9 & \textbf{90.8} \\
RN101 & 94.8 & \textbf{95.4} & 94.4 & \textbf{95.0} & 87.9 & \textbf{88.9} \\
RN34 & 91.0 & \textbf{92.3} & 89.8 & \textbf{91.3} & 80.9 & \textbf{82.8} \\
RN50 & 94.6 & \textbf{95.5} & 94.4 & \textbf{95.0} & 87.9 & \textbf{88.6} \\
ViT-S & 95.3 & \textbf{96.2} & 94.9 & \textbf{95.3} & 88.9 & \textbf{89.9} \\
ViT-T & 94.9 & \textbf{95.5} & 94.2 & \textbf{94.7} & 88.4 & \textbf{88.9} \\
\bottomrule
\end{tabular}
}
\caption{BFW, RFW, and $WEG^t$ ethnicity accuracy when pretraining each backbone (rows) with an imbalanced (Imb) or a balanced (Bal) WebFace subset comprising 1M images.}
\label{tab:best_accuracy_unbalanced_balanced}
\end{table}

\begin{table*}[t]
\centering
\resizebox{\linewidth}{!}{
\begin{tabular}{l|ccc|ccc|cc|cc|cc|cc}
\toprule
\multirow{3}{*}{Loss} &
\multicolumn{8}{c}{\large Ethnicity} &
\multicolumn{6}{c}{\large Gender} \\
\cmidrule(lr){2-9}\cmidrule(lr){10-15}
&
\multicolumn{3}{c}{Accuracy $\uparrow$} &
\multicolumn{3}{c}{Fairness $\downarrow$} &
\multicolumn{2}{c}{Robust. $\downarrow$} &
\multicolumn{2}{c}{Accuracy $\uparrow$} &
\multicolumn{2}{c}{Fairness $\downarrow$} &
\multicolumn{2}{c}{Robust. $\downarrow$} \\
\cmidrule(lr){2-4}\cmidrule(lr){5-7}\cmidrule(lr){8-9}
\cmidrule(lr){10-11}\cmidrule(lr){12-13}\cmidrule(lr){14-15}
&
\rotatebox{65}{BFW} & \rotatebox{65}{RFW} & \rotatebox{65}{WEG$^t$} &
\rotatebox{65}{BFW} & \rotatebox{65}{RFW} & \rotatebox{65}{WEG$^t$} &
\rotatebox{65}{BFW} & \rotatebox{65}{WEG$^t$} &
\rotatebox{65}{BFW} & \rotatebox{65}{WEG$^t$} &
\rotatebox{65}{BFW} & \rotatebox{65}{WEG$^t$} &
\rotatebox{65}{BFW} & \rotatebox{65}{WEG$^t$} \\
\midrule

AdaFace & 
95.94 & 95.77 & 90.78 & 0.95 & 1.22 & 2.52 & 0.07 & 0.13 & 
97.92 & 94.65 & 1.14 & 0.11 & 0.07 & 0.19 \\

ArcFace & 
96.37 & 95.80 & 90.96 & 0.97 & 1.17 & 2.51 & 0.06 & 0.13 & 
98.20 & 95.03 & 0.61 & 1.13 & 0.06 & 0.17 \\


CurricularFace & 
95.83 & 95.52 & 90.35 & 1.02 & 1.27 & 2.35 & 0.07 & 0.14 & 
97.96 & 95.12 & 0.73 & 0.52 & 0.07 & 0.17 \\

MagFace & 
94.87 & 94.37 & 87.64 & 1.05 & 1.56 & 2.55 & 0.10 & 0.19 & 
97.32 & 92.98 & 0.77 & 1.01 & 0.10 & 0.23 \\

\bottomrule
\end{tabular}
}
\caption{Comparison of different losses based on ethnicity and gender dimensions (accuracy, fairness, robustness).}
\label{tab_losses_eval}
\end{table*}

\subsection{Complementary results on Gender}

We report in \autoref{tab_ablation_head_dataset_gender} the analysis on the impact of our training set WEG$^{tr}$ and the SVM-RBF head on the gender inference task. As stated in the previous section, we also report the impact of the number of identities in the pretraining set in \autoref{fig:backbone_training_size_gender}. We thus complete the results reported in \autoref{tab_ablation_nb_imgs_backbone} and \autoref{tab_ablation_head_dataset}. These results draw the same conclusion as the results on the ethnicity prediction task, confirming the superiority of REGI, both in terms of the framework and the training set, over baselines.

\begin{table}[h]
\setlength{\tabcolsep}{6pt} 
\renewcommand{\arraystretch}{1.3}
\small
\resizebox{0.99\linewidth}{!}{
\begin{tabular}{l
  S[table-format=2.1] S[table-format=2.1] S[table-format=2.1] S[table-format=2.1]
  S[table-format=2.1] S[table-format=2.1] S[table-format=2.1] S[table-format=2.1]}
\toprule
 & \multicolumn{4}{c}{\textbf{WEG}$^{\text{t}}$}
 & \multicolumn{4}{c}{\textbf{BFW}} \\
\cmidrule(lr){2-5} \cmidrule(lr){6-9}
\textbf{Training}
 & \textbf{FC} & \textbf{LIN} & \textbf{MLP} & \textbf{RBF}
 & \textbf{FC} & \textbf{LIN} & \textbf{MLP} & \textbf{RBF} \\
\midrule
FairFace          & 85.5 & 87.6 & 87.1 & \textit{89.2} & 91.4 & 92.7 & 93.4 & \textit{93.6} \\
BUPT              & 87.7 & 88.7 & 92.7 & \textit{93.6} & 94.5 & 94.7 & 97.3 & \textit{97.8} \\
\textbf{WEG$^{\text{tr}}$} & \textbf{88.9} & \textbf{89.5} & \textbf{94.3} & \textbf{\textit{94.7}} & \textbf{94.9} & \textbf{95.3} & \textbf{97.6} & \textbf{\textit{97.9}} \\
\bottomrule
\end{tabular}}
\caption{Impact of the classification head and of the gender training dataset. \textit{Best results for the classification head}. \textbf{Best results for the gender training dataset.}}
\label{tab_ablation_head_dataset_gender}
\end{table}

\subsection{Marginal Effects Analysis}

\label{sec:marginal_effects}

To rigorously quantify the impact of training configuration choices on DAI accuracy performance, we conduct marginal effects analysis using ordinary least squares (OLS) regression. This analysis is an a posteriori interpretation of the training configurations evaluated for REGI: it selects no model, and no result of the paper depends on it. This approach allows us to estimate the average causal effect of each variable while controlling for confounders, providing a more robust understanding than simple bivariate comparisons.

\subsubsection{Methodology}

\paragraph{Model Specification}

We specify two related regression models to analyze different aspects of our experimental results:

\paragraph{Model 1: Best Configuration Analysis}

\begin{figure*}[t]
    \centering
    \includegraphics[width=1\linewidth]{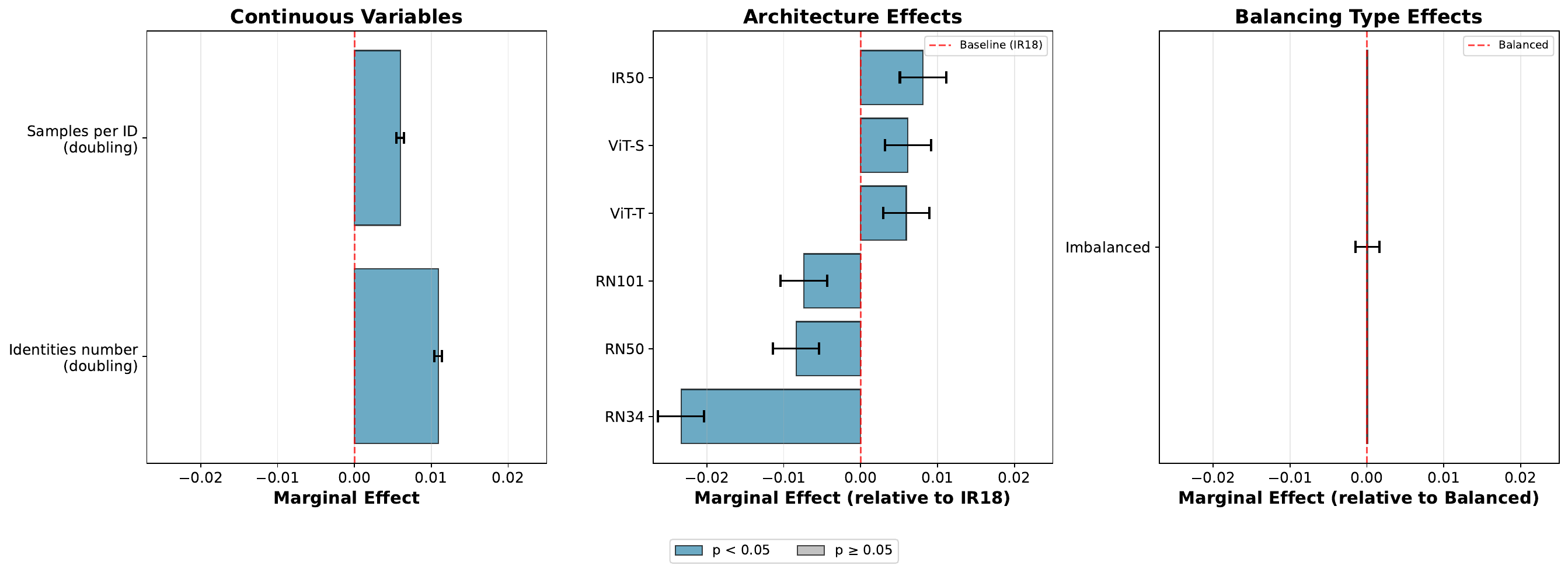}
    \caption{Marginal effects for OLS Model 2 on RFW}
    \label{fig:S5_model1_RFW}
\end{figure*}

\begin{figure*}[bt]
    \centering
    \includegraphics[width=1\linewidth]{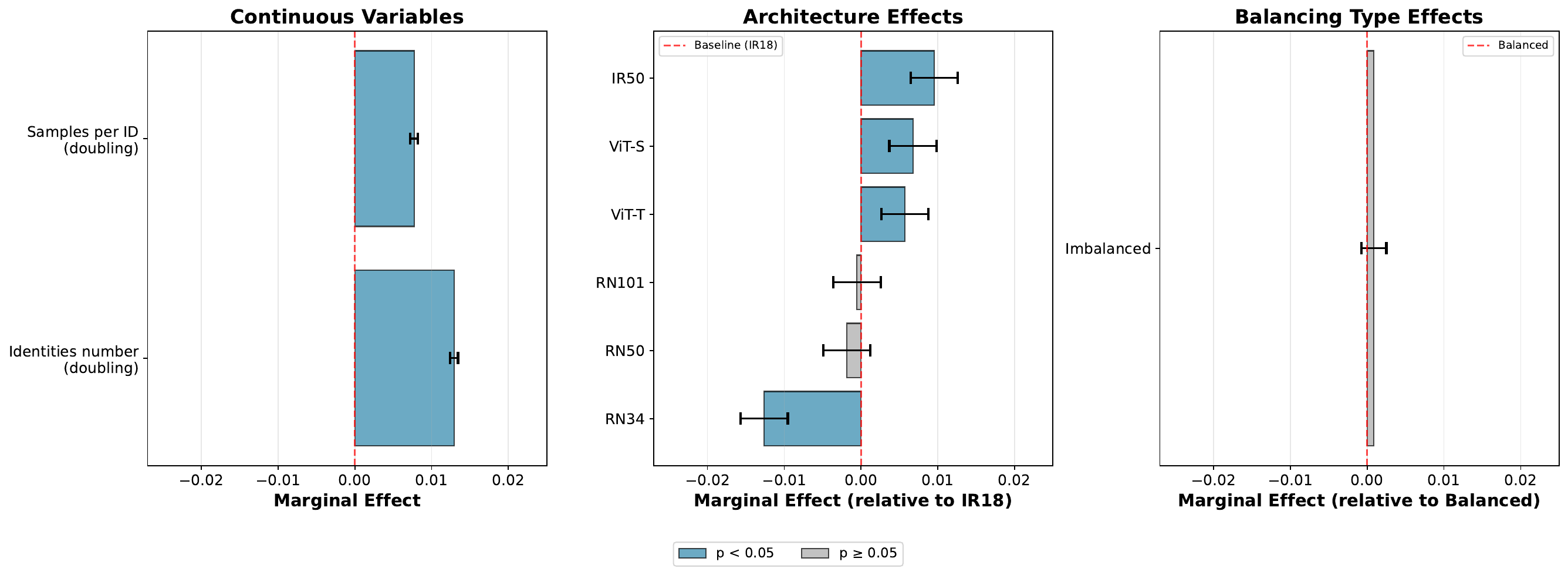}
    \caption{Marginal effects for OLS Model 2 on BFW}
    \label{fig:S5_model1_BFW}
\end{figure*}

For the first analysis, examining the best performing configuration per architecture, we model the target DAI accuracy metric \(y_i\) (best RFW validation accuracy at optimal epoch) as:

\begin{align*}
y_i &= \beta_0 + \beta_1 \log(\text{IDs}_i) + \beta_2 \log(\text{Samples}_i) + \\ &\beta_3 \text{FV}_i + \beta_4 \text{Unbal}_i + \epsilon_i
\end{align*}

where:
\begin{itemize}
    \item \(\text{IDs}_i\) is the number of identities in the training set
    \item \(\text{Samples}_i\) is the number of samples per identity
    \item \(\text{FV}_i\) is the face verification accuracy of the base model
    \item \(\text{Unbal}_i\) is a binary indicator for unbalanced training (vs.\ balanced baseline)
    \item \(\epsilon_i \sim \mathcal{N}(0, \sigma^2)\) is the error term
\end{itemize}

\paragraph{Model 2: Per-Epoch Analysis}
\begin{figure*}
    \centering
    \includegraphics[width=1\linewidth]{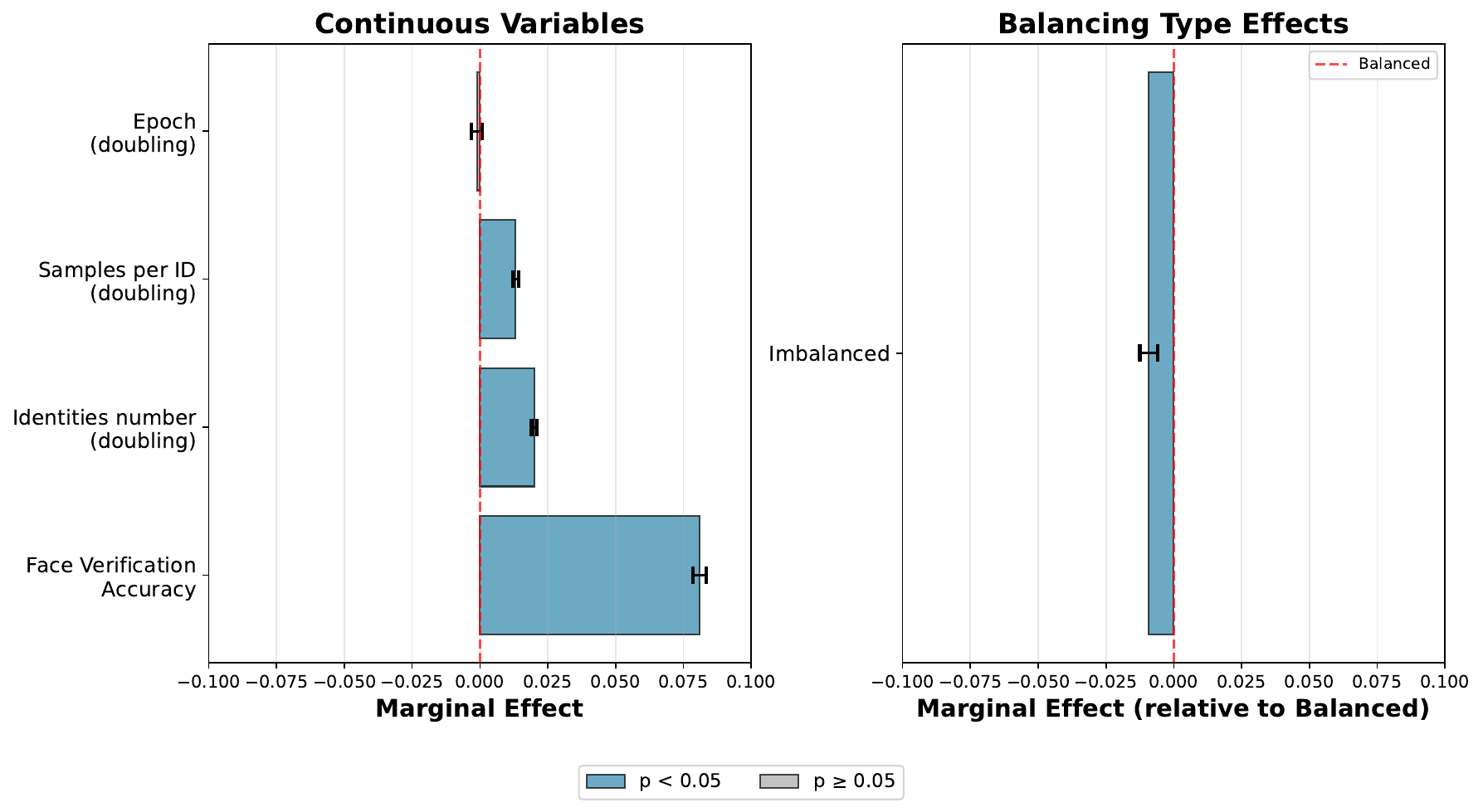}
    \caption{Marginal effects for OLS Model 1 on RFW}
    \label{fig:S5_model2_RFW}
\end{figure*}

\begin{figure*}
    \centering
    \includegraphics[width=1\linewidth]{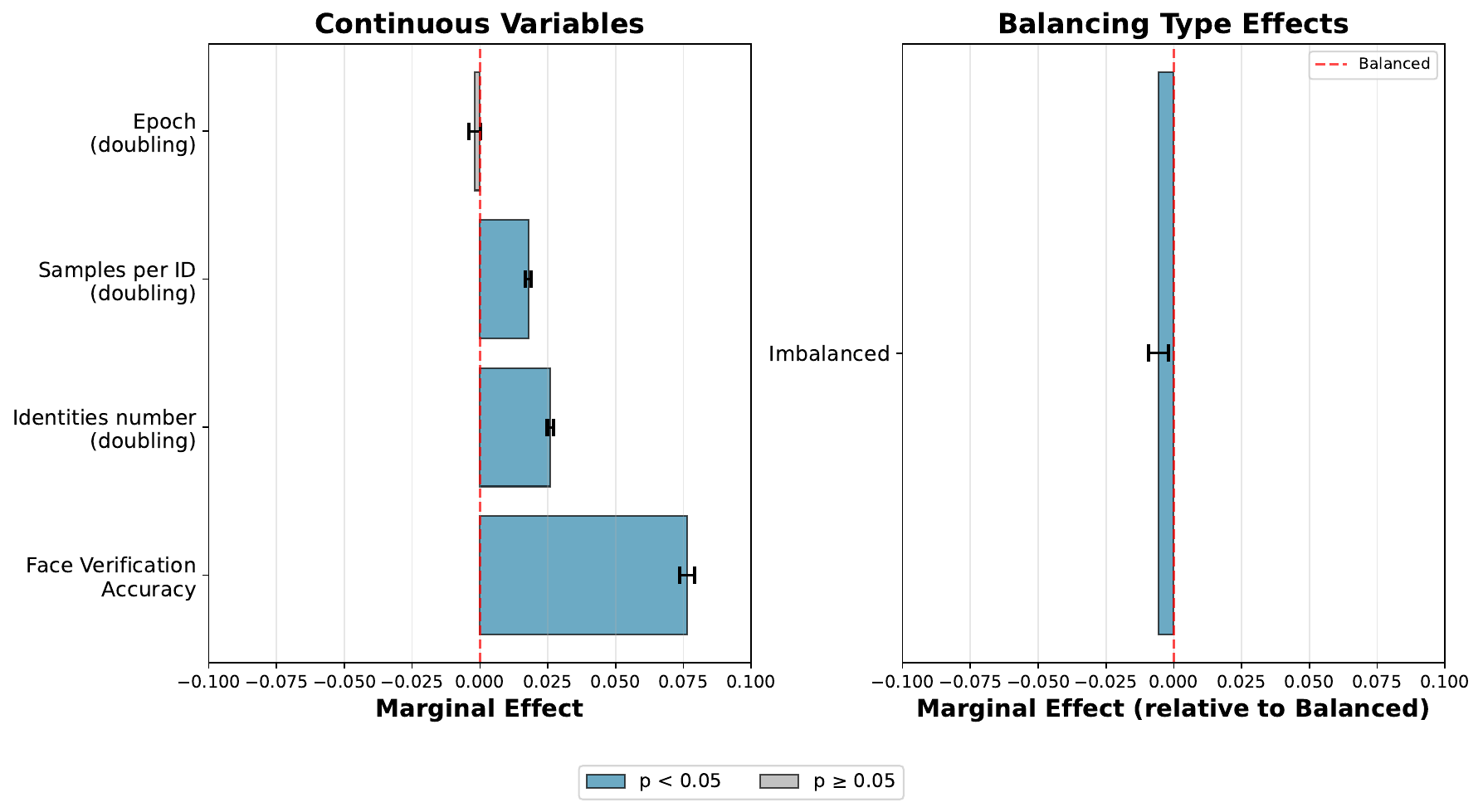}
    \caption{Marginal effects for OLS Model 1 on BFW}
    \label{fig:S5_model2_BFW}
\end{figure*}

For the second analysis examining performance across training epochs for specific evaluation sets, we extend the model to:

\begin{align*}
y_{iet} = & \beta_0 + \beta_1 \log(\text{IDs}_i) + \beta_2 \log(\text{Samples}_i) + \\ & \beta_3 f(\text{Epoch}_t) + 
\beta_4 C_i + \beta_5 \text{Unbal}_i + \epsilon_{iet}
\end{align*}

where \(y_{iet}\) is the accuracy for configuration \(i\), evaluation set \(e\), at epoch \(t\), and \(C_i\) represents either:
\begin{itemize}
    \item A continuous control variable (FV accuracy on a specific benchmark), or
    \item A set of architecture dummy variables: \(\sum_{k=2}^{K} \gamma_k \mathbbm{1}(\text{Arch}_i = k)\)
\end{itemize}

The function \(f(\cdot)\) applies logarithmic transformation if epochs span more than one order of magnitude, otherwise uses linear scaling.

\paragraph{Variable Transformations}

To ensure proper model specification and interpretability, we apply the following transformations:

\paragraph{Log Transformations}
Variables spanning multiple orders of magnitude (number of training identities: 500--20,000; samples per identity: 1--40) are log-transformed. This addresses two concerns:
\begin{enumerate}
    \item \textbf{Heteroskedasticity}: Raw values exhibit increasing variance with scale
    \item \textbf{Interpretability}: Coefficients represent \emph{elasticities} (percentage changes) rather than absolute changes
\end{enumerate}

For a log-transformed variable, the marginal effect of doubling is computed as:
\begin{equation}
\Delta y_{\text{double}} = \beta_{\log(x)} \times \log(2) \approx 0.693\beta_{\log(x)}
\end{equation}

\paragraph{Categorical Variables}
Categorical variables (architecture, balancing type) are dummy-coded with one category as the baseline. The coefficient \(\gamma_k\) represents the average difference in outcome between category \(k\) and the baseline, holding all other variables constant.

\paragraph{Why Control for Face Verification Accuracy?}

A critical methodological consideration is whether to include architecture as a categorical variable or control for face verification (FV) accuracy. We observe strong collinearity between architecture and FV performance , as different architectures inherently achieve different base recognition capabilities.

This creates two valid but distinct research questions:
\begin{itemize}
    \item \textbf{Controlling for architecture}: ``Which training configurations work best for each architecture?''
    \item \textbf{Controlling for FV accuracy}: ``Given a certain base recognition quality, how do training choices affect DAI accuracy?''
\end{itemize}

We essentially consider Model 1 for concluding: 
\begin{enumerate}
    \item Architecture and FV accuracy measure fundamentally the same construct (model capability)
    \item Including both would introduce multicollinearity, inflating standard errors
    \item FV accuracy provides a continuous, more granular measure of model quality
    \item The coefficient on FV accuracy has a natural interpretation: DAI accuracy as a function of base recognition capability
\end{enumerate}

For Model 2, we allow flexibility to examine either control strategy depending on the research question.

\subsubsection{Results}

\paragraph{Model 1: Optimal Configuration Analysis}

\autoref{fig:S5_model2_RFW} and \autoref{fig:S5_model2_BFW} present the marginal effects from Model 1. The regression achieves \(R^2 = 0.856\) (\(R^2_{\text{adj}} = 0.833\)), indicating excellent model fit.


\paragraph{Training Set Size}
Doubling the number of training identities yields between \textbf{+1.21 and 2.25 percentage points} increase in DAI accuracy. This substantial effect demonstrates that DAI performance scales predictably with dataset diversity, consistent with prior work showing that representation matters for bias mitigation~\citep{Buolamwini2018GenderShades}.

\paragraph{Samples per Identity}
Doubling samples per identity increases accuracy by \textbf{+0.64-1 percentage points}. While significant, this effect is roughly half that of adding identities, suggesting that \emph{diversity} (more identities) is more valuable than \emph{depth} (more samples per identity) for DAI accuracy.

\paragraph{Base Model Quality}
A 10-point increase in base FV accuracy corresponds to more than \textbf{+7.5 percentage point} improvement in DAI performance (\(p < 0.001\)). This is the strongest predictor in the model,  indicating that DAI performance is highly sensitive to base recognition quality.

This finding has important implications: improving the underlying face verification model (through better architectures, pretraining, or optimization) yields larger DAI accuracy gains than dataset manipulation alone.

\paragraph{Balancing Strategy}
Unbalanced training shows a significant \textbf{negative} effect (between -0.5and -1 percentage points) compared to balanced training.

\paragraph{Model 2: Per-Epoch Analysis}

With the Model 2 Analysis, we confirm the performance results for the different backbones reported in \autoref{tab_main}. We also observe the same behavior for the impact of the number of identities and the number of samples per identity as with Model 1. Interestingly, though, the analysis on the balancing of the pretraining face recognition training set shows a non-significant effect, which contrasts with Model 1.

\subsubsection{Marginal effects Conclusion}

Marginal effects analysis reveals that the backbone choice (FV accuracy/architecture) is the strongest predictor of annotator performance, followed by training set diversity (number of identities) and depth (samples per identity).

\end{document}